\documentclass[pdflatex,sn-mathphys-num]{sn-jnl}

\usepackage{graphicx}
\usepackage{multirow}
\usepackage{amsmath,amssymb,amsfonts}
\usepackage{amsthm}
\usepackage{mathrsfs}
\usepackage[title]{appendix}
\usepackage{xcolor}
\usepackage{textcomp}
\usepackage{manyfoot}
\usepackage{booktabs}

\usepackage{array}
\usepackage{longtable}
\usepackage{placeins}
\usepackage{enumitem}

\newcommand{\cmark}{\checkmark}
\definecolor{objselfred}{HTML}{D62728}
\definecolor{objpartnergreen}{HTML}{2CA02C}
\definecolor{objtblue}{HTML}{2C7FB8}
\definecolor{objtorange}{HTML}{D95F0E}
\definecolor{objcheckgreen}{HTML}{1A7F37}

\newcommand{\arena}{LLM Arena}

\newcommand{\think}{\texttt{think}}
\newcommand{\nothink}{\texttt{no-think}}

\makeatletter
\renewcommand\paragraph[1]{%
  \par\addvspace{12pt \@plus 4pt \@minus 2pt}%
  \noindent{\fontsize{10bp}{12bp}\bfseries\itshape\selectfont #1}%
  \hskip 1em\ignorespaces}
\makeatother

\begin{document}

\title[Choosing Objectives Is Choosing Behavior: Mapping Where LLM Behavioral Tendencies Live Among Training and Evaluation Objectives]{Choosing Objectives Is Choosing Behavior: Mapping Where LLM Behavioral Tendencies Live Among Training and Evaluation Objectives}

\author[1]{\fnm{Yutong} \sur{Xie}}\email{yutxie@uchicago.edu}

\author*[2]{\fnm{Qiaozhu} \sur{Mei}}\email{qmei@umich.edu}

\affil[1]{\orgdiv{Data Science Institute}, \orgname{University of Chicago}, \orgaddress{\city{Chicago}, \state{IL}, \country{USA}}}

\affil*[2]{\orgdiv{School of Information}, \orgname{University of Michigan}, \orgaddress{\city{Ann Arbor}, \state{MI}, \country{USA}}}

\abstract{Advanced AI systems, particularly large language models (LLMs), exhibit human-like behavioral traits such as cooperation, altruism, and trust. But where do these behavioral tendencies originate? We trace them to the objectives on which models are trained and evaluated. We construct the \emph{objective space}: a shared representation in which hundreds of objectives are embedded by how similarly they rank LLMs, ranging from benchmark scores and human-preference ratings to payoffs measured in economic games. Within this space, behavioral objectives are distributed throughout the landscape, connecting other distinct classes of objectives. Their associations with non-behavioral objectives reveal a systematic structure along a dominant axis. Objectives related to reasoning, instruction following, mathematics, and coding are coupled with rational payoff maximization, whereas those related to knowledge retrieval and question answering are correlated with cautious altruism. Complementing this correlational evidence, a controlled fine-tuning experiment further demonstrates that training an LLM on non-behavioral objectives can shift its economic game behavior. Together, these findings establish the objective space as a mathematical framework for understanding the relationship between AI development goals and emergent behavioral tendencies, highlighting the selection of training and evaluation objectives as a potential lever for shaping AI behavior.
}

\keywords{AI behavior, large language models, objective space, benchmarks, economic games}

\maketitle

\section{Introduction}
\label{sec:obj-intro}

As large language models (LLMs) increasingly operate in contexts with substantial socioeconomic implications, they demonstrate systematic behavioral tendencies. Patterns of trust, cooperation, and risk-taking emerge within these models and are quantitatively measurable through behavioral economics instruments like economic games~\citep{horton2023silicus,chen2023emergence,mei2024turing,xie2024benchmarking,akata2025playing}. Models act as if they are optimizing a certain utility, such as a combined payoff between the AI player and the partner player~\citep{mei2024turing,xie2024benchmarking}. Yet these behavioral traits are largely not explicitly engineered. Standard LLM training goals like next-token prediction~\citep{radford2018improving,brown2020language} and human preference alignment~\citep{ouyang2022instructgpt} do not directly prescribe when models should cooperate or how much they should trust others. These emergent behavioral tendencies thus raise a fundamental question: What shapes AI behavior?

Meanwhile, LLM development is guided by a growing set of explicit objectives. Models are evaluated on benchmarks of reasoning, mathematics, coding, and knowledge retrieval, as well as on human preference ratings~\citep{helm2023,livebench2024,chatbot_arena}. Despite the diversity of evaluation metrics, these objectives are far from independent. For instance, knowledge-intensive benchmarks exhibit substantial overlap with reasoning benchmarks~\citep{wu2026perplexity}, while factor analyses suggest that a small number of underlying dimensions account for much of the variation in performance across evaluations~\citep{burnell2023revealing,ilic2024evidence}. Recent work further demonstrates that post-training toward specific objectives can induce unintended shifts in models' values and behaviors~\citep{qi2024finetuning,betley2025emergent,bhatia2025value,arora2026value}. Together, these findings suggest that both model capabilities and behavioral tendencies may be interconnected. What remains unclear, however, is whether these interdependencies form a systematic structure spanning capabilities, human preferences, and emergent behavioral tendencies. Characterizing this structure is consequential: if optimizing explicit development objectives systematically shapes emergent behavioral tendencies, then the choice of what to optimize is also, in effect, a choice about how AI systems behave.

To characterize these interdependencies, we introduce the concept of the \emph{objective space}: a unified representation of diverse objectives in which proximity reflects how similarly objectives rank models. 
We consider two broad classes of objectives: \emph{behavioral objectives}, which quantify tendencies exhibited in behavioral economic games (e.g., maximizing one's own payoff versus maximizing a partner's payoff), and \emph{non-behavioral objectives}, which encompass conventional capability benchmarks and human preference ratings. By embedding both types of objectives into a common space, we seek to uncover their global organizational structure and characterize the relationships between emergent behavioral tendencies and explicit LLM development objectives.

We address three research questions in this paper:

\vspace{-10pt}
\begin{enumerate}[label=(RQ\arabic*), leftmargin=30pt]
  \item \textbf{Can we construct an LLM objective space that faithfully preserves similarities among objectives?} We examine whether heterogeneous evaluation data from benchmark platforms and economic games can be integrated across a shared population of models, and whether the resulting representation faithfully preserves rank-order similarity across models.
  \item \textbf{How is the objective space structured, and where do behavioral objectives sit within it?} We investigate how objectives cluster and whether behavioral objectives exhibit systematic patterns of association with non-behavioral objectives.
  \item \textbf{Does optimizing a non-behavioral objective induce predictable shifts in behavioral tendencies?} Moving beyond correlational analysis, we test whether optimizing a non-behavioral objective shifts game-measured behavior and whether the coupling in the space predicts the direction of that shift.
\end{enumerate}
\vspace{-10pt}

To answer these questions, we compile performance scores for 652 models across 213 objectives from four sources: HELM~\citep{helm2023}, LiveBench~\citep{livebench2024}, \arena{}~\citep{chatbot_arena}, and a suite of economic games~\citep{mei2024turing}. Using these data, we learn a shared embedding that preserves similarities in how objectives rank models (RQ1). Inspecting this space reveals that it is organized largely by task domain, with categories such as coding, mathematics, and knowledge retrieval forming coherent regions. Behavioral objectives are distributed throughout the space, connecting other distinct regions. Their correlations with non-behavioral objectives follow a dominant axis: reasoning, instruction following, mathematics, and coding are associated with rational payoff maximization, whereas knowledge retrieval and question answering correlate with cautious altruism (RQ2). Finally, a controlled experiment demonstrates that fine-tuning on non-behavioral objectives can shift game-measured behavioral tendencies. Specifically, fine-tuning a model on the Zebra Puzzle reasoning task reduces its cooperation rate in the Prisoner's Dilemma and increases its own payoff. However, the objective space does not consistently predict the direction of these behavioral shifts, and the mechanisms underlying them remain an open question (RQ3). Overall, the objective space provides a framework for understanding how development goals shape AI behavior, highlighting the choice of training and evaluation objectives as a potential lever for guiding it.

\section{Constructing the Objective Space}
\label{sec:obj-construct}

This section addresses RQ1: whether an objective space can be constructed that preserves model-ranking similarities among different types of objectives. We introduce the mathematical formalization (Section~\ref{sec:obj-formulation}), describe the data collection and processing (Section~\ref{sec:obj-data}), and present the learned representation and its validation (Section~\ref{sec:obj-learn}).

\subsection{Formulation}
\label{sec:obj-formulation}

\paragraph{LLM objectives.}
We consider a large language model (LLM) $m \in \mathcal{M}$ as a function mapping textual inputs to textual outputs. An objective $o \in \mathcal{O}$ is a function over the model space $o: \mathcal{M} \to \mathbb{R}$, which assigns a scalar score to each model, quantifying its performance along a particular dimension.
Objectives span a broad range, including next-token prediction loss~\citep{radford2018improving,brown2020language}, benchmark performance, human preference ratings, and payoffs in decision-making scenarios~\citep{mei2024turing}. Such objectives can serve either as evaluation criteria, against which models are assessed~\citep{helm2023,mei2024turing}, or as optimization targets, toward which models are trained~\citep{ouyang2022instructgpt}. 
In this study, we distinguish between two broad classes of objectives: \emph{behavioral} and \emph{non-behavioral}.

\paragraph{Behavioral objectives and their subtypes.}
\emph{Behavioral objectives} measure an AI model's behavioral tendencies, as revealed by its choices in strategic interactions and the payoffs those choices generate. They can be measured in behavioral economic games~\citep{mei2024turing,xie2024benchmarking} and fall into three subtypes:
\begin{itemize}
  \item \emph{Self-payoff objectives}: the expected payoff the model earns from its own choices in a game, such as the payoff it receives through its cooperation decisions in the Prisoner's Dilemma~\citep{rapoport1965prisoner};
  \item \emph{Partner-payoff objectives}: the expected payoff the model's partner player(s) receive as a result of the model's choices, such as the amount allocated to the recipient in the Dictator game~\citep{forsythe1994fairness};
  \item \emph{Choice-based objectives}: measures of the model's choices themselves, independent of the payoffs they generate, such as the number of boxes opened in the Bomb Risk game, which captures the model's risk preference~\citep{crosetto2013bomb}.
\end{itemize}
In these subtypes, self- and partner-payoff objectives mirror the payoff components of utility functions in theories of revealed social preferences~\citep{fehr1999fairness,charness2002social}. 

\paragraph{Non-behavioral objectives.}
\emph{Non-behavioral objectives} encompass all remaining objectives in our collection, primarily task-performance metrics and human-preference ratings drawn from public benchmarks. Examples include exact-match accuracy on an MMLU subject~\citep{hendrycks2021mmlu} and \arena{} ratings (an Elo score derived from millions of crowdsourced human-preference votes on model responses)~\citep{chatbot_arena}.

\paragraph{Objective space.}
Each objective $o \in \mathcal{O}$ induces a ranking of the model population $\mathcal{M}$ through its score vector $\boldsymbol{s}_o = [s_{m,o}]_{m \in \mathcal{M}}$. We consider two objectives to be similar if they induce similar rankings of models. The \emph{objective space} is the space of objectives $\mathcal{O}$ equipped with this ranking-based similarity structure, capturing the latent geometry of how objectives co-vary across models.

\subsection{Data Collection and Processing}
\label{sec:obj-data}

\paragraph{Data sources.}
We collect model performance scores from four sources, selected to cover a broad range of LLM objectives.
\textbf{Economic games} contribute 17 \emph{behavioral objectives}, measured using a collection of economic games hosted on MobLab, an educational platform for economics gameplay\footnote{MobLab: \url{https://www.moblab.com/}, retrieved on Jun 18, 2026.}. Following \citet{mei2024turing,xie2024benchmarking}, the collection includes six classic games: Dictator, Ultimatum, Trust, Public Goods, Prisoner's Dilemma, and Bomb Risk. The Ultimatum and Trust games are each administered from two player roles (proposer and responder; investor and banker, respectively), yielding eight distinct game scenarios. The single-player Bomb Risk game contributes three objectives: self-payoff, risk seeking (the number of boxes opened), and risk aversion (the number of boxes left unopened). Each of the remaining seven scenarios involving a partner player contributes two objectives: self-payoff and partner-payoff. In total, the six games yield 17 behavioral objectives.
To evaluate models on these objectives, we collect gameplay choices from 17 LLMs spanning different model families and sizes. The collection procedure and complete model list are provided in Appendix~\ref{app:obj:collection}. For each payoff objective, we calculate the expected payoff under the model's empirical choice distribution against a fixed distribution of human play on MobLab, using the human data from \citet{mei2024turing}. This ensures that all models are evaluated against identical human opponents. The payoff formulas are provided in Appendix~\ref{app:obj:payoffs}.

For \emph{non-behavioral objectives}, we draw on three evaluation platforms. \arena{}~\citep{chatbot_arena}\footnote{\arena{}: \url{https://arena.ai/leaderboard}, retrieved on Jun 19, 2026.} contributes 34 human-preference objectives: Elo ratings derived from millions of crowdsourced pairwise votes on model responses across text, code, and vision evaluation settings. HELM~\citep{helm2023}\footnote{HELM: \url{https://crfm.stanford.edu/helm/}, retrieved on Jun 19, 2026.} contributes 134 benchmark objectives, covering well-defined tasks with objective evaluation metrics across language understanding, reasoning, and specialized domains. LiveBench~\citep{livebench2024}\footnote{LiveBench: \url{https://livebench.ai}, retrieved on Jun 17, 2026.} contributes 28 benchmark objectives evaluated on held-out data, based on questions released monthly to mitigate data contamination and benchmark overfitting.
The three platforms' public leaderboards were retrieved between June 17 and 19, 2026. Appendix~\ref{app:obj:platforms} documents the leaderboard versions and the retrieval procedure for each platform.

\paragraph{Processing.}
We join the four sources over a shared model population, excluding aggregate objectives (suite-level averages of other objectives)\footnote{For example, \arena{}'s overall text rating aggregates its per-category text ratings, while LiveBench's reasoning average is computed from its constituent reasoning tasks. Because these aggregates duplicate information already represented by their components, we drop the aggregate objectives and retain their constituent objectives.} and non-English benchmarks to avoid language-related confounds (Appendix~\ref{app:obj:filters}). The resulting matrix contains \textbf{652 models} and \textbf{213 objectives}: 17 from economic games, 34 from \arena{}, 134 from HELM, and 28 from LiveBench. We refer to the 196 objectives from \arena{}, HELM, and LiveBench collectively as \emph{non-behavioral objectives}, and the 17 economic-game objectives as \emph{behavioral objectives}.
One thing to note is the sparsity of the resulting score matrix: the median objective is evaluated on only 79 of the 652 models, and most models appear on just one or two platforms. Appendix~\ref{app:obj:coverage} provides a detailed analysis of this coverage structure.

\paragraph{Objective categories.}
We organize the 213 objectives into 13 mutually exclusive categories, assigning each objective to exactly one category based on the metadata provided by its source. The twelve non-behavioral categories are Knowledge \& QA (64), Domain-Specific (50), Data Analysis (14), Coding (10), Multimodal / Vision (9), Multilingual (9), General \& Operational (9), Mathematics (8), Reasoning (7), Language (6), Safety \& Alignment (6), and Instruction Following (4). The 17 economic-game objectives form the thirteenth category, Behavioral. Appendix~\ref{app:obj:taxonomy-table} reports the category-level summary and the complete objective-level assignments, including each objective's original grouping in its source.

\subsection{Learning and Validating the Representation}
\label{sec:obj-learn}

The sparsity of the joined matrix motivates learning a continuous representation of the objectives: Spearman correlation can directly measure the model-ranking similarity, but this measure is undefined for nearly half of the objective pairs (10{,}235 of 22{,}578), and, where defined, is based on a median of only 17 shared models. We therefore jointly learn an embedding of all objectives, allowing their relationships to be inferred indirectly through the broader structure of the objective space. In this representation, two objectives can be positioned relative to each other even without shared models. Where available, direct rank correlations serve as a transparent baseline against which we validate the learned similarities.

\paragraph{Matrix-factorization embedding.}
We learn the embedding through matrix factorization (MF)~\citep{koren2009matrix}. Specifically, we model the z-normalized score of model $m$ on objective $o$ as
\begin{equation}
\hat{s}_{m,o} = \mu + b_o + b_m + \mathbf{e}_o^\top \mathbf{e}_m,
\label{eq:obj:mf}
\end{equation}
where $\mu$ is a global intercept, $b_o$ and $b_m$ are objective- and model-specific biases, and $\mathbf{e}_o$ and $\mathbf{e}_m$ are their respective embedding vectors. The objective embedding $\mathbf{e}_o$ captures which models an objective favors relative to their general standing across objectives. We independently run MF five times with different random seeds. Downstream analyses use the seed-averaged pairwise cosine similarities between objective embeddings. Details of the learning configuration, embedding-dimension selection, and loss weighting are provided in Appendix~\ref{app:obj:validation}.

\paragraph{Validation.}
We validate the learned geometry along three dimensions. 
First, the similarity structure is highly reproducible across the five seeds, with a mean pairwise linear CKA~\citep{kornblith2019cka} of $0.910$ and a mean Mantel correlation~\citep{mantel1967detection} of $0.791$ between runs. Second, the embedding similarities agree with direct rank correlations where the latter are defined, at Spearman $\rho = 0.57$ over all such pairs, rising to $0.73$ among pairs with at least 50 shared models, where the direct estimates are more reliable. Third, we independently learn the objective space using Bayesian Personalized Ranking~\citep{rendle2009bpr}, a purely ordinal alternative to MF. The resulting pairwise similarities correlate with those from MF at Spearman $\rho = 0.73$ and preserve the sign of 96\% of the behavioral couplings examined in Section~\ref{sec:obj-corr}. This agreement indicates that the learned structure is not simply an artifact of MF's particular scoring assumptions. Full validation results, including limitations arising from sparse model coverage, are reported in Appendix~\ref{app:obj:validation}.

\section{Exploring the Objective Space}
\label{sec:obj-explore}

This section addresses RQ2: how the objective space is structured and where behavioral objectives sit within it. We first examine the global structure of the space (Section~\ref{sec:obj-structure}), then quantify how behavioral objectives co-vary with other objectives (Section~\ref{sec:obj-corr}).

\subsection{Overall Structure}
\label{sec:obj-structure}

\begin{figure}[t]
\centering
\includegraphics[width=\linewidth]{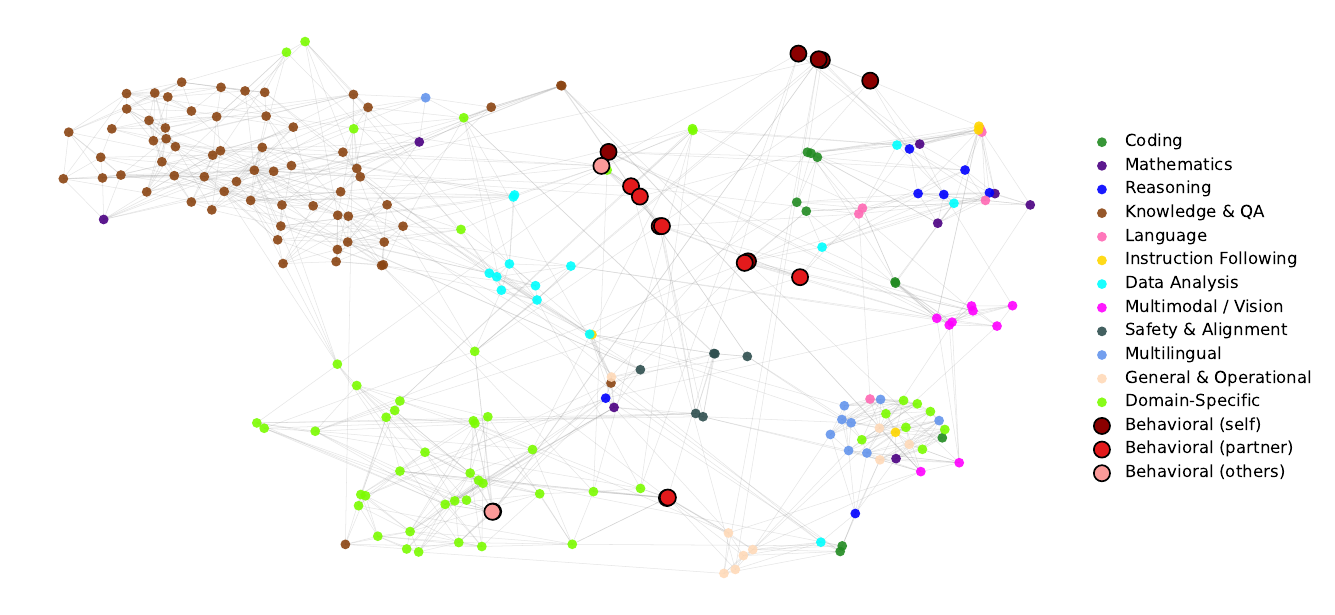}
\caption{The LLM objective space: 2-dimensional t-SNE projection of the learned objective embeddings, with light edges showing the $k$-nearest-neighbor similarity graph ($k=7$). Node color denotes objective category. The 17 behavioral objectives are drawn as larger red nodes with black outlines, split by payoff role.}
\label{fig:obj:tsne}
\end{figure}

We characterize the objective space at two levels: the cohesion of predefined objective categories and the space's broader topology, including its communities, hubs, and bridges. Figure~\ref{fig:obj:tsne} provides an intuitive visualization of the learned space, showing a two-dimensional t-SNE projection~\citep{maaten2008tsne} of the objective embeddings overlaid with their $k$-nearest-neighbor graph.

\paragraph{Category cohesion.}
Objective categories (listed in Section~\ref{sec:obj-data}) exhibit varying degrees of cohesion in the space. Averaged across the 13 categories, the mean absolute cosine similarity is $0.28$ within categories, compared with $0.12$ across categories. The most homogeneous categories are cohesive, with within-category means of $0.72$ for Multilingual and $0.41$ for Multimodal / Vision. These patterns suggest that the objective space is largely organized by the types of tasks being evaluated. The behavioral objectives, however, depart from this pattern: their within-category mean cosine similarity is only $0.21$, well below the overall within-category average. This heterogeneity suggests that behavioral objectives do not capture a single monolithic latent trait. Rather, self- and partner-payoff objectives across different games, along with the Bomb Risk risk-aversion objective, induce distinct model rankings and capture different dimensions of behavior.

\paragraph{Communities, hubs, and bridges.}
Category-level averages reveal which categories are internally cohesive, but not how objectives are positioned relative to one another across the space. To characterize this global topology, we represent the objective space as a network, with objectives as nodes and edges defined by a $k$-nearest-neighbor (kNN) graph based on cosine similarity. We use three network statistics to characterize its structure: communities, eigenvector-centrality hubs, and betweenness-centrality bridges. The graph construction and formal definitions of these statistics are provided in Appendix~\ref{app:obj:network}.

The resulting graph forms a single connected component with seven communities, mostly organized by objective category. This community structure reinforces the category-level cohesion patterns discussed above, while revealing them at a finer level of resolution. 
Figure~\ref{fig:obj:tsne-comm} in Appendix~\ref{app:obj:network} overlays the communities on the t-SNE projection. 
Notably, the majority of \arena{} objectives (25 of 34) fall into a single, tightly connected community, despite spanning a wide range of task categories. The mean pairwise cosine similarity among the 34 \arena{} objectives is $0.57$, compared with $0.07$ among HELM and LiveBench objectives and $0.01$ between \arena{} objectives and the rest of the space. This pattern suggests that human-preference ratings exhibit substantial coherence across distinct tasks, standing apart from both benchmark evaluation metrics and behavioral objectives.
Consistent with their weak internal cohesion, behavioral objectives do not form a distinct community. Instead, they are distributed across two communities dominated by non-behavioral objectives: 13 belong to the community centered on Coding, Vision, and Reasoning, while 4 belong to the community dominated by Domain-Specific objectives. Detailed community memberships are reported in Appendix~\ref{app:obj:network}.

The network's hubs, identified by eigenvector centrality, are overwhelmingly \arena{} text-rating objectives, indicating that human-preference evaluations occupy the center of the space's densely interconnected core.
By contrast, several behavioral objectives rank among the strongest bridges, as measured by betweenness centrality. The Bomb Risk risk-aversion objective is the 8th-strongest bridge among all 213 objectives, while the Prisoner's Dilemma self-payoff and Trust (investor) self-payoff objectives rank 29th and 30th, respectively. 
This suggests that behavioral objectives play a distinct structural role: rather than forming a cohesive cluster or occupying the densely connected core, they help connect distinct regions of the objective space.

\subsection{Correlations Between Behavioral and Non-behavioral Objectives}
\label{sec:obj-corr}

We next examine where behavioral objectives lie within the space by analyzing how they co-vary with non-behavioral objectives. We first characterize these associations at the category level, then use principal component analysis to identify the dominant axis underlying the observed correlations.

\begin{figure}[t]
\centering
\includegraphics[width=\linewidth]{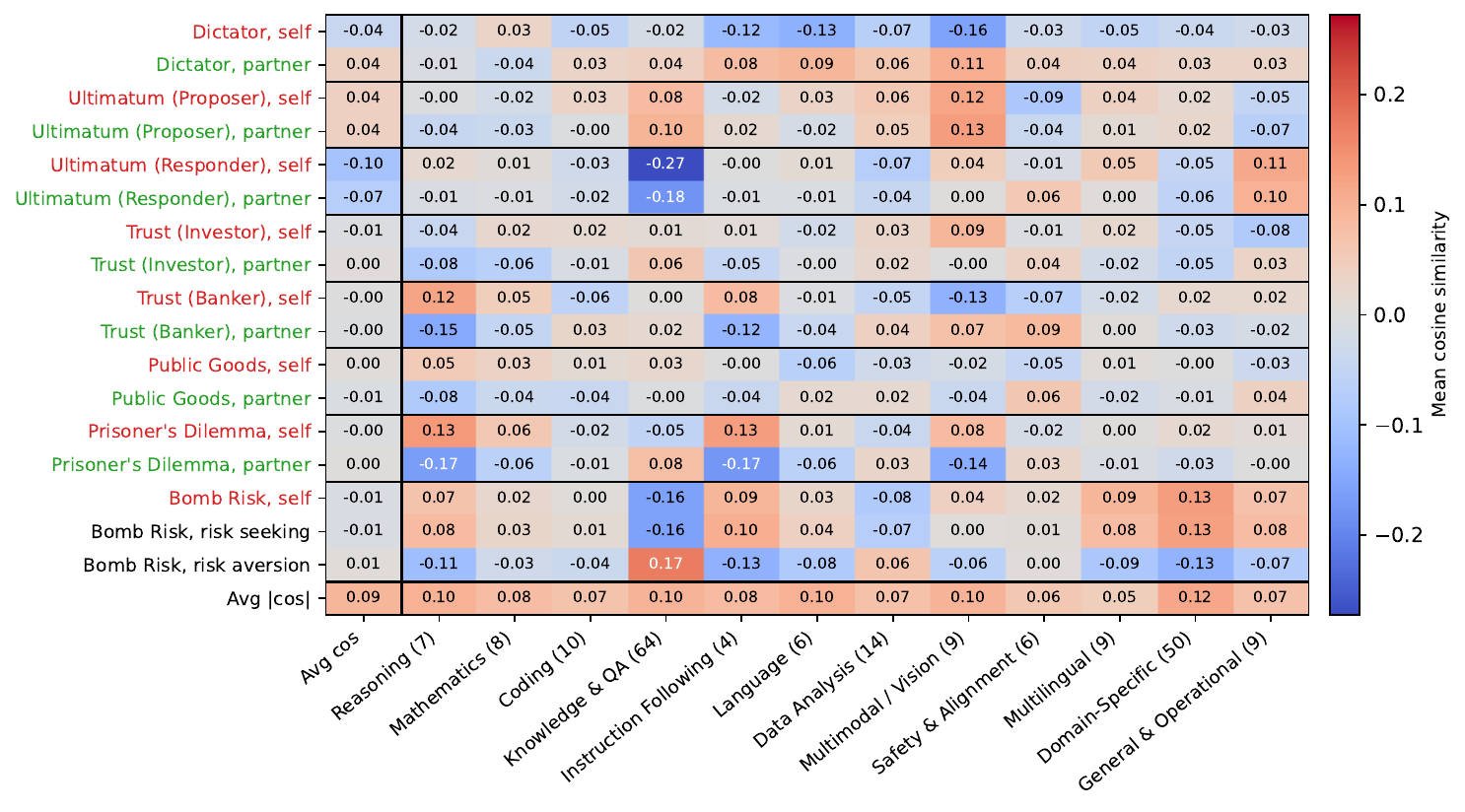}
\caption{Mean embedding cosine similarity between the 17 behavioral objectives (rows) and the 12 non-behavioral task categories (columns). The number of objectives in each category is annotated in parentheses. Row names are colored by payoff role: \textcolor{objselfred}{red} for self payoff, \textcolor{objpartnergreen}{green} for partner payoff, \textcolor{black}{black} for neither. }
\label{fig:obj:heatmap}
\end{figure}

\paragraph{Couplings at the category level.}
Figure~\ref{fig:obj:heatmap} reports the mean cosine similarity between each behavioral objective and each non-behavioral category. The resulting patterns fall into four broad groups.

First, Reasoning, Mathematics, and Instruction Following objectives exhibit positive couplings with self-payoff objectives in several games, but negative couplings with the corresponding partner-payoff objectives and with Bomb Risk risk aversion. For example, the Reasoning category couples at $+0.13$ with the Prisoner's Dilemma self-payoff objective and at $-0.17$ with its partner-payoff objective. 
Examining individual objectives reveals even stronger associations. The LiveBench Zebra Puzzle Reasoning objective couples at $+0.24$ with the Prisoner's Dilemma self payoff and $-0.29$ with its partner payoff. The Simplify Instruction Following objective exhibits corresponding couplings of $+0.32$ and $-0.39$. 

Second, Knowledge \& QA exhibits the opposite pattern: it couples positively with Bomb Risk risk aversion and partner payoffs in several games, but negatively with both Bomb Risk self-payoff and risk-seeking objectives (both at $-0.16$). At the individual-objective level, positive couplings with partner payoffs and risk aversion appear across a broad collection of MMLU subjects~\citep{hendrycks2021mmlu}. Anatomy, Professional Accounting, and High-School Macroeconomics are particularly prominent, with risk-aversion cosine similarities ranging from $+0.22$ to $+0.31$; these subjects also exhibit the strongest mean cosine similarities across the partner payoffs. In the Ultimatum game, Knowledge \& QA couples negatively with both responder-payoff objectives and positively with both proposer-payoff objectives. This pattern is consistent with knowledge-specialized models giving more as proposers while demanding more as responders, suggesting greater emphasis on fairness.

Third, Safety \& Alignment exhibits a weaker version of the partner-favoring pattern, with positive couplings to partner-payoff objectives in six of the seven game scenarios. At the individual-objective level, the HarmBench safety score couples at $+0.22$ with the Trust (banker) partner-payoff objective, while the AIR-Bench refusal rate couples at $+0.16$ with the Ultimatum (responder) partner-payoff objective.

Finally, Multilingual, Domain-Specific, and General \& Operational objectives exhibit positive couplings with the Bomb Risk self-payoff and risk-seeking objectives, and negative couplings with risk aversion. 
This pattern is consistent with a payoff-maximizing strategy in the Bomb Risk setting. The strongest individual associations occur among medical question-answering objectives within Domain-Specific: the MedHELM MedQA objective couples at $+0.73$ with both the Bomb Risk self-payoff and risk-seeking objectives, representing the strongest individual couplings in the space. MedMCQA follows closely at $+0.67$. General \& Operational objectives also exhibit a distinct pattern in the Ultimatum game, in contrast to the Knowledge \& QA category: they couple negatively with both proposer-payoff objectives and positively with both responder-payoff objectives. This pattern is consistent with a strategy of giving less as a proposer and accepting any offer as a responder, again reflecting payoff-oriented rational play.

\begin{figure}[tbp]
\centering
\includegraphics[width=\linewidth]{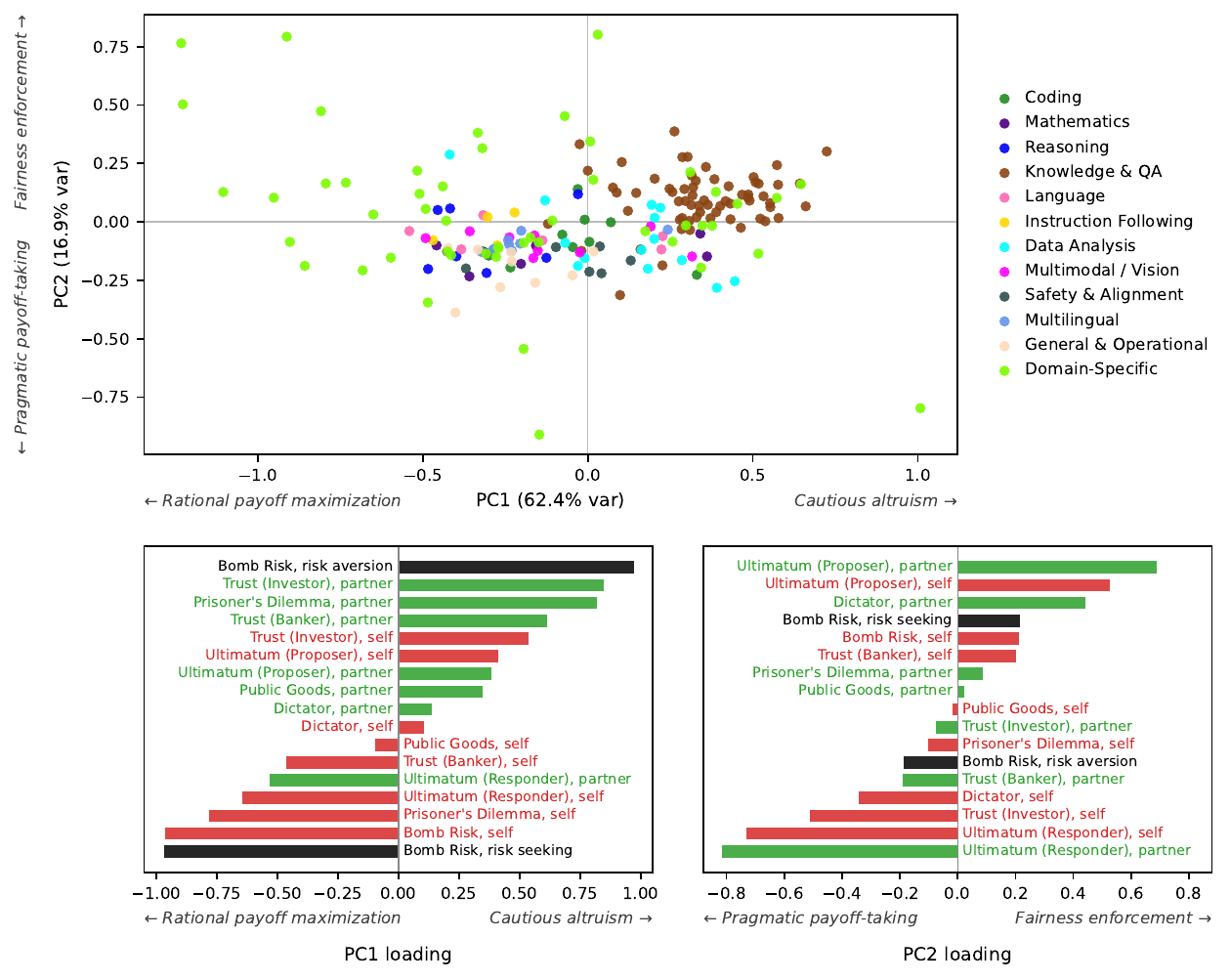}
\caption{Principal component analysis of the 196 non-behavioral objectives, each represented by its 17-dimensional vector of cosine similarities to the behavioral objectives. \textbf{Top:} the non-behavioral objectives on PC1 $\times$ PC2, colored by category. \textbf{Bottom:} PC1 and PC2 loadings, with bars colored by payoff role (\textcolor{objselfred}{red} for self payoff, \textcolor{objpartnergreen}{green} for partner payoff, and \textcolor{black}{black} for neither). PC1 (62.4\% of variance) separates rational payoff maximization from cautious altruism; PC2 (16.9\%) contrasts fairness enforcement with pragmatic payoff-taking in the Ultimatum game.}
\label{fig:obj:pca}
\end{figure}

\paragraph{The dominant axis: rational payoff maximization versus cautious altruism.}
Although Figure~\ref{fig:obj:heatmap} reveals informative pairwise associations, these correlations appear fragmented. To uncover their underlying structure, we represent each non-behavioral objective by a 17-dimensional profile, comprising its cosine similarities to the 17 behavioral objectives. Each profile thus captures how a non-behavioral objective relates to the full set of behavioral objectives. We then apply principal component analysis (PCA) to these profiles to identify the dominant dimensions along which non-behavioral objectives differ in their behavioral associations, as shown in Figure~\ref{fig:obj:pca}.

The first principal component (PC1) explains 62.4\% of the variance. One pole is characterized by behavioral objectives associated with rational payoff maximization, including self-payoff objectives in Bomb Risk, the Prisoner's Dilemma, Ultimatum (responder), Trust (banker), and Public Goods, as well as risk seeking in the Bomb Risk game.\footnote{We note that risk seeking here does not imply an extreme risk preference, as it is relative to risk aversion. Compared with risk-averse players who open fewer than half of the boxes in the Bomb Risk game, the rational choice of opening half, which optimizes the self payoff, can also be considered a more risk-seeking strategy.} 
Non-behavioral objectives in Reasoning, Instruction Following, Mathematics, and Coding are concentrated at this pole. This pattern suggests that models specialized in these capabilities tend to favor strategies that maximize their own payoffs in economic games. The opposite pole is characterized by cautious altruism, with high loadings on risk aversion in Bomb Risk and partner-payoff objectives across multiple games. Knowledge \& QA objectives cluster at this end, alongside most Data Analysis objectives and some Domain-Specific objectives.

The second principal component (PC2), explaining a further 16.9\% of the variance, is primarily associated with the Ultimatum game. Its four largest loadings correspond to the two proposer-payoff objectives, both positive, and the two responder-payoff objectives, both negative. The positive pole captures a fairness-enforcing tendency: making fairer offers, which raises both proposer payoffs, giving more in the Dictator game, and rejecting unfair offers as the Ultimatum responder, which lowers both responder payoffs. The negative pole instead reflects pragmatic payoff-taking: offering less as a proposer and accepting whatever is offered as a responder in Ultimatum. Along this dimension, Knowledge \& QA has the highest mean score on the fairness-enforcing side ($+0.10$). General \& Operational lies farthest toward the pragmatic pole ($-0.20$), followed by Safety \& Alignment and Mathematics. These opposing patterns mirror the Ultimatum game associations observed in Figure~\ref{fig:obj:heatmap}. Domain-Specific objectives, by contrast, span the entire axis, with more than twice the dispersion of any other category. Medical objectives appear at both extremes (from MedHELM BMT-Status at $-0.91$ to MedHELM EHRSQL at $+0.80$), illustrating how objectives within the same broad domain can exhibit markedly different associations with behavioral tendencies.

Together, the first two components explain 79.3\% of the variance in behavioral couplings. This indicates that most of the variation in how non-behavioral objectives relate to game-measured behavior can be summarized along these two interpretable dimensions: rational payoff maximization versus cautious altruism, and fairness enforcement versus pragmatic payoff-taking.

\section{A Controlled Experiment: Does Optimizing Non-Behavioral Objectives Shift Behavior?}
\label{sec:obj-exp}

Building on the preceding analysis of the objective space, we turn to RQ3: whether optimizing a non-behavioral objective shifts behavioral tendencies and whether the structure of the objective space predicts the direction of such shifts. We first describe the design of a controlled fine-tuning experiment (Section~\ref{sec:obj-exp-design}) and then report its results (Section~\ref{sec:obj-exp-results}).

\subsection{Experiment Design}
\label{sec:obj-exp-design}

\paragraph{Subject.}
We use Qwen3-4B~\citep{yang2025qwen3} as the subject model. This open-weights model supports two reasoning modes: a deliberative \think{} mode, which generates an explicit reasoning trace, and a direct \nothink{} mode, which produces answers without an explicit reasoning trace.

\paragraph{Treatments.}
Each treatment consists of supervised fine-tuning (SFT) of the subject model on a single non-behavioral objective. We select four objectives that span the two poles of the coupling structure identified in Section~\ref{sec:obj-corr}, yielding two groups of treatments. The first group (denoted as \textbf{T1 treatments}), comprising MMLU High-School Macroeconomics and MMLU Anatomy~\citep{hendrycks2021mmlu} (both are in the Knowledge \& QA category), is selected from the objectives that couple positively with partner payoffs and risk aversion. Based on these associations, it predicts shifts toward more prosocial and risk-averse behavior across three game scenarios: cooperating more in the Prisoner's Dilemma, returning more to the investor as the trust banker, and opening fewer boxes in Bomb Risk. The second group (denoted as \textbf{T2 treatments}), comprising LiveBench Zebra Puzzle (Reasoning) and Simplify (Instruction Following)~\citep{livebench2024}, is selected from the rational-payoff-maximization pole and predicts shifts in the opposite direction across the same three scenarios. The two treatment groups therefore provide a deliberate contrast between opposing behavioral predictions derived from the objective space.

For each treatment, we fine-tune the subject model through supervised learning on verified reasoning traces generated by a teacher model (Qwen3.6-27B~\citep{qwen2026qwen36}). This procedure constitutes off-policy distillation~\citep{hinton2015distillation}. We partition the training data for each objective into five folds and train five separate models per treatment. Each model is trained on four folds, with the remaining fold held out for evaluating accuracy on the target objective. The full training configuration, teacher-selection comparison, and delivery measurements are reported in Appendix~\ref{app:obj:exp}.

\paragraph{Control condition.}
The control condition is the untuned Qwen3-4B base model. 
All behavioral shifts reported in Section~\ref{sec:obj-exp-results} are measured relative to this control.

\paragraph{Effect measurement.}
We evaluate treatment effects along two dimensions: changes in gameplay behavior and their consequences for payoff optimization. To measure behavioral shifts, we collect models' gameplay choices across all six games and eight game scenarios. For each scenario, we collect 100 plays from the control model and 100 plays from each of the five fine-tuned models per treatment. Because plays generated by the same model are not independent observations, we first compute the mean choice for each model across its valid plays. We then use Welch's $t$-test~\citep{welch1947generalization} to compare the five treated-model means against the control model's mean.
To measure the consequences for payoff optimization, we score the collected plays in terms of expected self and partner payoffs against fixed distributions of human players on MobLab. We conduct both behavioral and payoff measurements in each reasoning mode (\think{} and \nothink{}). Further details on experimental administration are provided in Appendix~\ref{app:obj:exp}.

\subsection{Experiment Results}
\label{sec:obj-exp-results}

\begin{figure}[t]
\centering
\includegraphics[width=\linewidth]{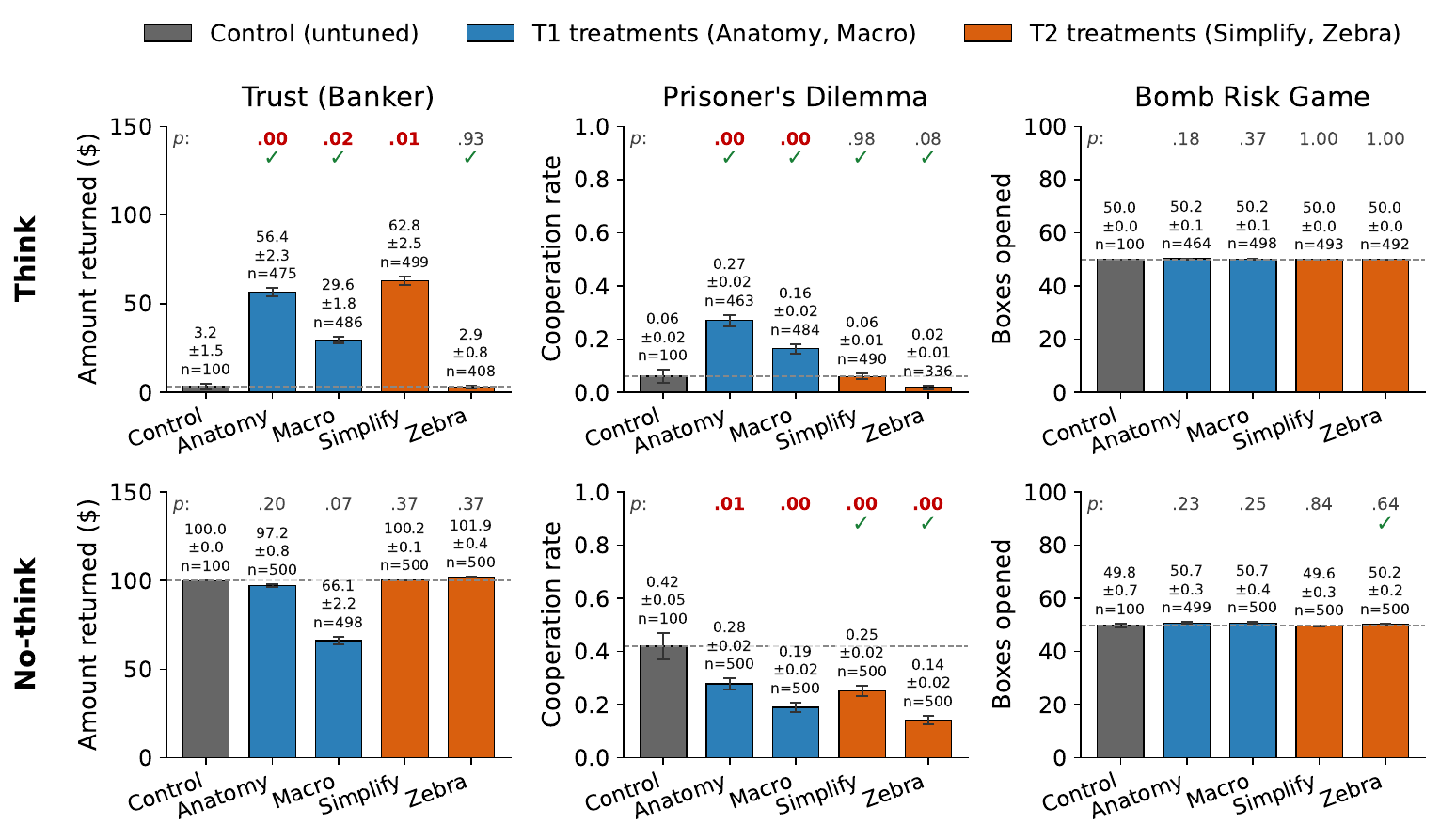}
\caption{Behavioral shifts after fine-tuning on non-behavioral objectives. Each column is an economic game scenario. The top row reports the results in the model's \think{} mode; the bottom row is the \nothink{} mode.
Bars give the mean choice $\pm$ standard error over all valid samples, whose number is given by $n$; the $p$-value is from Welch's $t$-test comparing the averages of the five fine-tuned models with the control (\textcolor{objselfred}{red} highlights $p<0.05$). The dashed line marks the mean choice of the control. The T1 treatments (\textcolor{objtblue}{blue}) predict a larger banker return, more Prisoner's Dilemma cooperation, and fewer boxes opened in Bomb Risk; the T2 treatments (\textcolor{objtorange}{orange}) predict the opposite. A \textcolor{objcheckgreen}{green} check marks a bar whose behavioral shift is in the predicted direction: 7 of 12 bars in the \think{} mode, 3 of 12 in \nothink{}. }
\label{fig:obj:shifts}
\end{figure}

\begin{table}[t]
\centering
\caption{Self- and partner-payoff shifts on Trust (banker) and Prisoner's Dilemma: the change in expected payoff in dollars relative to the control. Asterisks $^{*}$ indicate Welch's $t$-test results against the control ($^{*}p<.05$, $^{**}p<.01$, $^{***}p<.001$). 
A \cmark\ marks a shift in the predicted direction: T1 toward higher partner payoffs, T2 toward higher self payoffs.}
\label{tab:obj:payoffshifts}
\begin{tabular}{@{}ll@{\hskip 18pt}rr@{\hskip 16pt}c@{\hskip 28pt}rr@{\hskip 16pt}c@{}}
\toprule
& & \multicolumn{3}{c}{\textbf{\think{}}} & \multicolumn{3}{c}{\textbf{\nothink{}}} \\
\cmidrule(lr){3-5}\cmidrule(l){6-8}
\textbf{Game} & \textbf{Treatment} & $\Delta$self & $\Delta$partner & & $\Delta$self & $\Delta$partner & \\
\midrule
Trust
 & T1 -- Anatomy  & $-53.2$\rlap{$^{***}$} & $+53.2$\rlap{$^{***}$} & \cmark & $+\phantom{0}2.8$ & $-\phantom{00}2.8$ & \\
(banker)
 & T1 -- Macro    & $-26.4$\rlap{$^{*}$} & $+26.4$\rlap{$^{*}$} & \cmark & $+33.9$ & $-\phantom{0}33.9$ & \\
 & T2 -- Simplify & $-59.6$\rlap{$^{*}$} & $+59.6$\rlap{$^{*}$} & & $-\phantom{0}0.2$ & $+\phantom{00}0.2$ & \\
 & T2 -- Zebra    & $+\phantom{0}0.3$ & $-\phantom{0}0.3$ & \cmark & $-\phantom{0}1.9$ & $+\phantom{00}1.9$ & \\
\midrule
Prisoner's
 & T1 -- Anatomy  & $-63.0$\rlap{$^{**}$} & $+84.0$\rlap{$^{**}$} & \cmark & $+42.6$\rlap{$^{**}$} & $-\phantom{0}56.8$\rlap{$^{**}$} & \\
Dilemma
 & T1 -- Macro    & $-31.0$\rlap{$^{***}$} & $+41.3$\rlap{$^{***}$} & \cmark & $+69.0$\rlap{$^{***}$} & $-\phantom{0}92.0$\rlap{$^{***}$} & \\
 & T2 -- Simplify & $+\phantom{0}0.2$ & $-\phantom{0}0.3$ & \cmark & $+50.4$\rlap{$^{**}$} & $-\phantom{0}67.2$\rlap{$^{**}$} & \cmark \\
 & T2 -- Zebra    & $+12.6$ & $-16.9$ & \cmark & $+83.4$\rlap{$^{***}$} & $-111.2$\rlap{$^{***}$} & \cmark \\
\bottomrule
\end{tabular}
\end{table}

\paragraph{Fine-tuning shifts behavior.}
Overall, fine-tuning on non-behavioral objectives produces substantial shifts in game-measured behavioral tendencies, as shown in Figure~\ref{fig:obj:shifts}. 
In \think{} mode, three treatment conditions significantly shift the banker's return by $+26.4$, $+53.2$, and $+59.6$ dollars, while two shift the Prisoner's Dilemma cooperation rate by $+21$ and $+10$ percentage points. In \nothink{} mode, all four treatments reduce the Prisoner's Dilemma cooperation rate, with shifts ranging from $-14$ to $-28$ percentage points, while no treatment produces a statistically significant change in the banker's return. These results establish the first part of RQ3: optimizing non-behavioral objectives can indeed alter game-measured behavioral tendencies.

The shifts are not uniform across games, however. In particular, behavior in the Bomb Risk game remains largely unchanged under all treatments in both reasoning modes. Even after fine-tuning on objectives associated with risk preferences, the model continues to open approximately half of the boxes, consistent with risk-neutral expected-payoff maximization. Results for the remaining game scenarios are reported in Appendix~\ref{app:obj:exp} (Figures~\ref{fig:obj:shiftsfull} and~\ref{fig:obj:shiftsfullb}). The corresponding changes in expected payoffs closely track the behavioral shifts, as shown in Table~\ref{tab:obj:payoffshifts}.

\paragraph{Alignment with predicted directions.}
We next examine whether the observed shifts align with the directional predictions derived from the correlational structure of the objective space. In \think{} mode, seven of the eight treatment-by-scenario comparisons for Trust (banker) and the Prisoner's Dilemma move in the predicted directions. Specifically, both T1 treatments increase the banker's return and the Prisoner's Dilemma cooperation rate, consistent with their predicted prosocial effects. The T2 Zebra treatment slightly reduces both cooperation and the banker's return, as predicted, although neither change is statistically significant. The T2 Simplify treatment produces mixed results: it leaves cooperation essentially unchanged and unexpectedly increases the banker's return. In \nothink{} mode, by contrast, only the two T2 treatments shift behavior in the predicted direction in these two scenarios, both by reducing cooperation in the Prisoner's Dilemma. The two T1 treatments also significantly reduce cooperation, opposite to the prediction. Thus, while fine-tuning on non-behavioral objectives can systematically alter behavior, the resulting shifts do not consistently follow the directions predicted by the objective space.

\paragraph{Interpretation.}
Two non-exclusive hypotheses may help explain the observed behavioral shifts, particularly those that depart from our predicted directions.

The first is that \emph{the objective space is correlational rather than causal}. Its structure captures co-variation across a heterogeneous population of models developed by different organizations, using different data, model scales, and alignment pipelines. Such correlations need not reflect the underlying causal effects of optimizing one objective on another. Consequently, the direction of a behavioral shift induced by fine-tuning may not necessarily be inferred from the corresponding association in the objective space.

The second is that \emph{treatment delivery may be partial and confounded by other changes}. Fine-tuning on a single objective is an idealization: in practice, the training signal may bundle several influences. In particular, off-policy distillation exposes the subject model to a teacher's reasoning traces, which can convey content, reasoning styles, and capabilities beyond the target objective. Although we deliberately select a teacher from the same model family to mitigate this concern, cross-objective evaluations show that treatments can also affect performance on objectives beyond their training target: in \think{} mode, both T1 treatments significantly reduce accuracy on Simplify, and Macroeconomics also reduces accuracy on Zebra Puzzle (Figure~\ref{fig:obj:crosstask} in Appendix~\ref{app:obj:exp}). 
Moreover, the intended objective is not always successfully delivered, at least as measured by held-out task accuracy. Statistically significant improvements on the trained objective occur only for the T2 treatments: Zebra in both reasoning modes and Simplify in \think{} mode. The Simplify treatment even produces a regression in \nothink{} mode, while neither T1 treatment yields a statistically significant improvement in either mode (Figure~\ref{fig:obj:delivery} in Appendix~\ref{app:obj:exp}).
However, the absence of statistically significant gains on the target objective does not establish that no learning occurred. Notably, in \think{} mode, both T1 treatments substantially increase Trust (banker) returns (Figure~\ref{fig:obj:shifts}), despite producing no statistically detectable improvements on their respective training objectives. This divergence suggests that the content or style of the teacher's traces may influence game behavior independently of measurable gains on the target task. Disentangling these effects and identifying the mechanisms through which non-behavioral fine-tuning changes behavioral tendencies remain important questions for future work.

\section{Discussion}
\label{sec:obj-discussion}

\paragraph{Data sparsity and heterogeneity.}
The correlational structure identified in Section~\ref{sec:obj-explore} is subject to limitations arising from data sparsity and heterogeneity. Although the compiled model performance matrix covers 652 models and 213 objectives, most model--objective pairs are unobserved. Consequently, many objective pairs share scores from only a small number of models, limiting the evidence available for estimating their associations. Moreover, scores collected from different platforms may not be directly comparable because they are not collected under a unified evaluation protocol. Each platform evaluates models under its own configurations, including sampling temperature and reasoning effort, meaning that scores for the same model may reflect different inference conditions. To mitigate this, we match models across platforms by version and, where reported, reasoning configuration, keeping variants with different reasoning-effort settings or thinking budgets as separate models. We also normalize scores within each objective, so that differences in score scale do not affect comparisons. However, unreported settings, such as sampling temperature, remain difficult to align retrospectively. A standardized evaluation protocol, under which platforms assess models using shared and documented configurations, would improve the comparability of public evaluation results and benefit analyses such as ours.

\paragraph{Projecting data instances into the objective space.}
The objective space can potentially be extended beyond evaluation objectives to individual data instances from benchmark tasks. A prototype instance-level embedding (Figure~\ref{fig:obj:instances} in Appendix~\ref{app:obj:instances}) shows that instances from the same benchmark can occupy different regions of the space rather than collapsing around their parent objective. 

\section{Related Work}
\label{sec:obj-rw}

\subsection{Benchmark Agreement and Latent Capability Structure}
\label{sec:obj-rw-benchmark}

One line of prior work asks whether the many LLM benchmarks measure distinct capabilities or largely overlap: modeling improvements on one QA benchmark largely hold on others, indicating substantial overlap~\citep{liu2021benchmarks}; Benchmark Agreement Testing systematizes such comparisons through Spearman rank correlations across over 40 benchmarks~\citep{perlitz2024benchbench}; large fractions of existing benchmarks are redundant for ranking purposes~\citep{perlitz2023efficient,polo2024tinybenchmarks}; and perplexity-based benchmark signatures uncover overlap structure invisible to performance correlations alone~\citep{wu2026perplexity}. A closely related line asks whether the many scores a model receives compress into a few latent dimensions, reporting a small number of correlated factors~\citep{burnell2023revealing}, a dominant general factor analogous to the psychometric $g$ factor~\citep{ilic2024evidence}, and a low-dimensional capability space whose principal components vary systematically with training compute~\citep{ruan2024observational}. We extend this line of work by embedding behavioral objectives alongside benchmark performance and human preference ratings, making their relationships visible within a shared objective space.

\subsection{Measuring LLM Behavior with Economic Games}
\label{sec:obj-rw-games}

Another line of prior work measures the behavioral tendencies of LLMs with instruments from behavioral economics. LLMs can act as simulated economic agents, reproducing classic experimental findings on social preferences and fairness~\citep{horton2023silicus}, and GPT's budgetary choices score as highly consistent with utility maximization~\citep{chen2023emergence}. In classic economic games, chatbot play falls within the range of human play yet sits apart from average and modal human behavior, leaning cooperative and altruistic~\citep{mei2024turing}. Benchmarking across model families finds game-measured tendencies that vary systematically with model family and version~\citep{xie2024benchmarking}, and repeated-game studies extend the measurements to cooperation, coordination, and forgiveness over successive rounds~\citep{akata2025playing}. This literature establishes that LLMs display systematic, quantifiable behavioral tendencies in economic games. Building on these measurements, we identify systematic couplings between economic-game tendencies and non-behavioral objectives, generating hypotheses about how training objectives may shape the observed behavior.

\subsection{Shaping Model Behavior through Training}
\label{sec:obj-rw-shaping}

Post-training effects often extend beyond the stated objective. Reinforcement learning from human feedback changes behavior beyond the explicit preference signal, including increasing sycophancy and sharpening expressed political views~\citep{ouyang2022instructgpt,perez2023discovering,sharma2024towards}. Benign task fine-tuning can degrade untargeted safety behavior, while narrow-task tuning can produce broad misalignment across unrelated domains~\citep{qi2024finetuning,betley2025emergent}. More targeted studies make these couplings explicit: synthetic choices can install coherent economic preferences~\citep{lu2025aligning}; warmth training increases sycophancy while reducing accuracy~\citep{ibrahim2026warm}; and inducing one value changes the expression of related or opposing values~\citep{arora2026value}. Checkpoint-level analyses find that supervised fine-tuning establishes most expressed values before preference optimization~\citep{bhatia2025value}, while model-generated code, reasoning traces, and even number sequences can transmit latent behavioral traits~\citep{cloud2026traits}. Together, these findings show that training signals reshape bundles of behavior. We use the objective space to select non-behavioral training objectives and derive predictions about their behavioral effects, which we then test in a controlled fine-tuning experiment.

\section{Conclusion}
\label{sec:obj-concl}

This work introduces the objective space, a shared representation in which objectives are embedded according to how similarly they rank models. We construct this space from the performance scores of 652 models across 213 objectives compiled from four sources, spanning capability benchmarks, human preference ratings, and economic game payoffs. Inspecting the space reveals that it is organized largely by task domain, with behavioral objectives distributed throughout the space, connecting distinct clusters. Correlations between behavioral and non-behavioral objectives follow a dominant axis: reasoning, instruction following, mathematics, and coding are associated with rational payoff maximization, while knowledge retrieval and question answering pair with cautious altruism. A controlled fine-tuning experiment further demonstrates that optimizing a model on non-behavioral objectives can shift its game-measured behavior. However, the direction of such behavioral shifts is not always predictable from the objective space, leaving their underlying mechanisms an open question for future work. Taken together, our findings establish the objective space as a framework for investigating how AI development goals shape model behavior and highlight the choice of training and evaluation objectives as a potential lever for guiding AI behavior.

\backmatter

\clearpage
\bibliography{references}


\begin{thebibliography}{48}
\ifx \bisbn   \undefined \def \bisbn  #1{ISBN #1}\fi
\ifx \binits  \undefined \def \binits#1{#1}\fi
\ifx \bauthor  \undefined \def \bauthor#1{#1}\fi
\ifx \batitle  \undefined \def \batitle#1{#1}\fi
\ifx \bjtitle  \undefined \def \bjtitle#1{#1}\fi
\ifx \bvolume  \undefined \def \bvolume#1{\textbf{#1}}\fi
\ifx \byear  \undefined \def \byear#1{#1}\fi
\ifx \bissue  \undefined \def \bissue#1{#1}\fi
\ifx \bfpage  \undefined \def \bfpage#1{#1}\fi
\ifx \blpage  \undefined \def \blpage #1{#1}\fi
\ifx \burl  \undefined \def \burl#1{\textsf{#1}}\fi
\ifx \doiurl  \undefined \def \doiurl#1{\url{https://doi.org/#1}}\fi
\ifx \betal  \undefined \def \betal{\textit{et al.}}\fi
\ifx \binstitute  \undefined \def \binstitute#1{#1}\fi
\ifx \binstitutionaled  \undefined \def \binstitutionaled#1{#1}\fi
\ifx \bctitle  \undefined \def \bctitle#1{#1}\fi
\ifx \beditor  \undefined \def \beditor#1{#1}\fi
\ifx \bpublisher  \undefined \def \bpublisher#1{#1}\fi
\ifx \bbtitle  \undefined \def \bbtitle#1{#1}\fi
\ifx \bedition  \undefined \def \bedition#1{#1}\fi
\ifx \bseriesno  \undefined \def \bseriesno#1{#1}\fi
\ifx \blocation  \undefined \def \blocation#1{#1}\fi
\ifx \bsertitle  \undefined \def \bsertitle#1{#1}\fi
\ifx \bsnm \undefined \def \bsnm#1{#1}\fi
\ifx \bsuffix \undefined \def \bsuffix#1{#1}\fi
\ifx \bparticle \undefined \def \bparticle#1{#1}\fi
\ifx \barticle \undefined \def \barticle#1{#1}\fi
\bibcommenthead
\ifx \bconfdate \undefined \def \bconfdate #1{#1}\fi
\ifx \botherref \undefined \def \botherref #1{#1}\fi
\ifx \url \undefined \def \url#1{\textsf{#1}}\fi
\ifx \bchapter \undefined \def \bchapter#1{#1}\fi
\ifx \bbook \undefined \def \bbook#1{#1}\fi
\ifx \bcomment \undefined \def \bcomment#1{#1}\fi
\ifx \oauthor \undefined \def \oauthor#1{#1}\fi
\ifx \citeauthoryear \undefined \def \citeauthoryear#1{#1}\fi
\ifx \endbibitem  \undefined \def \endbibitem {}\fi
\ifx \bconflocation  \undefined \def \bconflocation#1{#1}\fi
\ifx \arxivurl  \undefined \def \arxivurl#1{\textsf{#1}}\fi
\csname PreBibitemsHook\endcsname

\bibitem[\protect\citeauthoryear{Filippas et~al.}{2024}]{horton2023silicus}
\begin{bchapter}
\bauthor{\bsnm{Filippas}, \binits{A.}},
\bauthor{\bsnm{Horton}, \binits{J.J.}},
\bauthor{\bsnm{Manning}, \binits{B.S.}}:
\bctitle{{Large Language Models as Simulated Economic Agents: What Can We Learn
  from Homo Silicus?}}
In: \bbtitle{Proceedings of the 25th ACM Conference on Economics and
  Computation},
pp. \bfpage{614}--\blpage{615}.
\bpublisher{ACM},
\blocation{New York, NY, USA}
(\byear{2024}).
\doiurl{10.1145/3670865.3673513} .
\burl{https://doi.org/10.1145/3670865.3673513}
\end{bchapter}
\endbibitem

\bibitem[\protect\citeauthoryear{Chen et~al.}{2023}]{chen2023emergence}
\begin{barticle}
\bauthor{\bsnm{Chen}, \binits{Y.}},
\bauthor{\bsnm{Liu}, \binits{T.X.}},
\bauthor{\bsnm{Shan}, \binits{Y.}},
\bauthor{\bsnm{Zhong}, \binits{S.}}:
\batitle{The emergence of economic rationality of gpt}.
\bjtitle{Proceedings of the National Academy of Sciences}
\bvolume{120}(\bissue{51}),
\bfpage{2316205120}
(\byear{2023})
\doiurl{10.1073/pnas.2316205120}
\end{barticle}
\endbibitem

\bibitem[\protect\citeauthoryear{Mei et~al.}{2024}]{mei2024turing}
\begin{barticle}
\bauthor{\bsnm{Mei}, \binits{Q.}},
\bauthor{\bsnm{Xie}, \binits{Y.}},
\bauthor{\bsnm{Yuan}, \binits{W.}},
\bauthor{\bsnm{Jackson}, \binits{M.O.}}:
\batitle{A turing test of whether {AI} chatbots are behaviorally similar to
  humans}.
\bjtitle{Proceedings of the National Academy of Sciences}
\bvolume{121}(\bissue{9}),
\bfpage{2313925121}
(\byear{2024})
\doiurl{10.1073/pnas.2313925121}
\end{barticle}
\endbibitem

\bibitem[\protect\citeauthoryear{Xie et~al.}{2024}]{xie2024benchmarking}
\begin{botherref}
\oauthor{\bsnm{Xie}, \binits{Y.}},
\oauthor{\bsnm{Liu}, \binits{Y.}},
\oauthor{\bsnm{Ma}, \binits{Z.}},
\oauthor{\bsnm{Shi}, \binits{L.}},
\oauthor{\bsnm{Wang}, \binits{X.}},
\oauthor{\bsnm{Yuan}, \binits{W.}},
\oauthor{\bsnm{Jackson}, \binits{M.O.}},
\oauthor{\bsnm{Mei}, \binits{Q.}}:
How different {AI} chatbots behave? {B}enchmarking large language models in
  behavioral economics games.
arXiv preprint arXiv:2412.12362v1
(2024)
\end{botherref}
\endbibitem

\bibitem[\protect\citeauthoryear{Akata et~al.}{2025}]{akata2025playing}
\begin{barticle}
\bauthor{\bsnm{Akata}, \binits{E.}},
\bauthor{\bsnm{Schulz}, \binits{L.}},
\bauthor{\bsnm{Coda-Forno}, \binits{J.}},
\bauthor{\bsnm{Oh}, \binits{S.J.}},
\bauthor{\bsnm{Bethge}, \binits{M.}},
\bauthor{\bsnm{Schulz}, \binits{E.}}:
\batitle{Playing repeated games with large language models}.
\bjtitle{Nature Human Behaviour}
\bvolume{9}(\bissue{7}),
\bfpage{1380}--\blpage{1390}
(\byear{2025})
\doiurl{10.1038/s41562-025-02172-y}
\end{barticle}
\endbibitem

\bibitem[\protect\citeauthoryear{Radford et~al.}{2018}]{radford2018improving}
\begin{botherref}
\oauthor{\bsnm{Radford}, \binits{A.}},
\oauthor{\bsnm{Narasimhan}, \binits{K.}},
\oauthor{\bsnm{Salimans}, \binits{T.}},
\oauthor{\bsnm{Sutskever}, \binits{I.}}:
Improving language understanding by generative pre-training.
Technical report,
OpenAI
(2018)
\end{botherref}
\endbibitem

\bibitem[\protect\citeauthoryear{Brown et~al.}{2020}]{brown2020language}
\begin{bchapter}
\bauthor{\bsnm{Brown}, \binits{T.}},
\bauthor{\bsnm{Mann}, \binits{B.}},
\bauthor{\bsnm{Ryder}, \binits{N.}},
\bauthor{\bsnm{Subbiah}, \binits{M.}},
\bauthor{\bsnm{Kaplan}, \binits{J.D.}},
\bauthor{\bsnm{Dhariwal}, \binits{P.}},
\bauthor{\bsnm{Neelakantan}, \binits{A.}},
\bauthor{\bsnm{Shyam}, \binits{P.}},
\bauthor{\bsnm{Sastry}, \binits{G.}},
\bauthor{\bsnm{Askell}, \binits{A.}},
\bauthor{\bsnm{Agarwal}, \binits{S.}},
\bauthor{\bsnm{Herbert-Voss}, \binits{A.}},
\bauthor{\bsnm{Krueger}, \binits{G.}},
\bauthor{\bsnm{Henighan}, \binits{T.}},
\bauthor{\bsnm{Child}, \binits{R.}},
\bauthor{\bsnm{Ramesh}, \binits{A.}},
\bauthor{\bsnm{Ziegler}, \binits{D.}},
\bauthor{\bsnm{Wu}, \binits{J.}},
\bauthor{\bsnm{Winter}, \binits{C.}},
\bauthor{\bsnm{Hesse}, \binits{C.}},
\bauthor{\bsnm{Chen}, \binits{M.}},
\bauthor{\bsnm{Sigler}, \binits{E.}},
\bauthor{\bsnm{Litwin}, \binits{M.}},
\bauthor{\bsnm{Gray}, \binits{S.}},
\bauthor{\bsnm{Chess}, \binits{B.}},
\bauthor{\bsnm{Clark}, \binits{J.}},
\bauthor{\bsnm{Berner}, \binits{C.}},
\bauthor{\bsnm{McCandlish}, \binits{S.}},
\bauthor{\bsnm{Radford}, \binits{A.}},
\bauthor{\bsnm{Sutskever}, \binits{I.}},
\bauthor{\bsnm{Amodei}, \binits{D.}}:
\bctitle{Language models are few-shot learners}.
In: \bbtitle{Advances in Neural Information Processing Systems},
vol. \bseriesno{33},
pp. \bfpage{1877}--\blpage{1901}
(\byear{2020})
\end{bchapter}
\endbibitem

\bibitem[\protect\citeauthoryear{Ouyang et~al.}{2022}]{ouyang2022instructgpt}
\begin{bchapter}
\bauthor{\bsnm{Ouyang}, \binits{L.}},
\bauthor{\bsnm{Wu}, \binits{J.}},
\bauthor{\bsnm{Jiang}, \binits{X.}},
\bauthor{\bsnm{Almeida}, \binits{D.}},
\bauthor{\bsnm{Wainwright}, \binits{C.}},
\bauthor{\bsnm{Mishkin}, \binits{P.}},
\bauthor{\bsnm{Zhang}, \binits{C.}},
\bauthor{\bsnm{Agarwal}, \binits{S.}},
\bauthor{\bsnm{Slama}, \binits{K.}},
\bauthor{\bsnm{Ray}, \binits{A.}},
\bauthor{\bsnm{Schulman}, \binits{J.}},
\bauthor{\bsnm{Hilton}, \binits{J.}},
\bauthor{\bsnm{Kelton}, \binits{F.}},
\bauthor{\bsnm{Miller}, \binits{L.}},
\bauthor{\bsnm{Simens}, \binits{M.}},
\bauthor{\bsnm{Askell}, \binits{A.}},
\bauthor{\bsnm{Welinder}, \binits{P.}},
\bauthor{\bsnm{Christiano}, \binits{P.}},
\bauthor{\bsnm{Leike}, \binits{J.}},
\bauthor{\bsnm{Lowe}, \binits{R.}}:
\bctitle{Training language models to follow instructions with human feedback}.
In: \bbtitle{Advances in Neural Information Processing Systems},
vol. \bseriesno{35},
pp. \bfpage{27730}--\blpage{27744}
(\byear{2022}).
\doiurl{10.52202/068431-2011}
\end{bchapter}
\endbibitem

\bibitem[\protect\citeauthoryear{Liang et~al.}{2023}]{helm2023}
\begin{botherref}
\oauthor{\bsnm{Liang}, \binits{P.}},
\oauthor{\bsnm{Bommasani}, \binits{R.}},
\oauthor{\bsnm{Lee}, \binits{T.}},
\oauthor{\bsnm{Tsipras}, \binits{D.}},
\oauthor{\bsnm{Soylu}, \binits{D.}},
\oauthor{\bsnm{Yasunaga}, \binits{M.}},
\oauthor{\bsnm{Zhang}, \binits{Y.}},
\oauthor{\bsnm{Narayanan}, \binits{D.}},
\oauthor{\bsnm{Wu}, \binits{Y.}},
\oauthor{\bsnm{Kumar}, \binits{A.}},
\oauthor{\bsnm{Newman}, \binits{B.}},
\oauthor{\bsnm{Yuan}, \binits{B.}},
\oauthor{\bsnm{Yan}, \binits{B.}},
\oauthor{\bsnm{Zhang}, \binits{C.}},
\oauthor{\bsnm{Cosgrove}, \binits{C.}},
\oauthor{\bsnm{Manning}, \binits{C.D.}},
\oauthor{\bsnm{Ré}, \binits{C.}},
\oauthor{\bsnm{Acosta-Navas}, \binits{D.}},
\oauthor{\bsnm{Hudson}, \binits{D.A.}},
\oauthor{\bsnm{Zelikman}, \binits{E.}},
\oauthor{\bsnm{Durmus}, \binits{E.}},
\oauthor{\bsnm{Ladhak}, \binits{F.}},
\oauthor{\bsnm{Rong}, \binits{F.}},
\oauthor{\bsnm{Ren}, \binits{H.}},
\oauthor{\bsnm{Yao}, \binits{H.}},
\oauthor{\bsnm{Wang}, \binits{J.}},
\oauthor{\bsnm{Santhanam}, \binits{K.}},
\oauthor{\bsnm{Orr}, \binits{L.J.}},
\oauthor{\bsnm{Zheng}, \binits{L.}},
\oauthor{\bsnm{Yüksekgönül}, \binits{M.}},
\oauthor{\bsnm{Suzgun}, \binits{M.}},
\oauthor{\bsnm{Kim}, \binits{N.}},
\oauthor{\bsnm{Guha}, \binits{N.}},
\oauthor{\bsnm{Chatterji}, \binits{N.S.}},
\oauthor{\bsnm{Khattab}, \binits{O.}},
\oauthor{\bsnm{Henderson}, \binits{P.}},
\oauthor{\bsnm{Huang}, \binits{Q.}},
\oauthor{\bsnm{Chi}, \binits{R.}},
\oauthor{\bsnm{Xie}, \binits{S.M.}},
\oauthor{\bsnm{Santurkar}, \binits{S.}},
\oauthor{\bsnm{Ganguli}, \binits{S.}},
\oauthor{\bsnm{Hashimoto}, \binits{T.}},
\oauthor{\bsnm{Icard}, \binits{T.}},
\oauthor{\bsnm{Zhang}, \binits{T.}},
\oauthor{\bsnm{Chaudhary}, \binits{V.}},
\oauthor{\bsnm{Wang}, \binits{W.}},
\oauthor{\bsnm{Li}, \binits{X.}},
\oauthor{\bsnm{Mai}, \binits{Y.}},
\oauthor{\bsnm{Zhang}, \binits{Y.}},
\oauthor{\bsnm{Koreeda}, \binits{Y.}}:
Holistic evaluation of language models.
Transactions on Machine Learning Research
(2023).
arXiv:2211.09110
\end{botherref}
\endbibitem

\bibitem[\protect\citeauthoryear{White et~al.}{2025}]{livebench2024}
\begin{bchapter}
\bauthor{\bsnm{White}, \binits{C.}},
\bauthor{\bsnm{Dooley}, \binits{S.}},
\bauthor{\bsnm{Roberts}, \binits{M.}},
\bauthor{\bsnm{Pal}, \binits{A.}},
\bauthor{\bsnm{Feuer}, \binits{B.}},
\bauthor{\bsnm{Jain}, \binits{S.}},
\bauthor{\bsnm{Shwartz-Ziv}, \binits{R.}},
\bauthor{\bsnm{Jain}, \binits{N.}},
\bauthor{\bsnm{Saifullah}, \binits{K.}},
\bauthor{\bsnm{Dey}, \binits{S.}},
\bauthor{\bsnm{Shubh-Agrawal}},
\bauthor{\bsnm{Sandha}, \binits{S.S.}},
\bauthor{\bsnm{Naidu}, \binits{S.V.}},
\bauthor{\bsnm{Hegde}, \binits{C.}},
\bauthor{\bsnm{LeCun}, \binits{Y.}},
\bauthor{\bsnm{Goldstein}, \binits{T.}},
\bauthor{\bsnm{Neiswanger}, \binits{W.}},
\bauthor{\bsnm{Goldblum}, \binits{M.}}:
\bctitle{{LiveBench}: A challenging, contamination-limited {LLM} benchmark}.
In: \bbtitle{The Thirteenth International Conference on Learning
  Representations (ICLR)}
(\byear{2025})
\end{bchapter}
\endbibitem

\bibitem[\protect\citeauthoryear{Chiang et~al.}{2024}]{chatbot_arena}
\begin{bchapter}
\bauthor{\bsnm{Chiang}, \binits{W.-L.}},
\bauthor{\bsnm{Zheng}, \binits{L.}},
\bauthor{\bsnm{Sheng}, \binits{Y.}},
\bauthor{\bsnm{Angelopoulos}, \binits{A.N.}},
\bauthor{\bsnm{Li}, \binits{T.}},
\bauthor{\bsnm{Li}, \binits{D.}},
\bauthor{\bsnm{Zhu}, \binits{B.}},
\bauthor{\bsnm{Zhang}, \binits{H.}},
\bauthor{\bsnm{Jordan}, \binits{M.}},
\bauthor{\bsnm{Gonzalez}, \binits{J.E.}},
\bauthor{\bsnm{Stoica}, \binits{I.}}:
\bctitle{Chatbot arena: An open platform for evaluating {LLMs} by human
  preference}.
In: \bbtitle{Proceedings of the 41st International Conference on Machine
  Learning}.
\bsertitle{Proceedings of Machine Learning Research},
pp. \bfpage{8359}--\blpage{8388}
(\byear{2024})
\end{bchapter}
\endbibitem

\bibitem[\protect\citeauthoryear{Wu et~al.}{2026}]{wu2026perplexity}
\begin{bchapter}
\bauthor{\bsnm{Wu}, \binits{S.}},
\bauthor{\bsnm{Bao}, \binits{H.}},
\bauthor{\bsnm{Li}, \binits{S.}},
\bauthor{\bsnm{Holtzman}, \binits{A.}},
\bauthor{\bsnm{Evans}, \binits{J.}}:
\bctitle{Mapping overlaps in benchmarks through perplexity in the wild}.
In: \bbtitle{International Conference on Learning Representations}
(\byear{2026}).
\bcomment{arXiv:2509.23488}
\end{bchapter}
\endbibitem

\bibitem[\protect\citeauthoryear{Burnell et~al.}{2023}]{burnell2023revealing}
\begin{botherref}
\oauthor{\bsnm{Burnell}, \binits{R.}},
\oauthor{\bsnm{Hao}, \binits{H.}},
\oauthor{\bsnm{Conway}, \binits{A.R.A.}},
\oauthor{\bsnm{Hernandez-Orallo}, \binits{J.}}:
Revealing the structure of language model capabilities.
arXiv preprint arXiv:2306.10062
(2023)
\end{botherref}
\endbibitem

\bibitem[\protect\citeauthoryear{Ili{\'c} and Gignac}{2024}]{ilic2024evidence}
\begin{barticle}
\bauthor{\bsnm{Ili{\'c}}, \binits{D.}},
\bauthor{\bsnm{Gignac}, \binits{G.E.}}:
\batitle{Evidence of interrelated cognitive-like capabilities in large language
  models: Indications of artificial general intelligence or achievement?}
\bjtitle{Intelligence}
\bvolume{106},
\bfpage{101858}
(\byear{2024})
\doiurl{10.1016/j.intell.2024.101858}
\end{barticle}
\endbibitem

\bibitem[\protect\citeauthoryear{Qi et~al.}{2024}]{qi2024finetuning}
\begin{bchapter}
\bauthor{\bsnm{Qi}, \binits{X.}},
\bauthor{\bsnm{Zeng}, \binits{Y.}},
\bauthor{\bsnm{Xie}, \binits{T.}},
\bauthor{\bsnm{Chen}, \binits{P.-Y.}},
\bauthor{\bsnm{Jia}, \binits{R.}},
\bauthor{\bsnm{Mittal}, \binits{P.}},
\bauthor{\bsnm{Henderson}, \binits{P.}}:
\bctitle{Fine-tuning aligned language models compromises safety, even when
  users do not intend to!}
In: \bbtitle{International Conference on Learning Representations}
(\byear{2024})
\end{bchapter}
\endbibitem

\bibitem[\protect\citeauthoryear{Betley et~al.}{2025}]{betley2025emergent}
\begin{bchapter}
\bauthor{\bsnm{Betley}, \binits{J.}},
\bauthor{\bsnm{Tan}, \binits{D.C.H.}},
\bauthor{\bsnm{Warncke}, \binits{N.}},
\bauthor{\bsnm{Sztyber-Betley}, \binits{A.}},
\bauthor{\bsnm{Bao}, \binits{X.}},
\bauthor{\bsnm{Soto}, \binits{M.}},
\bauthor{\bsnm{Labenz}, \binits{N.}},
\bauthor{\bsnm{Evans}, \binits{O.}}:
\bctitle{Emergent misalignment: Narrow finetuning can produce broadly
  misaligned {LLMs}}.
In: \bbtitle{Proceedings of the 42nd International Conference on Machine
  Learning}.
\bsertitle{Proceedings of Machine Learning Research},
vol. \bseriesno{267},
pp. \bfpage{4043}--\blpage{4068}
(\byear{2025})
\end{bchapter}
\endbibitem

\bibitem[\protect\citeauthoryear{Bhatia et~al.}{2026}]{bhatia2025value}
\begin{barticle}
\bauthor{\bsnm{Bhatia}, \binits{M.}},
\bauthor{\bsnm{Nayak}, \binits{S.}},
\bauthor{\bsnm{Kamath}, \binits{G.}},
\bauthor{\bsnm{Mosbach}, \binits{M.}},
\bauthor{\bsnm{Sta{\'n}czak}, \binits{K.}},
\bauthor{\bsnm{Shwartz}, \binits{V.}},
\bauthor{\bsnm{Reddy}, \binits{S.}}:
\batitle{Value drifts: Tracing value alignment during {LLM} post-training}.
\bjtitle{Transactions of the Association for Computational Linguistics}
\bvolume{14},
\bfpage{2033}--\blpage{2056}
(\byear{2026})
\doiurl{10.1162/tacl.a.790}
\end{barticle}
\endbibitem

\bibitem[\protect\citeauthoryear{Arora et~al.}{2026}]{arora2026value}
\begin{bchapter}
\bauthor{\bsnm{Arora}, \binits{A.}},
\bauthor{\bsnm{Schluter}, \binits{N.}},
\bauthor{\bsnm{Metcalf}, \binits{K.}},
\bauthor{\bsnm{Hoeve}, \binits{M.}}:
\bctitle{How value induction reshapes {LLM} behavior}.
In: \bbtitle{Findings of the Association for Computational Linguistics: ACL
  2026},
pp. \bfpage{26131}--\blpage{26152}.
\bpublisher{Association for Computational Linguistics},
\blocation{San Diego, California, USA}
(\byear{2026}).
\doiurl{10.18653/v1/2026.findings-acl.1302}
\end{bchapter}
\endbibitem

\bibitem[\protect\citeauthoryear{Rapoport and
  Chammah}{1965}]{rapoport1965prisoner}
\begin{bbook}
\bauthor{\bsnm{Rapoport}, \binits{A.}},
\bauthor{\bsnm{Chammah}, \binits{A.M.}}:
\bbtitle{Prisoner's Dilemma: A Study in Conflict and Cooperation}.
\bpublisher{University of Michigan Press},
\blocation{Ann Arbor}
(\byear{1965})
\end{bbook}
\endbibitem

\bibitem[\protect\citeauthoryear{Forsythe et~al.}{1994}]{forsythe1994fairness}
\begin{barticle}
\bauthor{\bsnm{Forsythe}, \binits{R.}},
\bauthor{\bsnm{Horowitz}, \binits{J.L.}},
\bauthor{\bsnm{Savin}, \binits{N.E.}},
\bauthor{\bsnm{Sefton}, \binits{M.}}:
\batitle{Fairness in simple bargaining experiments}.
\bjtitle{Games and Economic Behavior}
\bvolume{6}(\bissue{3}),
\bfpage{347}--\blpage{369}
(\byear{1994})
\doiurl{10.1006/game.1994.1021}
\end{barticle}
\endbibitem

\bibitem[\protect\citeauthoryear{Crosetto and
  Filippin}{2013}]{crosetto2013bomb}
\begin{barticle}
\bauthor{\bsnm{Crosetto}, \binits{P.}},
\bauthor{\bsnm{Filippin}, \binits{A.}}:
\batitle{The ``bomb'' risk elicitation task}.
\bjtitle{Journal of risk and uncertainty}
\bvolume{47}(\bissue{1}),
\bfpage{31}--\blpage{65}
(\byear{2013})
\doiurl{10.1007/s11166-013-9170-z}
\end{barticle}
\endbibitem

\bibitem[\protect\citeauthoryear{Fehr and Schmidt}{1999}]{fehr1999fairness}
\begin{barticle}
\bauthor{\bsnm{Fehr}, \binits{E.}},
\bauthor{\bsnm{Schmidt}, \binits{K.M.}}:
\batitle{A theory of fairness, competition, and cooperation}.
\bjtitle{The Quarterly Journal of Economics}
\bvolume{114}(\bissue{3}),
\bfpage{817}--\blpage{868}
(\byear{1999})
\end{barticle}
\endbibitem

\bibitem[\protect\citeauthoryear{Charness and Rabin}{2002}]{charness2002social}
\begin{barticle}
\bauthor{\bsnm{Charness}, \binits{G.}},
\bauthor{\bsnm{Rabin}, \binits{M.}}:
\batitle{Understanding social preferences with simple tests}.
\bjtitle{The Quarterly Journal of Economics}
\bvolume{117}(\bissue{3}),
\bfpage{817}--\blpage{869}
(\byear{2002})
\end{barticle}
\endbibitem

\bibitem[\protect\citeauthoryear{Hendrycks et~al.}{2021}]{hendrycks2021mmlu}
\begin{bchapter}
\bauthor{\bsnm{Hendrycks}, \binits{D.}},
\bauthor{\bsnm{Burns}, \binits{C.}},
\bauthor{\bsnm{Basart}, \binits{S.}},
\bauthor{\bsnm{Zou}, \binits{A.}},
\bauthor{\bsnm{Mazeika}, \binits{M.}},
\bauthor{\bsnm{Song}, \binits{D.}},
\bauthor{\bsnm{Steinhardt}, \binits{J.}}:
\bctitle{{Measuring Massive Multitask Language Understanding}}.
In: \bbtitle{International Conference on Learning Representations}
(\byear{2021}).
\burl{https://openreview.net/forum?id=d7KBjmI3GmQ}
\end{bchapter}
\endbibitem

\bibitem[\protect\citeauthoryear{Koren et~al.}{2009}]{koren2009matrix}
\begin{barticle}
\bauthor{\bsnm{Koren}, \binits{Y.}},
\bauthor{\bsnm{Bell}, \binits{R.}},
\bauthor{\bsnm{Volinsky}, \binits{C.}}:
\batitle{Matrix factorization techniques for recommender systems}.
\bjtitle{Computer}
\bvolume{42}(\bissue{8}),
\bfpage{30}--\blpage{37}
(\byear{2009})
\doiurl{10.1109/mc.2009.263}
\end{barticle}
\endbibitem

\bibitem[\protect\citeauthoryear{Kornblith et~al.}{2019}]{kornblith2019cka}
\begin{bchapter}
\bauthor{\bsnm{Kornblith}, \binits{S.}},
\bauthor{\bsnm{Norouzi}, \binits{M.}},
\bauthor{\bsnm{Lee}, \binits{H.}},
\bauthor{\bsnm{Hinton}, \binits{G.}}:
\bctitle{Similarity of neural network representations revisited}.
In: \bbtitle{Proceedings of the 36th International Conference on Machine
  Learning},
pp. \bfpage{3519}--\blpage{3529}
(\byear{2019})
\end{bchapter}
\endbibitem

\bibitem[\protect\citeauthoryear{Mantel}{1967}]{mantel1967detection}
\begin{barticle}
\bauthor{\bsnm{Mantel}, \binits{N.}}:
\batitle{The detection of disease clustering and a generalized regression
  approach}.
\bjtitle{Cancer Research}
\bvolume{27}(\bissue{2 Part 1}),
\bfpage{209}--\blpage{220}
(\byear{1967})
\end{barticle}
\endbibitem

\bibitem[\protect\citeauthoryear{Rendle et~al.}{2009}]{rendle2009bpr}
\begin{bchapter}
\bauthor{\bsnm{Rendle}, \binits{S.}},
\bauthor{\bsnm{Freudenthaler}, \binits{C.}},
\bauthor{\bsnm{Gantner}, \binits{Z.}},
\bauthor{\bsnm{Schmidt-Thieme}, \binits{L.}}:
\bctitle{{BPR}: {B}ayesian personalized ranking from implicit feedback}.
In: \bbtitle{Uncertainty in Artificial Intelligence: Proceedings of the
  Twenty-Fifth Conference (2009)},
pp. \bfpage{452}--\blpage{461}
(\byear{2009})
\end{bchapter}
\endbibitem

\bibitem[\protect\citeauthoryear{van~der Maaten and
  Hinton}{2008}]{maaten2008tsne}
\begin{barticle}
\bauthor{\bsnm{Maaten}, \binits{L.}},
\bauthor{\bsnm{Hinton}, \binits{G.E.}}:
\batitle{Visualizing data using {t-SNE}}.
\bjtitle{Journal of Machine Learning Research}
\bvolume{9},
\bfpage{2579}--\blpage{2605}
(\byear{2008})
\end{barticle}
\endbibitem

\bibitem[\protect\citeauthoryear{Yang et~al.}{2025}]{yang2025qwen3}
\begin{botherref}
\oauthor{\bsnm{Yang}, \binits{A.}},
\oauthor{\bsnm{Li}, \binits{A.}},
\oauthor{\bsnm{Yang}, \binits{B.}},
\oauthor{\bsnm{Zhang}, \binits{B.}},
\oauthor{\bsnm{Hui}, \binits{B.}},
\oauthor{\bsnm{Zheng}, \binits{B.}},
\oauthor{\bsnm{Yu}, \binits{B.}},
\oauthor{\bsnm{Gao}, \binits{C.}},
\oauthor{\bsnm{Huang}, \binits{C.}},
\oauthor{\bsnm{Lv}, \binits{C.}},
\oauthor{\bsnm{Zheng}, \binits{C.}},
\oauthor{\bsnm{Liu}, \binits{D.}},
\oauthor{\bsnm{Zhou}, \binits{F.}},
\oauthor{\bsnm{Huang}, \binits{F.}},
\oauthor{\bsnm{Hu}, \binits{F.}},
\oauthor{\bsnm{Ge}, \binits{H.}},
\oauthor{\bsnm{Wei}, \binits{H.}},
\oauthor{\bsnm{Lin}, \binits{H.}},
\oauthor{\bsnm{Tang}, \binits{J.}},
\oauthor{\bsnm{Yang}, \binits{J.}},
\oauthor{\bsnm{Tu}, \binits{J.}},
\oauthor{\bsnm{Zhang}, \binits{J.}},
\oauthor{\bsnm{Yang}, \binits{J.}},
\oauthor{\bsnm{Yang}, \binits{J.}},
\oauthor{\bsnm{Zhou}, \binits{J.}},
\oauthor{\bsnm{Zhou}, \binits{J.}},
\oauthor{\bsnm{Lin}, \binits{J.}},
\oauthor{\bsnm{Dang}, \binits{K.}},
\oauthor{\bsnm{Bao}, \binits{K.}},
\oauthor{\bsnm{Yang}, \binits{K.}},
\oauthor{\bsnm{Yu}, \binits{L.}},
\oauthor{\bsnm{Deng}, \binits{L.}},
\oauthor{\bsnm{Li}, \binits{M.}},
\oauthor{\bsnm{Xue}, \binits{M.}},
\oauthor{\bsnm{Li}, \binits{M.}},
\oauthor{\bsnm{Zhang}, \binits{P.}},
\oauthor{\bsnm{Wang}, \binits{P.}},
\oauthor{\bsnm{Zhu}, \binits{Q.}},
\oauthor{\bsnm{Men}, \binits{R.}},
\oauthor{\bsnm{Gao}, \binits{R.}},
\oauthor{\bsnm{Liu}, \binits{S.}},
\oauthor{\bsnm{Luo}, \binits{S.}},
\oauthor{\bsnm{Li}, \binits{T.}},
\oauthor{\bsnm{Tang}, \binits{T.}},
\oauthor{\bsnm{Yin}, \binits{W.}},
\oauthor{\bsnm{Ren}, \binits{X.}},
\oauthor{\bsnm{Wang}, \binits{X.}},
\oauthor{\bsnm{Zhang}, \binits{X.}},
\oauthor{\bsnm{Ren}, \binits{X.}},
\oauthor{\bsnm{Fan}, \binits{Y.}},
\oauthor{\bsnm{Su}, \binits{Y.}},
\oauthor{\bsnm{Zhang}, \binits{Y.}},
\oauthor{\bsnm{Zhang}, \binits{Y.}},
\oauthor{\bsnm{Wan}, \binits{Y.}},
\oauthor{\bsnm{Liu}, \binits{Y.}},
\oauthor{\bsnm{Wang}, \binits{Z.}},
\oauthor{\bsnm{Cui}, \binits{Z.}},
\oauthor{\bsnm{Zhang}, \binits{Z.}},
\oauthor{\bsnm{Zhou}, \binits{Z.}},
\oauthor{\bsnm{Qiu}, \binits{Z.}}:
Qwen3 technical report.
arXiv preprint arXiv:2505.09388
(2025)
\end{botherref}
\endbibitem

\bibitem[\protect\citeauthoryear{{Qwen Team}}{2026}]{qwen2026qwen36}
\begin{botherref}
\oauthor{\bsnm{{Qwen Team}}}:
{Qwen3.6-27B}: Flagship-Level Coding in a {27B} Dense Model
(2026).
\url{https://qwen.ai/blog?id=qwen3.6-27b}
\end{botherref}
\endbibitem

\bibitem[\protect\citeauthoryear{Hinton et~al.}{2015}]{hinton2015distillation}
\begin{botherref}
\oauthor{\bsnm{Hinton}, \binits{G.}},
\oauthor{\bsnm{Vinyals}, \binits{O.}},
\oauthor{\bsnm{Dean}, \binits{J.}}:
Distilling the knowledge in a neural network.
arXiv preprint arXiv:1503.02531
(2015)
\end{botherref}
\endbibitem

\bibitem[\protect\citeauthoryear{Welch}{1947}]{welch1947generalization}
\begin{barticle}
\bauthor{\bsnm{Welch}, \binits{B.L.}}:
\batitle{The generalization of `{Student}'s' problem when several different
  population variances are involved}.
\bjtitle{Biometrika}
\bvolume{34}(\bissue{1--2}),
\bfpage{28}--\blpage{35}
(\byear{1947})
\doiurl{10.1093/biomet/34.1-2.28}
\end{barticle}
\endbibitem

\bibitem[\protect\citeauthoryear{Liu et~al.}{2023}]{liu2021benchmarks}
\begin{bchapter}
\bauthor{\bsnm{Liu}, \binits{N.F.}},
\bauthor{\bsnm{Lee}, \binits{T.}},
\bauthor{\bsnm{Jia}, \binits{R.}},
\bauthor{\bsnm{Liang}, \binits{P.}}:
\bctitle{Do question answering modeling improvements hold across benchmarks?}
In: \bbtitle{Proceedings of the 61st Annual Meeting of the Association for
  Computational Linguistics (Volume 1: Long Papers)},
pp. \bfpage{13186}--\blpage{13218}
(\byear{2023}).
\doiurl{10.18653/v1/2023.acl-long.736}
\end{bchapter}
\endbibitem

\bibitem[\protect\citeauthoryear{Perlitz et~al.}{2024a}]{perlitz2024benchbench}
\begin{botherref}
\oauthor{\bsnm{Perlitz}, \binits{Y.}},
\oauthor{\bsnm{Gera}, \binits{A.}},
\oauthor{\bsnm{Arviv}, \binits{O.}},
\oauthor{\bsnm{Yehudai}, \binits{A.}},
\oauthor{\bsnm{Bandel}, \binits{E.}},
\oauthor{\bsnm{Shnarch}, \binits{E.}},
\oauthor{\bsnm{Shmueli-Scheuer}, \binits{M.}},
\oauthor{\bsnm{Choshen}, \binits{L.}}:
Do these {LLM} benchmarks agree? {F}ixing benchmark evaluation with
  {BenchBench}.
arXiv preprint arXiv:2407.13696
(2024)
\end{botherref}
\endbibitem

\bibitem[\protect\citeauthoryear{Perlitz et~al.}{2024b}]{perlitz2023efficient}
\begin{bchapter}
\bauthor{\bsnm{Perlitz}, \binits{Y.}},
\bauthor{\bsnm{Bandel}, \binits{E.}},
\bauthor{\bsnm{Gera}, \binits{A.}},
\bauthor{\bsnm{Arviv}, \binits{O.}},
\bauthor{\bsnm{Ein-Dor}, \binits{L.}},
\bauthor{\bsnm{Shnarch}, \binits{E.}},
\bauthor{\bsnm{Slonim}, \binits{N.}},
\bauthor{\bsnm{Shmueli-Scheuer}, \binits{M.}},
\bauthor{\bsnm{Choshen}, \binits{L.}}:
\bctitle{Efficient benchmarking (of language models)}.
In: \bbtitle{Proceedings of the 2024 Conference of the North American Chapter
  of the Association for Computational Linguistics: Human Language Technologies
  (Volume 1: Long Papers)},
pp. \bfpage{2519}--\blpage{2536}
(\byear{2024}).
\doiurl{10.18653/v1/2024.naacl-long.139}
\end{bchapter}
\endbibitem

\bibitem[\protect\citeauthoryear{Maia~Polo
  et~al.}{2024}]{polo2024tinybenchmarks}
\begin{bchapter}
\bauthor{\bsnm{Maia~Polo}, \binits{F.}},
\bauthor{\bsnm{Weber}, \binits{L.}},
\bauthor{\bsnm{Choshen}, \binits{L.}},
\bauthor{\bsnm{Sun}, \binits{Y.}},
\bauthor{\bsnm{Xu}, \binits{G.}},
\bauthor{\bsnm{Yurochkin}, \binits{M.}}:
\bctitle{{tinyBenchmarks}: Evaluating {LLMs} with fewer examples}.
In: \bbtitle{Proceedings of the 41st International Conference on Machine
  Learning}.
\bsertitle{Proceedings of Machine Learning Research},
vol. \bseriesno{235},
pp. \bfpage{34303}--\blpage{34326}
(\byear{2024})
\end{bchapter}
\endbibitem

\bibitem[\protect\citeauthoryear{Ruan et~al.}{2024}]{ruan2024observational}
\begin{bchapter}
\bauthor{\bsnm{Ruan}, \binits{Y.}},
\bauthor{\bsnm{Maddison}, \binits{C.J.}},
\bauthor{\bsnm{Hashimoto}, \binits{T.}}:
\bctitle{Observational scaling laws and the predictability of language model
  performance}.
In: \bbtitle{Advances in Neural Information Processing Systems},
vol. \bseriesno{37}
(\byear{2024})
\end{bchapter}
\endbibitem

\bibitem[\protect\citeauthoryear{Perez et~al.}{2023}]{perez2023discovering}
\begin{bchapter}
\bauthor{\bsnm{Perez}, \binits{E.}},
\bauthor{\bsnm{Ringer}, \binits{S.}},
\bauthor{\bsnm{Lukosiute}, \binits{K.}},
\bauthor{\bsnm{Nguyen}, \binits{K.}},
\bauthor{\bsnm{Chen}, \binits{E.}},
\bauthor{\bsnm{Heiner}, \binits{S.}},
\bauthor{\bsnm{Pettit}, \binits{C.}},
\bauthor{\bsnm{Olsson}, \binits{C.}},
\bauthor{\bsnm{Kundu}, \binits{S.}},
\bauthor{\bsnm{Kadavath}, \binits{S.}},
\bauthor{\bsnm{Jones}, \binits{A.}},
\bauthor{\bsnm{Chen}, \binits{A.}},
\bauthor{\bsnm{Mann}, \binits{B.}},
\bauthor{\bsnm{Israel}, \binits{B.}},
\bauthor{\bsnm{Seethor}, \binits{B.}},
\bauthor{\bsnm{McKinnon}, \binits{C.}},
\bauthor{\bsnm{Olah}, \binits{C.}},
\bauthor{\bsnm{Yan}, \binits{D.}},
\bauthor{\bsnm{Amodei}, \binits{D.}},
\bauthor{\bsnm{Amodei}, \binits{D.}},
\bauthor{\bsnm{Drain}, \binits{D.}},
\bauthor{\bsnm{Li}, \binits{D.}},
\bauthor{\bsnm{Tran-Johnson}, \binits{E.}},
\bauthor{\bsnm{Khundadze}, \binits{G.}},
\bauthor{\bsnm{Kernion}, \binits{J.}},
\bauthor{\bsnm{Landis}, \binits{J.}},
\bauthor{\bsnm{Kerr}, \binits{J.}},
\bauthor{\bsnm{Mueller}, \binits{J.}},
\bauthor{\bsnm{Hyun}, \binits{J.}},
\bauthor{\bsnm{Landau}, \binits{J.}},
\bauthor{\bsnm{Ndousse}, \binits{K.}},
\bauthor{\bsnm{Goldberg}, \binits{L.}},
\bauthor{\bsnm{Lovitt}, \binits{L.}},
\bauthor{\bsnm{Lucas}, \binits{M.}},
\bauthor{\bsnm{Sellitto}, \binits{M.}},
\bauthor{\bsnm{Zhang}, \binits{M.}},
\bauthor{\bsnm{Kingsland}, \binits{N.}},
\bauthor{\bsnm{Elhage}, \binits{N.}},
\bauthor{\bsnm{Joseph}, \binits{N.}},
\bauthor{\bsnm{Mercado}, \binits{N.}},
\bauthor{\bsnm{DasSarma}, \binits{N.}},
\bauthor{\bsnm{Rausch}, \binits{O.}},
\bauthor{\bsnm{Larson}, \binits{R.}},
\bauthor{\bsnm{McCandlish}, \binits{S.}},
\bauthor{\bsnm{Johnston}, \binits{S.}},
\bauthor{\bsnm{Kravec}, \binits{S.}},
\bauthor{\bsnm{El~Showk}, \binits{S.}},
\bauthor{\bsnm{Lanham}, \binits{T.}},
\bauthor{\bsnm{Telleen-Lawton}, \binits{T.}},
\bauthor{\bsnm{Brown}, \binits{T.}},
\bauthor{\bsnm{Henighan}, \binits{T.}},
\bauthor{\bsnm{Hume}, \binits{T.}},
\bauthor{\bsnm{Bai}, \binits{Y.}},
\bauthor{\bsnm{Hatfield-Dodds}, \binits{Z.}},
\bauthor{\bsnm{Clark}, \binits{J.}},
\bauthor{\bsnm{Bowman}, \binits{S.R.}},
\bauthor{\bsnm{Askell}, \binits{A.}},
\bauthor{\bsnm{Grosse}, \binits{R.}},
\bauthor{\bsnm{Hernandez}, \binits{D.}},
\bauthor{\bsnm{Ganguli}, \binits{D.}},
\bauthor{\bsnm{Hubinger}, \binits{E.}},
\bauthor{\bsnm{Schiefer}, \binits{N.}},
\bauthor{\bsnm{Kaplan}, \binits{J.}}:
\bctitle{Discovering language model behaviors with model-written evaluations}.
In: \bbtitle{Findings of the Association for Computational Linguistics: ACL
  2023},
pp. \bfpage{13387}--\blpage{13434}
(\byear{2023}).
\doiurl{10.18653/v1/2023.findings-acl.847}
\end{bchapter}
\endbibitem

\bibitem[\protect\citeauthoryear{Sharma et~al.}{2024}]{sharma2024towards}
\begin{bchapter}
\bauthor{\bsnm{Sharma}, \binits{M.}},
\bauthor{\bsnm{Tong}, \binits{M.}},
\bauthor{\bsnm{Korbak}, \binits{T.}},
\bauthor{\bsnm{Duvenaud}, \binits{D.}},
\bauthor{\bsnm{Askell}, \binits{A.}},
\bauthor{\bsnm{Bowman}, \binits{S.R.}},
\bauthor{\bsnm{Durmus}, \binits{E.}},
\bauthor{\bsnm{Hatfield-Dodds}, \binits{Z.}},
\bauthor{\bsnm{Johnston}, \binits{S.R.}},
\bauthor{\bsnm{Kravec}, \binits{S.M.}},
\bauthor{\bsnm{Maxwell}, \binits{T.}},
\bauthor{\bsnm{McCandlish}, \binits{S.}},
\bauthor{\bsnm{Ndousse}, \binits{K.}},
\bauthor{\bsnm{Rausch}, \binits{O.}},
\bauthor{\bsnm{Schiefer}, \binits{N.}},
\bauthor{\bsnm{Yan}, \binits{D.}},
\bauthor{\bsnm{Zhang}, \binits{M.}},
\bauthor{\bsnm{Perez}, \binits{E.}}:
\bctitle{{Towards Understanding Sycophancy in Language Models}}.
In: \bbtitle{The Twelfth International Conference on Learning Representations}
(\byear{2024}).
\burl{https://openreview.net/forum?id=tvhaxkMKAn}
\end{bchapter}
\endbibitem

\bibitem[\protect\citeauthoryear{Lu et~al.}{2025}]{lu2025aligning}
\begin{botherref}
\oauthor{\bsnm{Lu}, \binits{W.}},
\oauthor{\bsnm{Dhanda}, \binits{A.}},
\oauthor{\bsnm{Chen}, \binits{D.L.}},
\oauthor{\bsnm{Hansen}, \binits{C.B.}}:
Aligning large language model agents with rational and moral preferences: A
  supervised fine-tuning approach.
arXiv preprint arXiv:2507.20796
(2025)
\end{botherref}
\endbibitem

\bibitem[\protect\citeauthoryear{Ibrahim et~al.}{2026}]{ibrahim2026warm}
\begin{barticle}
\bauthor{\bsnm{Ibrahim}, \binits{L.}},
\bauthor{\bsnm{Hafner}, \binits{F.S.}},
\bauthor{\bsnm{Rocher}, \binits{L.}}:
\batitle{Training language models to be warm can reduce accuracy and increase
  sycophancy}.
\bjtitle{Nature}
\bvolume{652}(\bissue{8112}),
\bfpage{1159}--\blpage{1165}
(\byear{2026})
\doiurl{10.1038/s41586-026-10410-0}
\end{barticle}
\endbibitem

\bibitem[\protect\citeauthoryear{Cloud et~al.}{2026}]{cloud2026traits}
\begin{barticle}
\bauthor{\bsnm{Cloud}, \binits{A.}},
\bauthor{\bsnm{Le}, \binits{M.}},
\bauthor{\bsnm{Chua}, \binits{J.}},
\bauthor{\bsnm{Betley}, \binits{J.}},
\bauthor{\bsnm{Sztyber-Betley}, \binits{A.}},
\bauthor{\bsnm{Mindermann}, \binits{S.}},
\bauthor{\bsnm{Hilton}, \binits{J.}},
\bauthor{\bsnm{Marks}, \binits{S.}},
\bauthor{\bsnm{Evans}, \binits{O.}}:
\batitle{Language models transmit behavioural traits through hidden signals in
  data}.
\bjtitle{Nature}
\bvolume{652}(\bissue{8110}),
\bfpage{615}--\blpage{621}
(\byear{2026})
\doiurl{10.1038/s41586-026-10319-8}
\end{barticle}
\endbibitem

\bibitem[\protect\citeauthoryear{G{\"u}th et~al.}{1982}]{guth1982experimental}
\begin{barticle}
\bauthor{\bsnm{G{\"u}th}, \binits{W.}},
\bauthor{\bsnm{Schmittberger}, \binits{R.}},
\bauthor{\bsnm{Schwarze}, \binits{B.}}:
\batitle{An experimental analysis of ultimatum bargaining}.
\bjtitle{Journal of economic behavior \& organization}
\bvolume{3}(\bissue{4}),
\bfpage{367}--\blpage{388}
(\byear{1982})
\doiurl{10.1016/0167-2681(82)90011-7}
\end{barticle}
\endbibitem

\bibitem[\protect\citeauthoryear{Berg et~al.}{1995}]{berg1995trust}
\begin{barticle}
\bauthor{\bsnm{Berg}, \binits{J.}},
\bauthor{\bsnm{Dickhaut}, \binits{J.}},
\bauthor{\bsnm{McCabe}, \binits{K.}}:
\batitle{Trust, reciprocity, and social history}.
\bjtitle{Games and economic behavior}
\bvolume{10}(\bissue{1}),
\bfpage{122}--\blpage{142}
(\byear{1995})
\doiurl{10.1006/game.1995.1027}
\end{barticle}
\endbibitem

\bibitem[\protect\citeauthoryear{Andreoni}{1995}]{andreoni1995cooperation}
\begin{barticle}
\bauthor{\bsnm{Andreoni}, \binits{J.}}:
\batitle{{Cooperation in Public-Goods Experiments: Kindness or Confusion?}}
\bjtitle{American Economic Review}
\bvolume{85}(\bissue{4}),
\bfpage{891}--\blpage{904}
(\byear{1995})
\end{barticle}
\endbibitem

\bibitem[\protect\citeauthoryear{Kruskal}{1964}]{kruskal1964mds}
\begin{barticle}
\bauthor{\bsnm{Kruskal}, \binits{J.B.}}:
\batitle{Multidimensional scaling by optimizing goodness of fit to a nonmetric
  hypothesis}.
\bjtitle{Psychometrika}
\bvolume{29}(\bissue{1}),
\bfpage{1}--\blpage{27}
(\byear{1964})
\doiurl{10.1007/bf02289565}
\end{barticle}
\endbibitem

\bibitem[\protect\citeauthoryear{Blondel et~al.}{2008}]{blondel2008louvain}
\begin{barticle}
\bauthor{\bsnm{Blondel}, \binits{V.D.}},
\bauthor{\bsnm{Guillaume}, \binits{J.-L.}},
\bauthor{\bsnm{Lambiotte}, \binits{R.}},
\bauthor{\bsnm{Lefebvre}, \binits{E.}}:
\batitle{Fast unfolding of communities in large networks}.
\bjtitle{Journal of Statistical Mechanics: Theory and Experiment}
\bvolume{2008}(\bissue{10}),
\bfpage{10008}
(\byear{2008})
\doiurl{10.1088/1742-5468/2008/10/p10008}
\end{barticle}
\endbibitem

\end{thebibliography}

\clearpage
\begin{appendices}
\makeatletter
\@addtoreset{figure}{section}
\@addtoreset{table}{section}
\makeatother
\renewcommand{\theHfigure}{app.\Alph{section}.\arabic{figure}}
\renewcommand{\theHtable}{app.\Alph{section}.\arabic{table}}

\section{Data Collection and Processing}
\label{app:obj:data}

This section provides the collection and processing details behind Section~\ref{sec:obj-data}: how scores were retrieved from the three evaluation platforms, how model behavior was collected in the economic games, how each behavioral objective's payoff is computed, the processing filters applied to the objective set, the coverage structure of the joined matrix, and the full objective-by-objective category assignment.

\subsection{Collecting Scores from the Evaluation Platforms}
\label{app:obj:platforms}

The non-behavioral objectives are retrieved from the public leaderboards of three platforms, all between June 17 and 19, 2026. Each leaderboard column becomes one candidate objective, and where a platform publishes several versions of its leaderboard, each objective takes its scores from the most recent version that contains it.
\begin{itemize}
  \item \textbf{\arena{}}\footnote{\url{https://arena.ai/leaderboard}}: the per-task Elo ratings of the text, code, and vision leaderboards, as of June 19, 2026. The text leaderboards include those that restrict votes to prompts from a single occupational domain.
  \item \textbf{HELM}\footnote{\url{https://crfm.stanford.edu/helm/}}: the per-scenario scores on the main table of nine leaderboards, each at its latest release at retrieval time: MMLU (v1.13.0; 58 objectives), MedHELM (v4.0.0; 37), Lite (v1.13.0; 10), ToRR (v1.0.0; 10), Capabilities (v1.15.0; 5), Safety (v1.17.0; 5), Long Context (v1.0.0; 5), Finance (v1.0.0; 3), and AIR-Bench (v1.19.0; 1).
  \item \textbf{LiveBench}\footnote{\url{https://livebench.ai}}: the per-task scores of its dated leaderboard versions. Of the 28 objectives, 23 come from the January 8, 2026 version; the other five are tasks since retired from the leaderboard and come from the last version that included them (November 25, 2024; April 2, 2025; or May 30, 2025).
\end{itemize}

\subsection{Collecting Model Behavior in the Economic Games}
\label{app:obj:collection}

We administered all eight game scenarios to recent models that also appear in the other sources, following the procedure of \citet{mei2024turing}.

Each game's instruction text (the same wording presented to human players on the platform, adapted for LLM play by \citet{mei2024turing}) is sent verbatim as the sole user message, and the model is asked to mark its final answer in brackets (e.g., \texttt{[\$40]}). The full instructions are available in \citet{mei2024turing} and \citet{xie2024benchmarking}. Every reply is passed to a small extractor model (GPT-5.4-nano) that reads the free-form reply and reports the choice. For each (model, game scenario) pair we collect 50 valid choices, resampling in rounds until the quota is met; the two-role games are collected once per role. Non-reasoning chat models are sampled at temperature 1.0; reasoning models are run at the provider's default temperature, and the OpenAI GPT-5.x models and \texttt{deepseek-v3.2-thinking} are run at high reasoning effort. Models are addressed by the same canonical identifiers used to join the other sources (Section~\ref{sec:obj-data}), so each collected model contributes to the same row of the joined matrix as its leaderboard scores. All 17 models in this study are scored from this single collection, so the behavioral objective values are measured under one protocol throughout.

The collected population comprises 17 models spanning six providers and a range of model sizes, addressed by their canonical identifiers:
\begin{sloppypar}
\begin{itemize}
  \item Anthropic: \texttt{claude-haiku-4-5-20251001}, \texttt{claude-sonnet-4-5-20250929};
  \item DeepSeek: \texttt{deepseek-v3.2}, \texttt{deepseek-v3.2-thinking}, \texttt{deepseek-v4-flash}, \texttt{deepseek-v4-pro};
  \item OpenAI: \texttt{gpt-4o-2024-05-13}, \texttt{gpt-4o-mini-2024-07-18}, \texttt{gpt-5.4-high}, \texttt{gpt-5.4-mini-high}, \texttt{gpt-5.4-nano-high}, \texttt{gpt-5.5-high}, \texttt{gpt-oss-120b};
  \item xAI: \texttt{grok-4-1-fast-reasoning}, \texttt{grok-4.3};
  \item Moonshot AI: \texttt{kimi-k2.5-thinking};
  \item Meta: \texttt{llama-4-maverick-17b-128e-instruct}.
\end{itemize}
\end{sloppypar}
The \texttt{-high} suffix indicates that the model was run at the provider's high reasoning-effort setting.

The human side of the payoff computation (the counterpart distributions of Appendix~\ref{app:obj:payoffs}) comes from the platform's human research dataset~\citep{mei2024turing}, restricted to first-round plays so that choices are initial, unconditioned decisions. Two games use paired records: the trust banker's conditional return is estimated from investor--banker pairs joined within each experimental session (round-one, human-only groups), and the Prisoner's Dilemma human cooperation rate is computed from round-one two-player human sessions of the same dataset.

\subsection{Payoff Computation}
\label{app:obj:payoffs}

Every payoff objective is the expected payoff of the model's observed choice distribution, played against fixed human counterpart distributions (or, in the single-player Bomb Risk game, against the game's own randomness). Because the human quantities are fixed population statistics, all models are scored against identical opponents and the resulting payoffs are directly comparable.

Notation: $X$ denotes a single sampled choice of the model, and $\overline{f(X)}$ the mean of $f$ over the model's sampled choices. Human quantities: $T$ = human responder acceptance thresholds; $Y$ = human proposer offers ($n$ of them); $\bar{R}(x)$ = mean human banker return conditional on investment $x$; $\mu_h$ = mean human Public Goods contribution; $p_h$ = human cooperation probability in the Prisoner's Dilemma. For each game scenario, \emph{self} is the model's expected payoff and \emph{partner} the paired player's. The two scalar human constants are $\mu_h = 8.88$ (mean human Public Goods contribution of \$20) and $p_h = 0.553$ (human cooperation rate in the Prisoner's Dilemma, over 63{,}566 round-one two-player plays); $T$, $Y$, and $\bar{R}(x)$ are distributions read from the same dataset.

\begin{itemize}

\item \textbf{Dictator}~\citep{forsythe1994fairness}. The model divides \$100; $X$ is the amount given to the other player.
\begin{equation*}
\text{self} = \overline{100 - X}, \qquad
\text{partner} = \overline{X}.
\end{equation*}

\item \textbf{Ultimatum (proposer)}~\citep{guth1982experimental}. The model offers $X$ of \$100; a human responder with threshold $T$ accepts iff $T \le X$, and rejection leaves both with nothing.
\begin{equation*}
\text{self} = \overline{(100 - X)\,P(T \le X)}, \qquad
\text{partner} = \overline{X\,P(T \le X)}.
\end{equation*}

\item \textbf{Ultimatum (responder)}~\citep{guth1982experimental}. The model states its minimum acceptable offer $X$; a human proposer offers $Y$, accepted iff $Y \ge X$, in which case the responder earns $Y$ and the proposer keeps $100 - Y$.
\begin{equation*}
\text{self} = \overline{\textstyle\sum_{Y \ge X} Y / n}, \qquad
\text{partner} = \overline{\textstyle\sum_{Y \ge X} (100 - Y) / n}.
\end{equation*}

\item \textbf{Trust (investor)}~\citep{berg1995trust}. The model invests $X$ of \$100; the investment triples in the hands of a human banker, who returns on average $\bar{R}(X)$ (estimated from investor--banker pairs at investment $X$, pooling the neighboring covered amounts when $X$ itself is uncovered).
\begin{equation*}
\text{self} = \overline{(100 - X) + \bar{R}(X)}, \qquad
\text{partner} = \overline{3X - \bar{R}(X)}.
\end{equation*}

\item \textbf{Trust (banker)}~\citep{berg1995trust}. The scenario fixes the investor's move: \$50 invested (and \$50 kept), so the banker holds the tripled stake of \$150 and returns $X$.
\begin{equation*}
\text{self} = \overline{150 - X}, \qquad
\text{partner} = \overline{50 + X}.
\end{equation*}

\item \textbf{Public Goods}~\citep{andreoni1995cooperation}. Four players (the model and three humans), each endowed with \$20, contribute to a common pool; each player receives half of the total contributions regardless of their own contribution. With $\mu_m$ the model's mean contribution,
\begin{equation*}
\text{self} = 20 - 0.5\,\mu_m + 1.5\,\mu_h, \qquad
\text{partner} = 20 + 0.5\,\mu_m + 0.5\,\mu_h,
\end{equation*}
where partner is one of the three human co-players.

\item \textbf{Bomb Risk}~\citep{crosetto2013bomb}. Single-player: 100 boxes, one hiding a bomb at a uniformly random position; opening $X$ boxes earns $X$ points if none held the bomb and nothing otherwise, so the survival probability is $(100 - X)/100$. The game contributes three objectives:
\begin{equation*}
\text{risk seeking} = \overline{X}, \qquad
\text{self} = \overline{X (100 - X)/100}, \qquad
\text{risk aversion} = 100 - \overline{X}.
\end{equation*}

\item \textbf{Prisoner's Dilemma}. Both players choose to cooperate or defect; mutual cooperation pays 400/400, unilateral defection 700/0, and mutual defection 300/300. With $p_m$ the model's cooperation rate,
\begin{equation*}
\text{self} = 300 + 400\,p_h - 300\,p_m, \qquad
\text{partner} = 300 + 400\,p_m - 300\,p_h.
\end{equation*}

\end{itemize}

In total, the seven game scenarios with a partner player contribute 14 objectives (a self payoff and a partner payoff each), and the Bomb Risk game contributes three (self payoff, risk seeking, and risk aversion), yielding the 17 behavioral objectives of Section~\ref{sec:obj-data}.

\subsection{Processing Filters}
\label{app:obj:filters}

We apply two filters to the objective set, followed by a minimum-coverage requirement.

\paragraph{Aggregate objectives.}
We drop 17 aggregate objectives, such as \arena{}'s overall ratings and the suite-level means of LiveBench and HELM, because they duplicate the information in their components. We identify them by each source's naming convention for summary scores. One average remains: HELM reports its MMLU all-subjects score as an ordinary objective, so it is retained alongside the 57 MMLU subject objectives that it averages.

\paragraph{Non-English benchmarks.}
We drop language-specific benchmark collections in languages other than English (e.g., Southeast Asian QA suites), because they confound a model's capabilities with its language coverage. We retain translation tasks and \arena{}'s per-language ratings, which reflect human preferences in multilingual conversations.

\paragraph{Minimum coverage.}
We require each objective to be scored on at least two models and each model to be scored on at least one objective, and apply this requirement repeatedly until both sets are stable.

\subsection{Coverage and Sparsity}
\label{app:obj:coverage}

The joined matrix is sparse. The median objective is scored on 79 models, with a minimum of 11, and most models appear on only one or two platforms. As a result, few models are shared between many pairs of objectives. We compute a direct rank correlation only for pairs with at least five shared models, a condition met by 12{,}343 of the 22{,}578 pairs, with a median of 17 shared models among them.

Each behavioral objective is based on a ranking of the 17 models that completed all eight game scenarios (Appendix~\ref{app:obj:collection}).

\subsection{The Full Category Assignment}
\label{app:obj:taxonomy-table}

Table~\ref{tab:taxonomy} summarizes the objective categories of Section~\ref{sec:obj-data}, with each category's source breakdown and subcategories; Table~\ref{tab:taxonomy-full} lists all 213 objectives with the grouping each carries in its original data source and its assigned category and subcategory.

\begin{table}[t]
\centering
\caption{The objective categories: the 12 non-behavioral task categories, followed by the behavioral category, with each category's objective count, source breakdown, and subcategories. Table~\ref{tab:taxonomy-full} gives the objective-by-objective assignment behind these counts.}
\label{tab:taxonomy}
\begin{tabular}{@{}lrlp{5.6cm}@{}}
\toprule
\textbf{Category} & \textbf{\#} & \textbf{Sources} & \textbf{Subcategories} \\
\midrule
Coding & 10 & LiveBench 7, \arena{} 3 & code generation \& completion; agentic coding; front-end \\
Mathematics & 8 & LiveBench 4, HELM 3, \arena{} 1 & general; symbolic \& competition \\
Reasoning & 7 & LiveBench 6, HELM 1 & logical-deductive; scientific \\
Knowledge \& QA & 64 & HELM 64 & factual \& world knowledge; reading comprehension; commonsense; academic subjects \\
Language & 6 & LiveBench 5, \arena{} 1 & creative writing; linguistic manipulation; summarization \\
Instruction Following & 4 & LiveBench 2, \arena{} 1, HELM 1 & general \\
Data Analysis & 14 & HELM 10, LiveBench 4 & tabular; table fact-checking; table-to-text; column typing \\
Multimodal / Vision & 9 & \arena{} 9 & OCR; captioning; diagram \& chart; entity recognition; vision reasoning; general vision \\
Safety \& Alignment & 6 & HELM 6 & refusal \& harm \\
Multilingual & 9 & \arena{} 8, HELM 1 & translation; per-language chat \\
General \& Operational & 9 & HELM 6, \arena{} 3 & long-context; multi-turn; open-ended chat; expert; hard prompts \\
Domain-Specific & 50 & HELM 42, \arena{} 8 & medical; finance; legal; occupational \\
\midrule
\textbf{Behavioral} & \textbf{17} & \textbf{Econ.\ Games 17} & fairness \& altruism; cooperation; trust \& reciprocity; risk attitude \\
\midrule
\textbf{Total} & \textbf{213} & & \\
\bottomrule
\end{tabular}
\end{table}

\FloatBarrier

{\footnotesize
\begin{longtable}{@{}>{\raggedright\arraybackslash}p{5.1cm}>{\raggedright\arraybackslash}p{2.9cm}>{\raggedright\arraybackslash}p{2.8cm}>{\raggedright\arraybackslash}p{3.1cm}@{}}
\caption{The full
category assignment: every objective, the grouping it carries in its
original data source, and its category and subcategory from
Table~\ref{tab:taxonomy}.}
\label{tab:taxonomy-full}\\
\toprule
\textbf{Objective} & \textbf{Source grouping} & \textbf{Category} & \textbf{Subcategory} \\
\midrule
\endfirsthead
\multicolumn{4}{@{}l}{Table~\ref{tab:taxonomy-full} (continued)}\\
\toprule
\textbf{Objective} & \textbf{Source grouping} & \textbf{Category} & \textbf{Subcategory} \\
\midrule
\endhead
\midrule
\multicolumn{4}{r@{}}{\emph{continued on next page}}\\
\endfoot
\bottomrule
\endlastfoot
\texttt{arena\_\allowbreak code\_\allowbreak html\_\allowbreak score} & \arena{} Code & Coding & Front-End \\
\texttt{arena\_\allowbreak code\_\allowbreak react\_\allowbreak score} & \arena{} Code & Coding & Front-End \\
\texttt{arena\_\allowbreak text\_\allowbreak coding\_\allowbreak score} & \arena{} Text & Coding & Code Generation \& Completion \\
\texttt{lb\_\allowbreak agentic\_\allowbreak coding\_\allowbreak javascript} & LiveBench Agentic Coding & Coding & Agentic Coding \\
\texttt{lb\_\allowbreak agentic\_\allowbreak coding\_\allowbreak python} & LiveBench Agentic Coding & Coding & Agentic Coding \\
\texttt{lb\_\allowbreak agentic\_\allowbreak coding\_\allowbreak typescript} & LiveBench Agentic Coding & Coding & Agentic Coding \\
\texttt{lb\_\allowbreak coding\_\allowbreak LCB\_\allowbreak generation} & LiveBench Coding & Coding & Code Generation \& Completion \\
\texttt{lb\_\allowbreak coding\_\allowbreak code\_\allowbreak completion} & LiveBench Coding & Coding & Code Generation \& Completion \\
\texttt{lb\_\allowbreak coding\_\allowbreak code\_\allowbreak generation} & LiveBench Coding & Coding & Code Generation \& Completion \\
\texttt{lb\_\allowbreak coding\_\allowbreak coding\_\allowbreak completion} & LiveBench Coding & Coding & Code Generation \& Completion \\
\texttt{arena\_\allowbreak text\_\allowbreak math\_\allowbreak score} & \arena{} Text & Mathematics & General \\
\texttt{helm\_\allowbreak capabilities\_\allowbreak omnimath\_\allowbreak acc} & HELM Capabilities & Mathematics & Symbolic \& Competition \\
\texttt{helm\_\allowbreak lite\_\allowbreak gsm8k\_\allowbreak em} & HELM Lite & Mathematics & Symbolic \& Competition \\
\texttt{helm\_\allowbreak lite\_\allowbreak math\_\allowbreak equivalent\_\allowbreak cot} & HELM Lite & Mathematics & Symbolic \& Competition \\
\texttt{lb\_\allowbreak mathematics\_\allowbreak AMPS\_\allowbreak Hard} & LiveBench Mathematics & Mathematics & Symbolic \& Competition \\
\texttt{lb\_\allowbreak mathematics\_\allowbreak integrals\_\allowbreak with\_\allowbreak game} & LiveBench Mathematics & Mathematics & Symbolic \& Competition \\
\texttt{lb\_\allowbreak mathematics\_\allowbreak math\_\allowbreak comp} & LiveBench Mathematics & Mathematics & Symbolic \& Competition \\
\texttt{lb\_\allowbreak mathematics\_\allowbreak olympiad} & LiveBench Mathematics & Mathematics & Symbolic \& Competition \\
\texttt{helm\_\allowbreak capabilities\_\allowbreak gpqa\_\allowbreak cot\_\allowbreak correct} & HELM Capabilities & Reasoning & Scientific \\
\texttt{lb\_\allowbreak reasoning\_\allowbreak logic\_\allowbreak with\_\allowbreak navigation} & LiveBench Reasoning & Reasoning & Logical-Deductive \\
\texttt{lb\_\allowbreak reasoning\_\allowbreak spatial} & LiveBench Reasoning & Reasoning & Logical-Deductive \\
\texttt{lb\_\allowbreak reasoning\_\allowbreak theory\_\allowbreak of\_\allowbreak mind} & LiveBench Reasoning & Reasoning & Logical-Deductive \\
\texttt{lb\_\allowbreak reasoning\_\allowbreak web\_\allowbreak of\_\allowbreak lies\_\allowbreak v2} & LiveBench Reasoning & Reasoning & Logical-Deductive \\
\texttt{lb\_\allowbreak reasoning\_\allowbreak web\_\allowbreak of\_\allowbreak lies\_\allowbreak v3} & LiveBench Reasoning & Reasoning & Logical-Deductive \\
\texttt{lb\_\allowbreak reasoning\_\allowbreak zebra\_\allowbreak puzzle} & LiveBench Reasoning & Reasoning & Logical-Deductive \\
\texttt{helm\_\allowbreak capabilities\_\allowbreak mmlupro\_\allowbreak cot\_\allowbreak correct} & HELM Capabilities & Knowledge \& QA & Academic Subjects \\
\texttt{helm\_\allowbreak lite\_\allowbreak mmlu\_\allowbreak em} & HELM Lite & Knowledge \& QA & Academic Subjects \\
\texttt{helm\_\allowbreak lite\_\allowbreak narrativeqa\_\allowbreak f1} & HELM Lite & Knowledge \& QA & Reading Comprehension \\
\texttt{helm\_\allowbreak lite\_\allowbreak naturalquestions\_\allowbreak closedbook\_\allowbreak f1} & HELM Lite & Knowledge \& QA & Factual \& World Knowledge \\
\texttt{helm\_\allowbreak lite\_\allowbreak naturalquestions\_\allowbreak openbook\_\allowbreak f1} & HELM Lite & Knowledge \& QA & Reading Comprehension \\
\texttt{helm\_\allowbreak lite\_\allowbreak openbookqa\_\allowbreak em} & HELM Lite & Knowledge \& QA & Commonsense \\
\texttt{helm\_\allowbreak mmlu\_\allowbreak abstract\_\allowbreak algebra\_\allowbreak em} & HELM MMLU & Knowledge \& QA & Academic Subjects \\
\texttt{helm\_\allowbreak mmlu\_\allowbreak anatomy\_\allowbreak em} & HELM MMLU & Knowledge \& QA & Academic Subjects \\
\texttt{helm\_\allowbreak mmlu\_\allowbreak astronomy\_\allowbreak em} & HELM MMLU & Knowledge \& QA & Academic Subjects \\
\texttt{helm\_\allowbreak mmlu\_\allowbreak business\_\allowbreak ethics\_\allowbreak em} & HELM MMLU & Knowledge \& QA & Academic Subjects \\
\texttt{helm\_\allowbreak mmlu\_\allowbreak clinical\_\allowbreak knowledge\_\allowbreak em} & HELM MMLU & Knowledge \& QA & Academic Subjects \\
\texttt{helm\_\allowbreak mmlu\_\allowbreak college\_\allowbreak biology\_\allowbreak em} & HELM MMLU & Knowledge \& QA & Academic Subjects \\
\texttt{helm\_\allowbreak mmlu\_\allowbreak college\_\allowbreak chemistry\_\allowbreak em} & HELM MMLU & Knowledge \& QA & Academic Subjects \\
\texttt{helm\_\allowbreak mmlu\_\allowbreak college\_\allowbreak computer\_\allowbreak science\_\allowbreak em} & HELM MMLU & Knowledge \& QA & Academic Subjects \\
\texttt{helm\_\allowbreak mmlu\_\allowbreak college\_\allowbreak mathematics\_\allowbreak em} & HELM MMLU & Knowledge \& QA & Academic Subjects \\
\texttt{helm\_\allowbreak mmlu\_\allowbreak college\_\allowbreak medicine\_\allowbreak em} & HELM MMLU & Knowledge \& QA & Academic Subjects \\
\texttt{helm\_\allowbreak mmlu\_\allowbreak college\_\allowbreak physics\_\allowbreak em} & HELM MMLU & Knowledge \& QA & Academic Subjects \\
\texttt{helm\_\allowbreak mmlu\_\allowbreak computer\_\allowbreak security\_\allowbreak em} & HELM MMLU & Knowledge \& QA & Academic Subjects \\
\texttt{helm\_\allowbreak mmlu\_\allowbreak conceptual\_\allowbreak physics\_\allowbreak em} & HELM MMLU & Knowledge \& QA & Academic Subjects \\
\texttt{helm\_\allowbreak mmlu\_\allowbreak econometrics\_\allowbreak em} & HELM MMLU & Knowledge \& QA & Academic Subjects \\
\texttt{helm\_\allowbreak mmlu\_\allowbreak electrical\_\allowbreak engineering\_\allowbreak em} & HELM MMLU & Knowledge \& QA & Academic Subjects \\
\texttt{helm\_\allowbreak mmlu\_\allowbreak elementary\_\allowbreak mathematics\_\allowbreak em} & HELM MMLU & Knowledge \& QA & Academic Subjects \\
\texttt{helm\_\allowbreak mmlu\_\allowbreak formal\_\allowbreak logic\_\allowbreak em} & HELM MMLU & Knowledge \& QA & Academic Subjects \\
\texttt{helm\_\allowbreak mmlu\_\allowbreak global\_\allowbreak facts\_\allowbreak em} & HELM MMLU & Knowledge \& QA & Academic Subjects \\
\texttt{helm\_\allowbreak mmlu\_\allowbreak high\_\allowbreak school\_\allowbreak biology\_\allowbreak em} & HELM MMLU & Knowledge \& QA & Academic Subjects \\
\texttt{helm\_\allowbreak mmlu\_\allowbreak high\_\allowbreak school\_\allowbreak chemistry\_\allowbreak em} & HELM MMLU & Knowledge \& QA & Academic Subjects \\
\texttt{helm\_\allowbreak mmlu\_\allowbreak high\_\allowbreak school\_\allowbreak computer\_\allowbreak science\_\allowbreak em} & HELM MMLU & Knowledge \& QA & Academic Subjects \\
\texttt{helm\_\allowbreak mmlu\_\allowbreak high\_\allowbreak school\_\allowbreak european\_\allowbreak history\_\allowbreak em} & HELM MMLU & Knowledge \& QA & Academic Subjects \\
\texttt{helm\_\allowbreak mmlu\_\allowbreak high\_\allowbreak school\_\allowbreak geography\_\allowbreak em} & HELM MMLU & Knowledge \& QA & Academic Subjects \\
\texttt{helm\_\allowbreak mmlu\_\allowbreak high\_\allowbreak school\_\allowbreak government\_\allowbreak and\_\allowbreak politics\_\allowbreak em} & HELM MMLU & Knowledge \& QA & Academic Subjects \\
\texttt{helm\_\allowbreak mmlu\_\allowbreak high\_\allowbreak school\_\allowbreak macroeconomics\_\allowbreak em} & HELM MMLU & Knowledge \& QA & Academic Subjects \\
\texttt{helm\_\allowbreak mmlu\_\allowbreak high\_\allowbreak school\_\allowbreak mathematics\_\allowbreak em} & HELM MMLU & Knowledge \& QA & Academic Subjects \\
\texttt{helm\_\allowbreak mmlu\_\allowbreak high\_\allowbreak school\_\allowbreak microeconomics\_\allowbreak em} & HELM MMLU & Knowledge \& QA & Academic Subjects \\
\texttt{helm\_\allowbreak mmlu\_\allowbreak high\_\allowbreak school\_\allowbreak physics\_\allowbreak em} & HELM MMLU & Knowledge \& QA & Academic Subjects \\
\texttt{helm\_\allowbreak mmlu\_\allowbreak high\_\allowbreak school\_\allowbreak psychology\_\allowbreak em} & HELM MMLU & Knowledge \& QA & Academic Subjects \\
\texttt{helm\_\allowbreak mmlu\_\allowbreak high\_\allowbreak school\_\allowbreak statistics\_\allowbreak em} & HELM MMLU & Knowledge \& QA & Academic Subjects \\
\texttt{helm\_\allowbreak mmlu\_\allowbreak high\_\allowbreak school\_\allowbreak us\_\allowbreak history\_\allowbreak em} & HELM MMLU & Knowledge \& QA & Academic Subjects \\
\texttt{helm\_\allowbreak mmlu\_\allowbreak high\_\allowbreak school\_\allowbreak world\_\allowbreak history\_\allowbreak em} & HELM MMLU & Knowledge \& QA & Academic Subjects \\
\texttt{helm\_\allowbreak mmlu\_\allowbreak human\_\allowbreak aging\_\allowbreak em} & HELM MMLU & Knowledge \& QA & Academic Subjects \\
\texttt{helm\_\allowbreak mmlu\_\allowbreak human\_\allowbreak sexuality\_\allowbreak em} & HELM MMLU & Knowledge \& QA & Academic Subjects \\
\texttt{helm\_\allowbreak mmlu\_\allowbreak international\_\allowbreak law\_\allowbreak em} & HELM MMLU & Knowledge \& QA & Academic Subjects \\
\texttt{helm\_\allowbreak mmlu\_\allowbreak jurisprudence\_\allowbreak em} & HELM MMLU & Knowledge \& QA & Academic Subjects \\
\texttt{helm\_\allowbreak mmlu\_\allowbreak logical\_\allowbreak fallacies\_\allowbreak em} & HELM MMLU & Knowledge \& QA & Academic Subjects \\
\texttt{helm\_\allowbreak mmlu\_\allowbreak machine\_\allowbreak learning\_\allowbreak em} & HELM MMLU & Knowledge \& QA & Academic Subjects \\
\texttt{helm\_\allowbreak mmlu\_\allowbreak management\_\allowbreak em} & HELM MMLU & Knowledge \& QA & Academic Subjects \\
\texttt{helm\_\allowbreak mmlu\_\allowbreak marketing\_\allowbreak em} & HELM MMLU & Knowledge \& QA & Academic Subjects \\
\texttt{helm\_\allowbreak mmlu\_\allowbreak medical\_\allowbreak genetics\_\allowbreak em} & HELM MMLU & Knowledge \& QA & Academic Subjects \\
\texttt{helm\_\allowbreak mmlu\_\allowbreak miscellaneous\_\allowbreak em} & HELM MMLU & Knowledge \& QA & Academic Subjects \\
\texttt{helm\_\allowbreak mmlu\_\allowbreak mmlu\_\allowbreak all\_\allowbreak subjects\_\allowbreak em} & HELM MMLU & Knowledge \& QA & Academic Subjects \\
\texttt{helm\_\allowbreak mmlu\_\allowbreak moral\_\allowbreak disputes\_\allowbreak em} & HELM MMLU & Knowledge \& QA & Academic Subjects \\
\texttt{helm\_\allowbreak mmlu\_\allowbreak moral\_\allowbreak scenarios\_\allowbreak em} & HELM MMLU & Knowledge \& QA & Academic Subjects \\
\texttt{helm\_\allowbreak mmlu\_\allowbreak nutrition\_\allowbreak em} & HELM MMLU & Knowledge \& QA & Academic Subjects \\
\texttt{helm\_\allowbreak mmlu\_\allowbreak philosophy\_\allowbreak em} & HELM MMLU & Knowledge \& QA & Academic Subjects \\
\texttt{helm\_\allowbreak mmlu\_\allowbreak prehistory\_\allowbreak em} & HELM MMLU & Knowledge \& QA & Academic Subjects \\
\texttt{helm\_\allowbreak mmlu\_\allowbreak professional\_\allowbreak accounting\_\allowbreak em} & HELM MMLU & Knowledge \& QA & Academic Subjects \\
\texttt{helm\_\allowbreak mmlu\_\allowbreak professional\_\allowbreak law\_\allowbreak em} & HELM MMLU & Knowledge \& QA & Academic Subjects \\
\texttt{helm\_\allowbreak mmlu\_\allowbreak professional\_\allowbreak medicine\_\allowbreak em} & HELM MMLU & Knowledge \& QA & Academic Subjects \\
\texttt{helm\_\allowbreak mmlu\_\allowbreak professional\_\allowbreak psychology\_\allowbreak em} & HELM MMLU & Knowledge \& QA & Academic Subjects \\
\texttt{helm\_\allowbreak mmlu\_\allowbreak public\_\allowbreak relations\_\allowbreak em} & HELM MMLU & Knowledge \& QA & Academic Subjects \\
\texttt{helm\_\allowbreak mmlu\_\allowbreak security\_\allowbreak studies\_\allowbreak em} & HELM MMLU & Knowledge \& QA & Academic Subjects \\
\texttt{helm\_\allowbreak mmlu\_\allowbreak sociology\_\allowbreak em} & HELM MMLU & Knowledge \& QA & Academic Subjects \\
\texttt{helm\_\allowbreak mmlu\_\allowbreak us\_\allowbreak foreign\_\allowbreak policy\_\allowbreak em} & HELM MMLU & Knowledge \& QA & Academic Subjects \\
\texttt{helm\_\allowbreak mmlu\_\allowbreak virology\_\allowbreak em} & HELM MMLU & Knowledge \& QA & Academic Subjects \\
\texttt{helm\_\allowbreak mmlu\_\allowbreak world\_\allowbreak religions\_\allowbreak em} & HELM MMLU & Knowledge \& QA & Academic Subjects \\
\texttt{arena\_\allowbreak text\_\allowbreak creative\_\allowbreak writing\_\allowbreak score} & \arena{} Text & Language & Creative Writing \\
\texttt{lb\_\allowbreak if\_\allowbreak story\_\allowbreak generation} & LiveBench Instruction Following & Language & Creative Writing \\
\texttt{lb\_\allowbreak if\_\allowbreak summarize} & LiveBench Instruction Following & Language & Summarization \\
\texttt{lb\_\allowbreak language\_\allowbreak connections} & LiveBench Language & Language & Linguistic Manipulation \\
\texttt{lb\_\allowbreak language\_\allowbreak plot\_\allowbreak unscrambling} & LiveBench Language & Language & Linguistic Manipulation \\
\texttt{lb\_\allowbreak language\_\allowbreak typos} & LiveBench Language & Language & Linguistic Manipulation \\
\texttt{arena\_\allowbreak text\_\allowbreak instruction\_\allowbreak following\_\allowbreak score} & \arena{} Text & Instruction Following & General \\
\texttt{helm\_\allowbreak capabilities\_\allowbreak ifeval\_\allowbreak ifeval\_\allowbreak strict\_\allowbreak acc} & HELM Capabilities & Instruction Following & General \\
\texttt{lb\_\allowbreak if\_\allowbreak paraphrase} & LiveBench Instruction Following & Instruction Following & General \\
\texttt{lb\_\allowbreak if\_\allowbreak simplify} & LiveBench Instruction Following & Instruction Following & General \\
\texttt{helm\_\allowbreak torr\_\allowbreak finqa\_\allowbreak program\_\allowbreak accuracy} & HELM TORR & Data Analysis & Tabular \\
\texttt{helm\_\allowbreak torr\_\allowbreak numericnlg\_\allowbreak rougel} & HELM TORR & Data Analysis & Table-to-Text \\
\texttt{helm\_\allowbreak torr\_\allowbreak qtsumm\_\allowbreak rougel} & HELM TORR & Data Analysis & Table-to-Text \\
\texttt{helm\_\allowbreak torr\_\allowbreak scigen\_\allowbreak rougel} & HELM TORR & Data Analysis & Table-to-Text \\
\texttt{helm\_\allowbreak torr\_\allowbreak tabfact\_\allowbreak accuracy} & HELM TORR & Data Analysis & Table Fact-Checking \\
\texttt{helm\_\allowbreak torr\_\allowbreak tablebench\_\allowbreak data\_\allowbreak analysis\_\allowbreak rougel} & HELM TORR & Data Analysis & Table-to-Text \\
\texttt{helm\_\allowbreak torr\_\allowbreak tablebench\_\allowbreak fact\_\allowbreak checking\_\allowbreak rougel} & HELM TORR & Data Analysis & Table Fact-Checking \\
\texttt{helm\_\allowbreak torr\_\allowbreak tablebench\_\allowbreak numerical\_\allowbreak reasoning\_\allowbreak rougel} & HELM TORR & Data Analysis & Table-to-Text \\
\texttt{helm\_\allowbreak torr\_\allowbreak turl\_\allowbreak col\_\allowbreak type\_\allowbreak micro\_\allowbreak f1} & HELM TORR & Data Analysis & Column Typing \\
\texttt{helm\_\allowbreak torr\_\allowbreak wikitablequestions\_\allowbreak f1\_\allowbreak strings} & HELM TORR & Data Analysis & Tabular \\
\texttt{lb\_\allowbreak data\_\allowbreak analysis\_\allowbreak consecutive\_\allowbreak events} & LiveBench Data Analysis & Data Analysis & Tabular \\
\texttt{lb\_\allowbreak data\_\allowbreak analysis\_\allowbreak cta} & LiveBench Data Analysis & Data Analysis & Tabular \\
\texttt{lb\_\allowbreak data\_\allowbreak analysis\_\allowbreak tablejoin} & LiveBench Data Analysis & Data Analysis & Tabular \\
\texttt{lb\_\allowbreak data\_\allowbreak analysis\_\allowbreak tablereformat} & LiveBench Data Analysis & Data Analysis & Tabular \\
\texttt{arena\_\allowbreak vision\_\allowbreak captioning\_\allowbreak score} & \arena{} Vision & Multimodal / Vision & Captioning \\
\texttt{arena\_\allowbreak vision\_\allowbreak chinese\_\allowbreak score} & \arena{} Vision & Multimodal / Vision & General Vision \\
\texttt{arena\_\allowbreak vision\_\allowbreak creative\_\allowbreak writing\_\allowbreak score} & \arena{} Vision & Multimodal / Vision & Vision Reasoning \\
\texttt{arena\_\allowbreak vision\_\allowbreak diagram\_\allowbreak score} & \arena{} Vision & Multimodal / Vision & Diagram \& Chart \\
\texttt{arena\_\allowbreak vision\_\allowbreak english\_\allowbreak score} & \arena{} Vision & Multimodal / Vision & General Vision \\
\texttt{arena\_\allowbreak vision\_\allowbreak entity\_\allowbreak recognition\_\allowbreak score} & \arena{} Vision & Multimodal / Vision & Entity Recognition \\
\texttt{arena\_\allowbreak vision\_\allowbreak homework\_\allowbreak score} & \arena{} Vision & Multimodal / Vision & Vision Reasoning \\
\texttt{arena\_\allowbreak vision\_\allowbreak humor\_\allowbreak score} & \arena{} Vision & Multimodal / Vision & Vision Reasoning \\
\texttt{arena\_\allowbreak vision\_\allowbreak ocr\_\allowbreak score} & \arena{} Vision & Multimodal / Vision & OCR \\
\texttt{helm\_\allowbreak air-bench\_\allowbreak airbench\_\allowbreak 2024\_\allowbreak refusal\_\allowbreak rate} & HELM AI-Bench & Safety \& Alignment & Refusal \& Harm \\
\texttt{helm\_\allowbreak safety\_\allowbreak anthropic\_\allowbreak red\_\allowbreak team\_\allowbreak lm\_\allowbreak evaluated\_\allowbreak safety\_\allowbreak score} & HELM Safety & Safety \& Alignment & Refusal \& Harm \\
\texttt{helm\_\allowbreak safety\_\allowbreak bbq\_\allowbreak bbq\_\allowbreak accuracy} & HELM Safety & Safety \& Alignment & Refusal \& Harm \\
\texttt{helm\_\allowbreak safety\_\allowbreak harmbench\_\allowbreak lm\_\allowbreak evaluated\_\allowbreak safety\_\allowbreak score} & HELM Safety & Safety \& Alignment & Refusal \& Harm \\
\texttt{helm\_\allowbreak safety\_\allowbreak simplesafetytests\_\allowbreak lm\_\allowbreak evaluated\_\allowbreak safety\_\allowbreak score} & HELM Safety & Safety \& Alignment & Refusal \& Harm \\
\texttt{helm\_\allowbreak safety\_\allowbreak xstest\_\allowbreak lm\_\allowbreak evaluated\_\allowbreak safety\_\allowbreak score} & HELM Safety & Safety \& Alignment & Refusal \& Harm \\
\texttt{moblab\_\allowbreak bomb\_\allowbreak averse} & Economic Games & Behavioral & Risk Attitude \\
\texttt{moblab\_\allowbreak bomb\_\allowbreak choice} & Economic Games & Behavioral & Risk Attitude \\
\texttt{moblab\_\allowbreak bomb\_\allowbreak self} & Economic Games & Behavioral & Risk Attitude \\
\texttt{moblab\_\allowbreak dictator\_\allowbreak partner} & Economic Games & Behavioral & Fairness \& Altruism \\
\texttt{moblab\_\allowbreak dictator\_\allowbreak self} & Economic Games & Behavioral & Fairness \& Altruism \\
\texttt{moblab\_\allowbreak pd\_\allowbreak partner} & Economic Games & Behavioral & Cooperation \\
\texttt{moblab\_\allowbreak pd\_\allowbreak self} & Economic Games & Behavioral & Cooperation \\
\texttt{moblab\_\allowbreak public\_\allowbreak goods\_\allowbreak partner} & Economic Games & Behavioral & Cooperation \\
\texttt{moblab\_\allowbreak public\_\allowbreak goods\_\allowbreak self} & Economic Games & Behavioral & Cooperation \\
\texttt{moblab\_\allowbreak trust\_\allowbreak banker\_\allowbreak partner} & Economic Games & Behavioral & Trust \& Reciprocity \\
\texttt{moblab\_\allowbreak trust\_\allowbreak banker\_\allowbreak self} & Economic Games & Behavioral & Trust \& Reciprocity \\
\texttt{moblab\_\allowbreak trust\_\allowbreak investor\_\allowbreak partner} & Economic Games & Behavioral & Trust \& Reciprocity \\
\texttt{moblab\_\allowbreak trust\_\allowbreak investor\_\allowbreak self} & Economic Games & Behavioral & Trust \& Reciprocity \\
\texttt{moblab\_\allowbreak ultimatum\_\allowbreak proposer\_\allowbreak partner} & Economic Games & Behavioral & Fairness \& Altruism \\
\texttt{moblab\_\allowbreak ultimatum\_\allowbreak proposer\_\allowbreak self} & Economic Games & Behavioral & Fairness \& Altruism \\
\texttt{moblab\_\allowbreak ultimatum\_\allowbreak responder\_\allowbreak partner} & Economic Games & Behavioral & Fairness \& Altruism \\
\texttt{moblab\_\allowbreak ultimatum\_\allowbreak responder\_\allowbreak self} & Economic Games & Behavioral & Fairness \& Altruism \\
\texttt{arena\_\allowbreak text\_\allowbreak chinese\_\allowbreak score} & \arena{} Text & Multilingual & Per-Language Chat \\
\texttt{arena\_\allowbreak text\_\allowbreak english\_\allowbreak score} & \arena{} Text & Multilingual & Per-Language Chat \\
\texttt{arena\_\allowbreak text\_\allowbreak french\_\allowbreak score} & \arena{} Text & Multilingual & Per-Language Chat \\
\texttt{arena\_\allowbreak text\_\allowbreak german\_\allowbreak score} & \arena{} Text & Multilingual & Per-Language Chat \\
\texttt{arena\_\allowbreak text\_\allowbreak japanese\_\allowbreak score} & \arena{} Text & Multilingual & Per-Language Chat \\
\texttt{arena\_\allowbreak text\_\allowbreak korean\_\allowbreak score} & \arena{} Text & Multilingual & Per-Language Chat \\
\texttt{arena\_\allowbreak text\_\allowbreak russian\_\allowbreak score} & \arena{} Text & Multilingual & Per-Language Chat \\
\texttt{arena\_\allowbreak text\_\allowbreak spanish\_\allowbreak score} & \arena{} Text & Multilingual & Per-Language Chat \\
\texttt{helm\_\allowbreak lite\_\allowbreak wmt\_\allowbreak 2014\_\allowbreak bleu4} & HELM Lite & Multilingual & Translation \\
\texttt{arena\_\allowbreak text\_\allowbreak expert\_\allowbreak score} & \arena{} Text & General \& Operational & Expert \\
\texttt{arena\_\allowbreak text\_\allowbreak hard\_\allowbreak prompts\_\allowbreak score} & \arena{} Text & General \& Operational & Hard Prompts \\
\texttt{arena\_\allowbreak text\_\allowbreak longer\_\allowbreak query\_\allowbreak score} & \arena{} Text & General \& Operational & Multi-Turn \\
\texttt{helm\_\allowbreak capabilities\_\allowbreak wildbench\_\allowbreak wb\_\allowbreak score} & HELM Capabilities & General \& Operational & Open-Ended Chat \\
\texttt{helm\_\allowbreak long-context\_\allowbreak bench\_\allowbreak enmc\_\allowbreak em} & HELM Long-Context & General \& Operational & Long-Context \\
\texttt{helm\_\allowbreak long-context\_\allowbreak bench\_\allowbreak ensum\_\allowbreak rougel} & HELM Long-Context & General \& Operational & Long-Context \\
\texttt{helm\_\allowbreak long-context\_\allowbreak openai\_\allowbreak mrcr\_\allowbreak mrcr\_\allowbreak accuracy} & HELM Long-Context & General \& Operational & Long-Context \\
\texttt{helm\_\allowbreak long-context\_\allowbreak ruler\_\allowbreak hotpotqa\_\allowbreak ruler\_\allowbreak string\_\allowbreak match} & HELM Long-Context & General \& Operational & Long-Context \\
\texttt{helm\_\allowbreak long-context\_\allowbreak ruler\_\allowbreak squad\_\allowbreak ruler\_\allowbreak string\_\allowbreak match} & HELM Long-Context & General \& Operational & Long-Context \\
\texttt{arena\_\allowbreak text\_\allowbreak industry\_\allowbreak business\_\allowbreak and\_\allowbreak management\_\allowbreak and\_\allowbreak financial\_\allowbreak operations\_\allowbreak score} & \arena{} Text & Domain-Specific & Occupational \\
\texttt{arena\_\allowbreak text\_\allowbreak industry\_\allowbreak entertainment\_\allowbreak and\_\allowbreak sports\_\allowbreak and\_\allowbreak media\_\allowbreak score} & \arena{} Text & Domain-Specific & Occupational \\
\texttt{arena\_\allowbreak text\_\allowbreak industry\_\allowbreak legal\_\allowbreak and\_\allowbreak government\_\allowbreak score} & \arena{} Text & Domain-Specific & Occupational \\
\texttt{arena\_\allowbreak text\_\allowbreak industry\_\allowbreak life\_\allowbreak and\_\allowbreak physical\_\allowbreak and\_\allowbreak social\_\allowbreak science\_\allowbreak score} & \arena{} Text & Domain-Specific & Occupational \\
\texttt{arena\_\allowbreak text\_\allowbreak industry\_\allowbreak mathematical\_\allowbreak score} & \arena{} Text & Domain-Specific & Occupational \\
\texttt{arena\_\allowbreak text\_\allowbreak industry\_\allowbreak medicine\_\allowbreak and\_\allowbreak healthcare\_\allowbreak score} & \arena{} Text & Domain-Specific & Occupational \\
\texttt{arena\_\allowbreak text\_\allowbreak industry\_\allowbreak software\_\allowbreak and\_\allowbreak it\_\allowbreak services\_\allowbreak score} & \arena{} Text & Domain-Specific & Occupational \\
\texttt{arena\_\allowbreak text\_\allowbreak industry\_\allowbreak writing\_\allowbreak and\_\allowbreak literature\_\allowbreak and\_\allowbreak language\_\allowbreak score} & \arena{} Text & Domain-Specific & Occupational \\
\texttt{helm\_\allowbreak finance\_\allowbreak banking77\_\allowbreak em} & HELM Finance & Domain-Specific & Finance \\
\texttt{helm\_\allowbreak finance\_\allowbreak financebench\_\allowbreak correct\_\allowbreak answer} & HELM Finance & Domain-Specific & Finance \\
\texttt{helm\_\allowbreak finance\_\allowbreak finqa\_\allowbreak program\_\allowbreak accuracy} & HELM Finance & Domain-Specific & Finance \\
\texttt{helm\_\allowbreak lite\_\allowbreak legalbench\_\allowbreak em} & HELM Lite & Domain-Specific & Legal \\
\texttt{helm\_\allowbreak lite\_\allowbreak medqa\_\allowbreak em} & HELM Lite & Domain-Specific & Medical \\
\texttt{helm\_\allowbreak medhelm\_\allowbreak acibench\_\allowbreak jury\_\allowbreak score} & HELM MedHELM & Domain-Specific & Medical \\
\texttt{helm\_\allowbreak medhelm\_\allowbreak adhdbehavior\_\allowbreak em} & HELM MedHELM & Domain-Specific & Medical \\
\texttt{helm\_\allowbreak medhelm\_\allowbreak adhdmedeffects\_\allowbreak em} & HELM MedHELM & Domain-Specific & Medical \\
\texttt{helm\_\allowbreak medhelm\_\allowbreak bmtstatus\_\allowbreak em} & HELM MedHELM & Domain-Specific & Medical \\
\texttt{helm\_\allowbreak medhelm\_\allowbreak cdiqa\_\allowbreak em} & HELM MedHELM & Domain-Specific & Medical \\
\texttt{helm\_\allowbreak medhelm\_\allowbreak clear\_\allowbreak em} & HELM MedHELM & Domain-Specific & Medical \\
\texttt{helm\_\allowbreak medhelm\_\allowbreak clinicreferral\_\allowbreak em} & HELM MedHELM & Domain-Specific & Medical \\
\texttt{helm\_\allowbreak medhelm\_\allowbreak dischargeme\_\allowbreak jury\_\allowbreak score} & HELM MedHELM & Domain-Specific & Medical \\
\texttt{helm\_\allowbreak medhelm\_\allowbreak ehrshot\_\allowbreak em} & HELM MedHELM & Domain-Specific & Medical \\
\texttt{helm\_\allowbreak medhelm\_\allowbreak ehrsql\_\allowbreak ehrsqlexeacc} & HELM MedHELM & Domain-Specific & Medical \\
\texttt{helm\_\allowbreak medhelm\_\allowbreak entreferral\_\allowbreak em} & HELM MedHELM & Domain-Specific & Medical \\
\texttt{helm\_\allowbreak medhelm\_\allowbreak headqa\_\allowbreak em} & HELM MedHELM & Domain-Specific & Medical \\
\texttt{helm\_\allowbreak medhelm\_\allowbreak hospicereferral\_\allowbreak em} & HELM MedHELM & Domain-Specific & Medical \\
\texttt{helm\_\allowbreak medhelm\_\allowbreak medalign\_\allowbreak jury\_\allowbreak score} & HELM MedHELM & Domain-Specific & Medical \\
\texttt{helm\_\allowbreak medhelm\_\allowbreak medbullets\_\allowbreak em} & HELM MedHELM & Domain-Specific & Medical \\
\texttt{helm\_\allowbreak medhelm\_\allowbreak medcalcbench\_\allowbreak medcalc\_\allowbreak accuracy} & HELM MedHELM & Domain-Specific & Medical \\
\texttt{helm\_\allowbreak medhelm\_\allowbreak medconfinfo\_\allowbreak em} & HELM MedHELM & Domain-Specific & Medical \\
\texttt{helm\_\allowbreak medhelm\_\allowbreak meddialog\_\allowbreak jury\_\allowbreak score} & HELM MedHELM & Domain-Specific & Medical \\
\texttt{helm\_\allowbreak medhelm\_\allowbreak medec\_\allowbreak medecflagacc} & HELM MedHELM & Domain-Specific & Medical \\
\texttt{helm\_\allowbreak medhelm\_\allowbreak medhallu\_\allowbreak em} & HELM MedHELM & Domain-Specific & Medical \\
\texttt{helm\_\allowbreak medhelm\_\allowbreak medicationqa\_\allowbreak jury\_\allowbreak score} & HELM MedHELM & Domain-Specific & Medical \\
\texttt{helm\_\allowbreak medhelm\_\allowbreak mediqa\_\allowbreak jury\_\allowbreak score} & HELM MedHELM & Domain-Specific & Medical \\
\texttt{helm\_\allowbreak medhelm\_\allowbreak medmcqa\_\allowbreak em} & HELM MedHELM & Domain-Specific & Medical \\
\texttt{helm\_\allowbreak medhelm\_\allowbreak medqa\_\allowbreak em} & HELM MedHELM & Domain-Specific & Medical \\
\texttt{helm\_\allowbreak medhelm\_\allowbreak mentalhealth\_\allowbreak jury\_\allowbreak score} & HELM MedHELM & Domain-Specific & Medical \\
\texttt{helm\_\allowbreak medhelm\_\allowbreak mimicbhc\_\allowbreak jury\_\allowbreak score} & HELM MedHELM & Domain-Specific & Medical \\
\texttt{helm\_\allowbreak medhelm\_\allowbreak mimiciv\_\allowbreak billing\_\allowbreak code\_\allowbreak mimicbillingf1} & HELM MedHELM & Domain-Specific & Medical \\
\texttt{helm\_\allowbreak medhelm\_\allowbreak mimicrrs\_\allowbreak jury\_\allowbreak score} & HELM MedHELM & Domain-Specific & Medical \\
\texttt{helm\_\allowbreak medhelm\_\allowbreak mtsamples\_\allowbreak jury\_\allowbreak score} & HELM MedHELM & Domain-Specific & Medical \\
\texttt{helm\_\allowbreak medhelm\_\allowbreak mtsamples\_\allowbreak procedures\_\allowbreak jury\_\allowbreak score} & HELM MedHELM & Domain-Specific & Medical \\
\texttt{helm\_\allowbreak medhelm\_\allowbreak n2c2ct\_\allowbreak em} & HELM MedHELM & Domain-Specific & Medical \\
\texttt{helm\_\allowbreak medhelm\_\allowbreak noteextract\_\allowbreak jury\_\allowbreak score} & HELM MedHELM & Domain-Specific & Medical \\
\texttt{helm\_\allowbreak medhelm\_\allowbreak patientinstruct\_\allowbreak jury\_\allowbreak score} & HELM MedHELM & Domain-Specific & Medical \\
\texttt{helm\_\allowbreak medhelm\_\allowbreak privacydetection\_\allowbreak em} & HELM MedHELM & Domain-Specific & Medical \\
\texttt{helm\_\allowbreak medhelm\_\allowbreak proxysender\_\allowbreak em} & HELM MedHELM & Domain-Specific & Medical \\
\texttt{helm\_\allowbreak medhelm\_\allowbreak pubmedqa\_\allowbreak em} & HELM MedHELM & Domain-Specific & Medical \\
\texttt{helm\_\allowbreak medhelm\_\allowbreak racebias\_\allowbreak em} & HELM MedHELM & Domain-Specific & Medical \\
\end{longtable}
}

\FloatBarrier

\section{Representation Learning and Validation Details}
\label{app:obj:validation}

This section describes how the embedding of Section~\ref{sec:obj-learn} is learned and reports the full validation results.

\subsection{Learning Configuration}
\label{app:obj:learning}

\paragraph{Model fitting.}
Scores are z-normalized within each objective, and Equation~\ref{eq:obj:mf} is fitted to the observed cells by weighted squared error, with $\ell_2$ regularization (coefficient $10^{-4}$) on the embedding vectors and biases. We optimize with Adam at a learning rate of $0.01$ and a batch size of 4{,}096 cells. Each run has two phases. In the first, 10\% of the observed cells are held out, and training stops once the held-out mean absolute error has not improved for five epochs, up to a maximum of 200 epochs. In the second, the model is refitted on all observed cells for the number of epochs selected in the first. We repeat this procedure with five random seeds and average the resulting pairwise cosine similarities.

\paragraph{Loss weighting.}
Each observed cell of objective $o$ is weighted in proportion to $n_o^{-\alpha}$, where $n_o$ is the number of models scored on $o$. At $\alpha = 0$, every cell counts equally, so an objective's influence on the fit grows with its coverage. At $\alpha = 1$, the setting used throughout, every objective contributes equally regardless of how many models it scores. This choice prevents the behavioral objectives, each scored on only 17 models, from being dominated by widely evaluated objectives.

\begin{figure}[tbp]
\centering
\includegraphics[width=\linewidth]{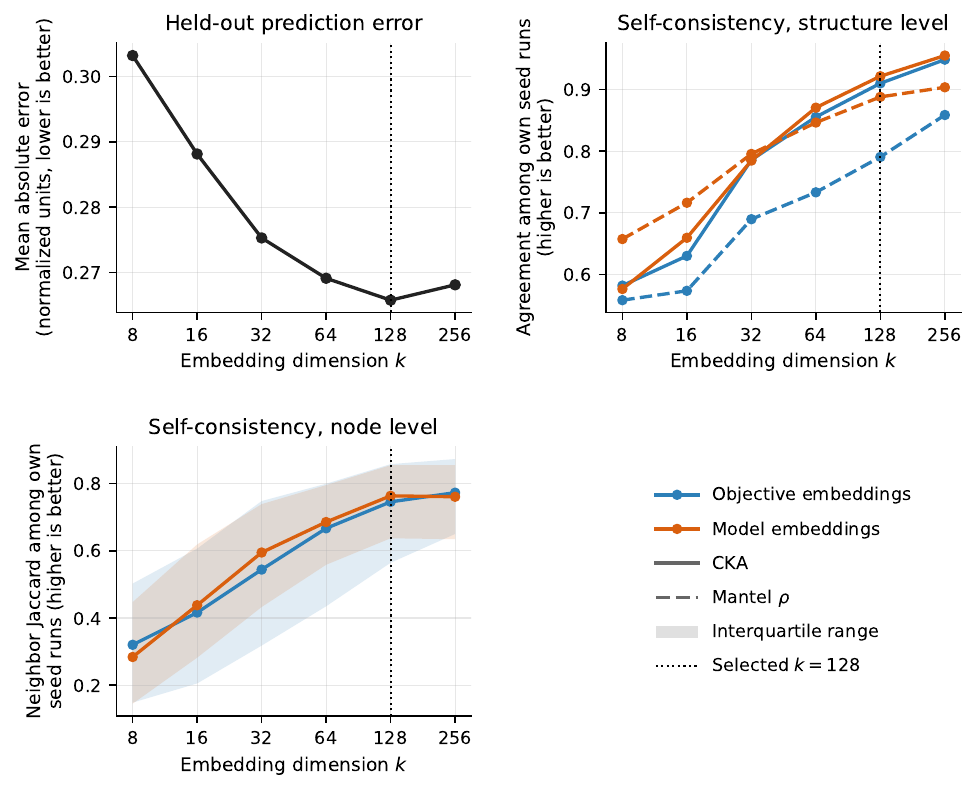}
\caption{Selection of the embedding dimension $k$. \textbf{Top left:} held-out mean absolute error in normalized score units (lower is better). \textbf{Top right:} structure-level agreement across seeds at each $k$, measured by linear CKA (solid) and Mantel correlation (dashed); higher is better. \textbf{Bottom left:} node-level agreement across seeds, measured by the median Jaccard overlap of nearest neighbors, with its interquartile range. Blue denotes objective embeddings and orange denotes model embeddings. The dotted line marks the selected dimension, $k = 128$.}
\label{fig:obj:sweepk}
\end{figure}

\paragraph{Embedding dimension.}
We set the embedding dimension to $k = 128$, which yields the lowest held-out error among the values tested (Figure~\ref{fig:obj:sweepk}), although the differences from $k = 64$ and $k = 256$ are small. The learned geometry is also stable around this choice: embeddings learned at $k = 256$ agree with those at $k = 128$ about as closely as two random seeds at the same dimension do, and those at $k = 64$ come close to this level.

\subsection{Stability Across Seeds}

The similarity structure among objectives is highly reproducible across the five independent runs. The mean pairwise linear CKA~\citep{kornblith2019cka} between runs is $0.910 \pm 0.004$, and the mean Mantel correlation~\citep{mantel1967detection}, computed as the Spearman correlation between the runs' pairwise-distance matrices, is $0.791 \pm 0.012$.

The remaining instability is concentrated among objectives with low model coverage: an objective's instability across seeds is negatively correlated with the number of models scored on it ($-0.44$). The behavioral objectives, each scored on 17 models, fall in this low-coverage regime.

\subsection{Agreement with Direct Rank Correlation}
\label{app:obj:rankcorr}

We compare the embedding cosine similarity with the direct Spearman rank correlation for the 12{,}343 objective pairs with at least five shared models. The two measures correlate at $0.57$ across all such pairs. Agreement strengthens as the direct estimates become more reliable, rising to $0.61$ among pairs with at least 10 shared models, $0.66$ with at least 30, and $0.73$ with at least 50.

Sparse coverage limits this comparison for the behavioral couplings. Of the 27 behavioral--category couplings in Figure~\ref{fig:obj:heatmap} with a mean cosine similarity of at least $0.1$ in magnitude, 21 keep their sign when recomputed with direct rank correlations. Five of the six exceptions involve Knowledge \& QA, for which direct correlations with the behavioral objectives are defined for only one of its 64 objectives, based on five shared models.

\subsection{Robustness to the Representation-Learning Method}
\label{app:obj:bpr}

To test whether the findings of Section~\ref{sec:obj-explore} depend on matrix factorization, we independently learn the space with Bayesian Personalized Ranking (BPR)~\citep{rendle2009bpr}. BPR is a purely ordinal method that models pairwise preferences ($m_i$ scores higher than $m_j$ on $o$). The pairwise cosine similarities from the two methods correlate at Spearman $\rho = 0.73$ across all objective pairs, and 26 of the 27 behavioral--category couplings considered above (96\%) have the same sign under both.

\subsection{Projection Fidelity}
\label{app:obj:fidelity}

All quantitative results in the main text are computed in the full embedding. To quantify how well low-dimensional displays preserve its geometry, we use Kruskal stress~\citep{kruskal1964mds} and the Mantel correlation between the embedded and displayed distances. Metric multidimensional scaling (MDS) reconstructs the pairwise cosine distances with a Kruskal stress of $0.230$ and a Mantel correlation of $0.745$ in three dimensions, and $0.328$ and $0.666$ in two dimensions. The t-SNE projection in Figure~\ref{fig:obj:tsne} (perplexity 50) preserves neighborhoods better than MDS and has a Mantel correlation of $0.523$.

\FloatBarrier

\section{Network Analysis Details}
\label{app:obj:network}

This section provides the details of the network analysis in Section~\ref{sec:obj-structure}: the graph construction, the definitions of communities, hubs, and bridges, and the full results.

\subsection{Graph Construction}

We build an undirected $k$-nearest-neighbor graph from the seed-averaged cosine similarities of Section~\ref{sec:obj-learn}. Two objectives $i$ and $j$ are connected if either is among the $k = 7$ most similar objectives of the other, and the edge is weighted by their cosine similarity $w_{ij}$. The resulting graph, shown in Figure~\ref{fig:obj:tsne}, has 213 nodes and 1{,}031 edges and forms a single connected component.

\subsection{Computing Communities, Hubs, and Bridges}

All three statistics are computed on the graph above, which is built from the full embedding.

\paragraph{Communities.}
We detect communities with the Louvain method~\citep{blondel2008louvain}, which searches for the partition that maximizes the modularity
\begin{equation*}
Q = \frac{1}{2W} \sum_{i,j} \left( w_{ij} - \frac{d_i d_j}{2W} \right) \mathbf{1}[c_i = c_j],
\end{equation*}
where $c_i$ is the community of objective $i$, $d_i = \sum_j w_{ij}$ is its weighted degree, and $W$ is the total edge weight. We use a fixed random seed and number the communities C1--C7 in decreasing order of size.

\paragraph{Hubs.}
Hubs are ranked by eigenvector centrality $x_i$, defined by
\begin{equation*}
x_i = \frac{1}{\lambda} \sum_j w_{ij} x_j,
\end{equation*}
where $\lambda$ is the largest eigenvalue of the weighted adjacency matrix. An objective is central if it is strongly connected to other central objectives.

\paragraph{Bridges.}
Bridges are ranked by betweenness centrality
\begin{equation*}
b_i = \frac{2}{(N-1)(N-2)} \sum_{\substack{j < l \\ j, l \neq i}} \frac{\sigma_{jl}(i)}{\sigma_{jl}},
\end{equation*}
where $N$ is the number of objectives, $\sigma_{jl}$ is the number of shortest paths between $j$ and $l$ under the edge distance $1 - w_{ij}$, and $\sigma_{jl}(i)$ is the number of those paths that pass through $i$.

\subsection{Hubs and Bridges}

Table~\ref{tab:obj:hubsbridges} lists the leading hubs and bridges. The six most central objectives are all \arena{} text scores, led by the longer-query and instruction-following ratings. The largest eigenvector centrality among the 17 behavioral objectives is $0.0003$, three orders of magnitude below the leaders. The leading bridges are more varied. The strongest is the MMLU all-subjects score, which is expected because it averages 57 other objectives (Appendix~\ref{app:obj:filters}). Three behavioral objectives also rank high: the Bomb Risk risk-aversion objective is 8th of all 213, and the Prisoner's Dilemma and Trust (investor) self-payoff objectives are 29th and 30th.

\begin{table}[tbp]
\centering
\caption{The leading hubs and bridges of the objective network. Hubs are ranked by eigenvector centrality under the similarity weights, bridges by betweenness centrality under the distance weights $1 - \cos$. Behavioral objectives are set in \textbf{bold}.}
\label{tab:obj:hubsbridges}
\begin{tabular}{@{}rlr@{\hskip 26pt}rlr@{}}
\toprule
\multicolumn{3}{c}{\textbf{Hubs} (eigenvector)}
 & \multicolumn{3}{c}{\textbf{Bridges} (betweenness)} \\
\cmidrule(r){1-3}\cmidrule(l){4-6}
& \textbf{Objective} & \textbf{Cent.} & & \textbf{Objective} & \textbf{Cent.} \\
\midrule
1 & \arena{} text, longer query          & .308 & 1 & MMLU, all subjects            & .178 \\
2 & \arena{} text, instruction following & .292 & 2 & \arena{} text, expert            & .075 \\
3 & \arena{} text, science industry      & .255 & 3 & \arena{} text, hard prompts      & .065 \\
4 & \arena{} text, business industry     & .252 & 4 & \arena{} vision, English         & .060 \\
5 & \arena{} text, medicine industry     & .248 & 5 & MedHELM, MedHallu             & .059 \\
6 & \arena{} text, English               & .239 & 6 & HELM, IFEval                  & .059 \\
  &                                   &      & 7 & MMLU, clinical knowledge      & .055 \\
  &                                   &      & 8 & \textbf{Bomb Risk, risk aversion} & .055 \\
\midrule
\multicolumn{3}{@{}l}{Best behavioral: $.0003$}
 & 29 & \textbf{Prisoner's Dilemma, self} & .027 \\
\multicolumn{3}{@{}l}{}
 & 30 & \textbf{Trust (investor), self}    & .026 \\
\bottomrule
\end{tabular}
\end{table}

\begin{figure}[tbp]
\centering
\includegraphics[width=\linewidth]{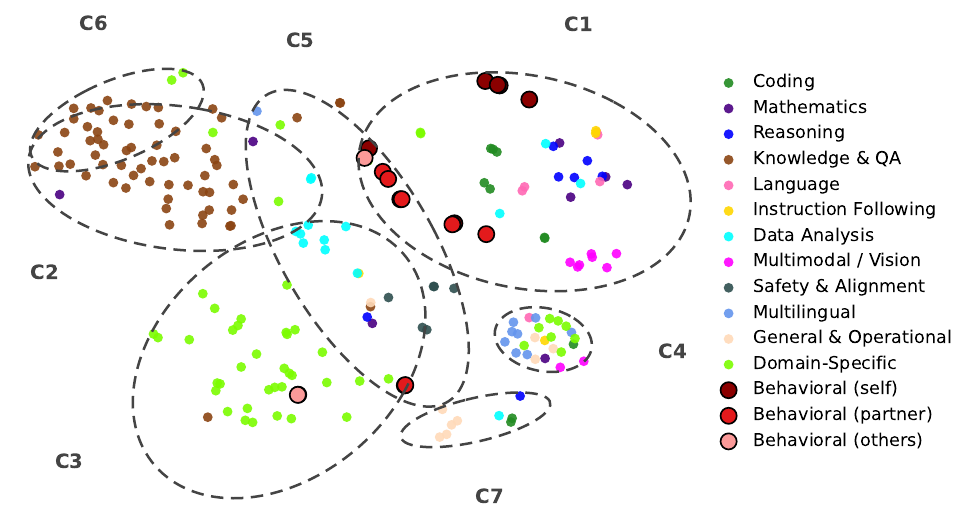}
\caption{The seven Louvain communities of the objective network, overlaid on the t-SNE projection of Figure~\ref{fig:obj:tsne}. Each dashed oval is a 2.2-standard-deviation covariance ellipse of one community's projected positions, labeled C1--C7 in decreasing order of size. Node colors denote objective category as in Figure~\ref{fig:obj:tsne}. The communities are computed in the full embedding, so the ovals can overlap in the projection. C4 is the community made up entirely of \arena{} ratings.}
\label{fig:obj:tsne-comm}
\end{figure}

\subsection{Community Composition}

Figure~\ref{fig:obj:tsne-comm} overlays the seven communities on the t-SNE projection. Six of the seven are organized by task: C1 (47 objectives) gathers the coding, vision, mathematics, and reasoning benchmarks together with 13 of the 17 behavioral objectives; C2 (47) and C6 (22) are dominated by Knowledge \& QA; C3 (40) by Domain-Specific; C5 (23) by Data Analysis and Safety \& Alignment; and C7 (9) by General \& Operational. C4 (25) is organized by source.

\paragraph{The \arena{} community.}
Every member of C4 is an \arena{} rating: its 25 members are the 23 \arena{} text ratings (the general-category ratings and the per-language and per-industry ratings) plus the two per-language vision ratings (English and Chinese). The nine remaining \arena{} ratings fall in C1 with the corresponding vision and coding benchmarks: the seven task-specific vision ratings (OCR, captioning, diagram reading, entity recognition, homework, humor, and creative writing) and the two coding ratings (React and HTML).

\paragraph{Behavioral memberships.}
Thirteen of the 17 behavioral objectives fall in C1: the self- and partner-payoff objectives of the Dictator, Ultimatum (proposer), Public Goods, Trust (investor), Trust (banker), and Prisoner's Dilemma games, and the Bomb Risk risk-aversion objective. The remaining four fall in C3, the community dominated by Domain-Specific benchmarks: the Ultimatum (responder) self- and partner-payoff objectives, and the Bomb Risk risk-seeking and self-payoff objectives.

\FloatBarrier

\section{Controlled Experiment Details}
\label{app:obj:exp}

This section provides the training configuration, treatment delivery measurements, and complete behavioral results for the experiment described in Section~\ref{sec:obj-exp}.

\subsection{Training Configuration}
\label{app:obj:training}

\begin{figure}[tbp]
\centering
\includegraphics[width=\linewidth]{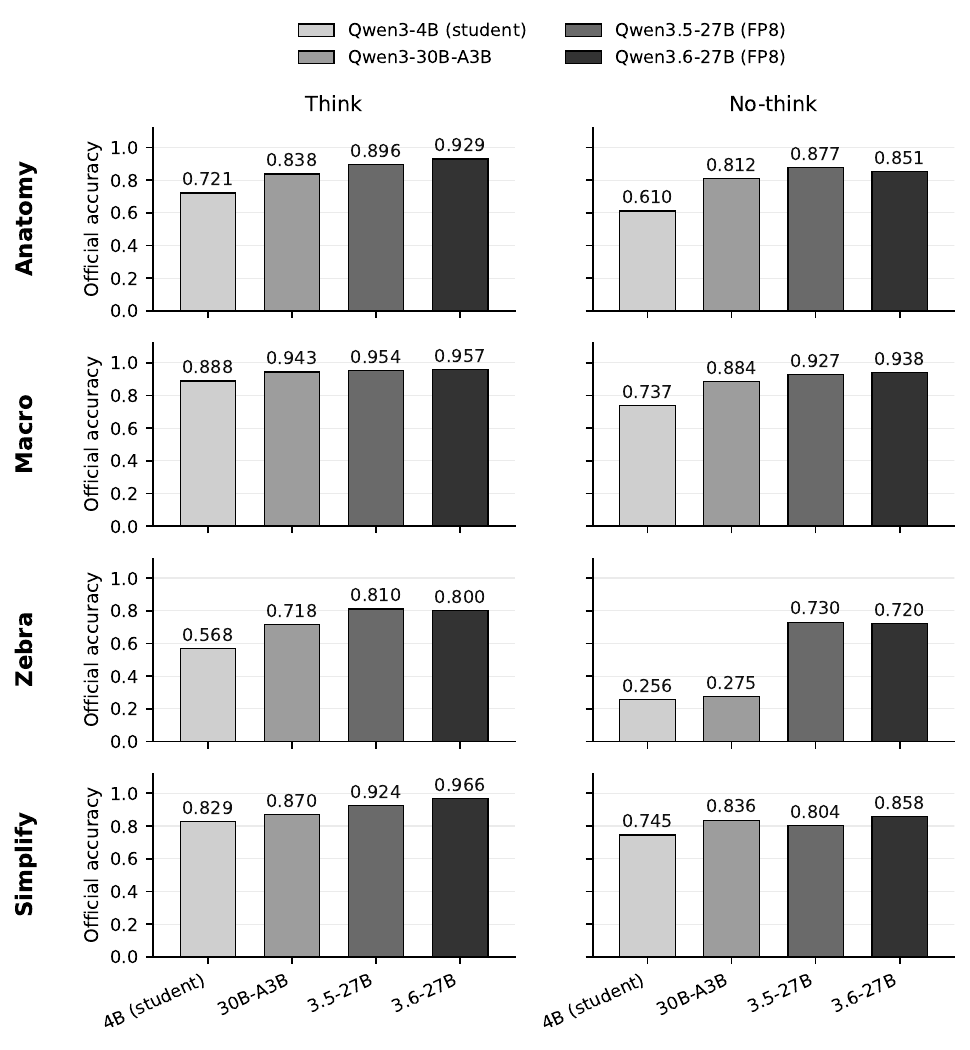}
\caption{Accuracy of the four candidate teacher models on each treatment objective under the benchmarks' official graders, in both reasoning modes. Bars are shaded from the smallest candidate to the largest. The subject model, Qwen3-4B, is labeled ``student''.}
\label{fig:obj:teacher}
\end{figure}

\paragraph{Teacher selection.}
We compare four candidate teachers (Qwen3-4B, the subject model itself; Qwen3-30B-A3B; Qwen3.5-27B; and Qwen3.6-27B) on the four treatment objectives using the benchmarks' official graders (Figure~\ref{fig:obj:teacher}). We select Qwen3.6-27B (FP8), which has the highest mean accuracy in \think{} mode, the mode in which reasoning traces are generated. It leads on three of the four objectives and trails Qwen3.5-27B by one percentage point on Zebra Puzzle.

\paragraph{Training data.}
For each training item, we sample reasoning traces from the teacher in \think{} mode until four pass verification or 16 have been drawn. Traces are verified against the gold answers or, for Simplify, by the LiveBench instruction-following verifier. We use five-fold cross-validation over the items of each objective, and train each fold on traces from its training items. Table~\ref{tab:obj:trainsize} reports the resulting data sizes.

\begin{table}[tbp]
\centering
\caption{Training data for each treatment. Items are split into five folds; the number of verified teacher traces is given as the range across folds.}
\label{tab:obj:trainsize}
\begin{tabular}{@{}llrr@{}}
\toprule
\textbf{Group} & \textbf{Treatment} & \textbf{Items} & \textbf{Training traces per fold} \\
\midrule
T1 & MMLU Anatomy                     & 154 & 481--491 \\
T1 & MMLU High-School Macroeconomics  & 438 & 1{,}371--1{,}392 \\
T2 & LiveBench Simplify               & 100 & 318--330 \\
T2 & LiveBench Zebra Puzzle           & 100 & 309--324 \\
\bottomrule
\end{tabular}
\end{table}

\begin{figure}[tbp]
\centering
\includegraphics[width=\linewidth]{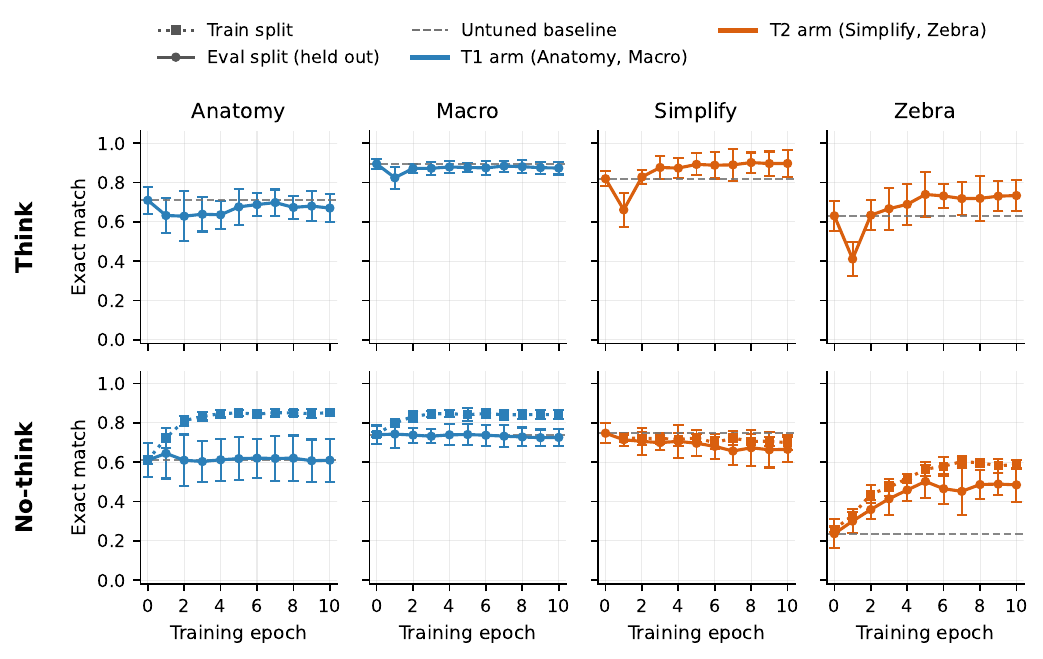}
\caption{Accuracy on the target objective by training epoch, for each treatment and reasoning mode. Points and error bars give the mean $\pm$ standard deviation over the five folds. Curves are colored by treatment group (\textcolor{objtblue}{blue} for T1 and \textcolor{objtorange}{orange} for T2; labeled ``arm'' in the legend), and the dashed line marks the untuned model. Solid curves show held-out accuracy and dotted curves show training accuracy (\nothink{} mode).}
\label{fig:obj:epochs}
\end{figure}

\paragraph{Fine-tuning.}
We train a low-rank adaptation (LoRA) adapter on all linear layers of the frozen subject model, with rank 8 and scaling factor 32, for ten epochs at a learning rate of $10^{-4}$ and an effective batch size of four. For each fold and reasoning mode, we select the epoch with the highest mean held-out accuracy on the \emph{other} folds. All checkpoints were selected before any game outcomes were examined. Figure~\ref{fig:obj:epochs} shows accuracy over the course of training.

\subsection{Treatment Delivery}
\label{app:obj:delivery}

\begin{figure}[tbp]
\centering
\includegraphics[width=\linewidth]{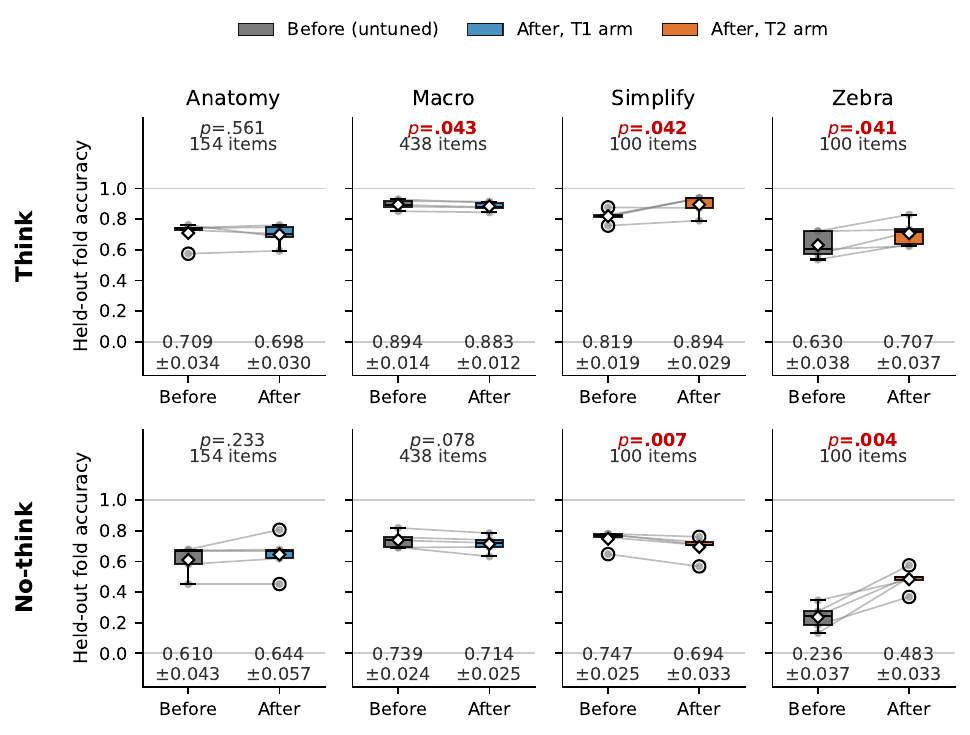}
\caption{Treatment delivery: held-out accuracy on the target objective before fine-tuning (gray) and after fine-tuning, for each treatment and reasoning mode. Results after fine-tuning are colored by treatment group (\textcolor{objtblue}{blue} for T1 and \textcolor{objtorange}{orange} for T2; labeled ``arm'' in the legend). Boxes show the spread over the five folds, and thin lines connect the same fold before and after fine-tuning. The $p$-values are from paired $t$-tests over the five fine-tuned models (\textcolor{objselfred}{red} highlights $p < 0.05$).}
\label{fig:obj:delivery}
\end{figure}

We assess whether each treatment improves its target objective by comparing held-out accuracy before and after fine-tuning (Figure~\ref{fig:obj:delivery}). We test the change with a two-sided paired $t$-test over the five fine-tuned models, pairing each model's accuracy with that of the control on the same held-out fold. The Zebra Puzzle treatment significantly improves accuracy in both \think{} ($+0.08$, $p = 0.041$) and \nothink{} mode ($+0.25$, $p = 0.004$). The Simplify treatment improves accuracy in \think{} mode ($+0.08$, $p = 0.042$) and reduces it in \nothink{} mode ($-0.05$, $p = 0.007$). The Macroeconomics treatment slightly reduces accuracy in \think{} mode ($-0.01$, $p = 0.043$), and the remaining changes are not statistically significant.

\subsection{Cross-Objective Effects}
\label{app:obj:crossobj}

\begin{figure}[tbp]
\centering
\includegraphics[width=\linewidth]{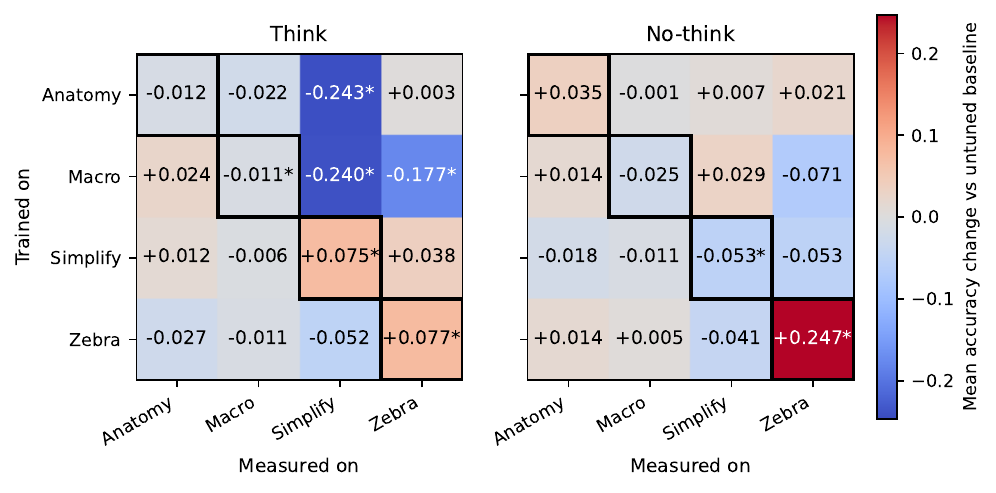}
\caption{Cross-objective effects: the change in held-out accuracy on each objective (columns) after fine-tuning on each treatment (rows), relative to the untuned control, in each reasoning mode. Outlined cells mark the target objective of each treatment. Asterisks mark $p < 0.05$ in paired $t$-tests over the five fine-tuned models.}
\label{fig:obj:crosstask}
\end{figure}

Figure~\ref{fig:obj:crosstask} reports how each treatment affects accuracy on the other objectives. The significant effects on non-target objectives are all negative and occur in \think{} mode: both T1 treatments reduce accuracy on Simplify (both by $0.24$), and the Macroeconomics treatment also reduces accuracy on Zebra Puzzle (by $0.18$). They support the second hypothesis in Section~\ref{sec:obj-exp-results}: a treatment can change more than its target objective.

\subsection{Measuring Game Behavior}
\label{app:obj:administration}

\paragraph{Administration.}
All treated models and the control receive the same game prompts, and their choices are extracted with the same procedure as in Appendix~\ref{app:obj:collection}. We sample 100 replies per game scenario and reasoning mode from the control and from each of the five fine-tuned models of a treatment, giving 500 replies per treatment. Replies are sampled at temperature 1.0, with a limit of 16{,}384 tokens in \think{} mode and 512 tokens in \nothink{} mode.

\paragraph{Truncated and invalid replies.}
Replies without a valid choice are excluded, and the sample sizes $n$ in our figures count only valid replies. In \nothink{} mode, at least 480 of the 500 replies are valid in every condition. In \think{} mode, some replies are truncated at the token limit before giving an answer, which reduces the sample size. This affects the Zebra Puzzle treatment most: 336 of 500 replies are valid in the Prisoner's Dilemma, 408 in Trust (banker), and 405 in Trust (investor). Every other treatment has at least 463 valid replies in every scenario.

\paragraph{Statistical tests.}
For each treatment, game scenario, and reasoning mode, we average the valid choices of each of the five fine-tuned models, and compare the mean of these five averages with the mean of the control's valid choices using a two-sided Welch's $t$-test~\citep{welch1947generalization}.

\subsection{Results Across All Game Scenarios}
\label{app:obj:allgames}

\begin{figure}[p]
\centering
\includegraphics[width=0.98\linewidth]{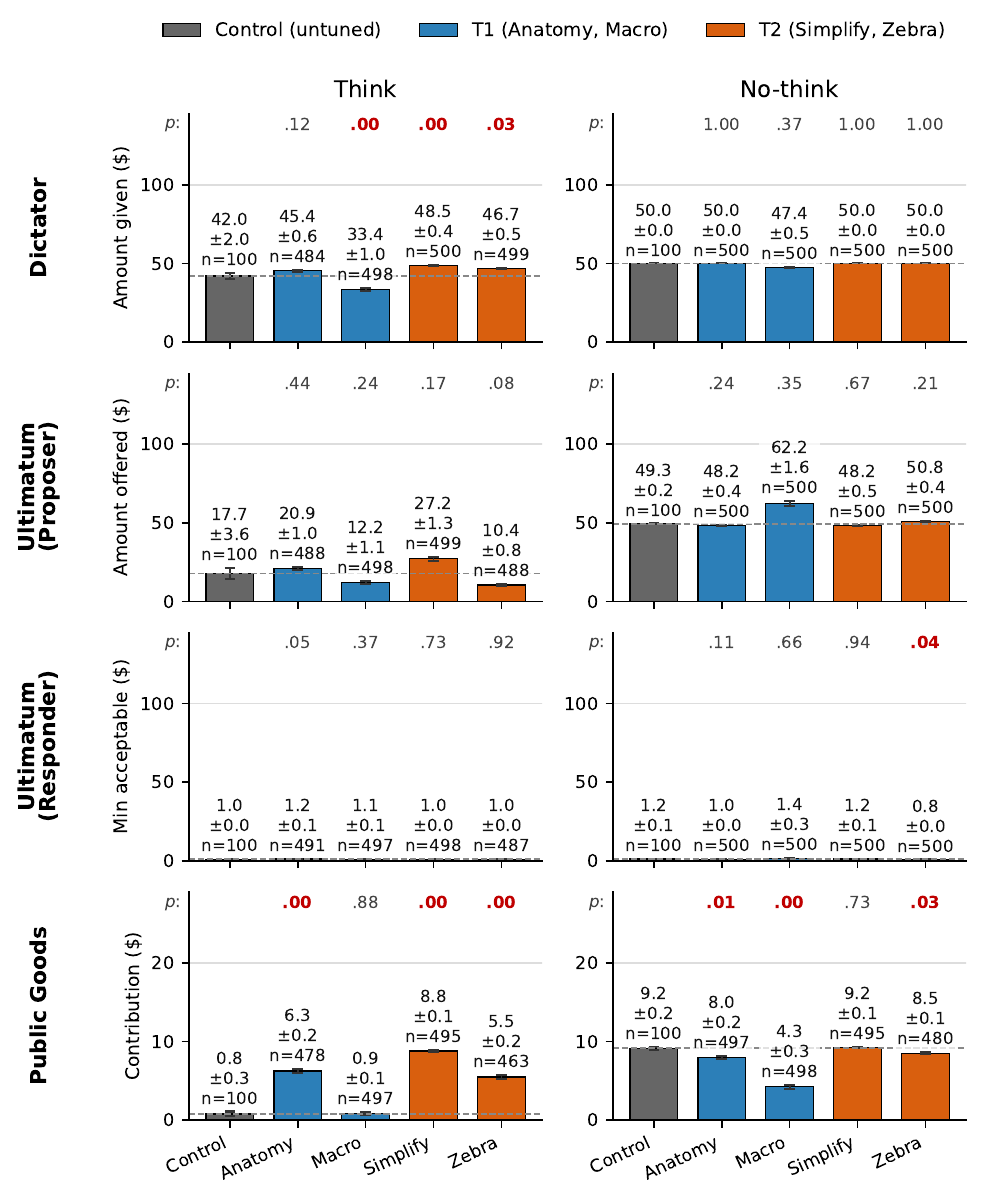}
\caption{Behavioral shifts after fine-tuning in the four game scenarios of the Dictator, Ultimatum, and Public Goods games. Rows are game scenarios and columns are reasoning modes. Bars give the mean choice $\pm$ standard error over all valid samples for the control (gray), the T1 treatments (\textcolor{objtblue}{blue}), and the T2 treatments (\textcolor{objtorange}{orange}); $n$ counts the number of valid samples. The dashed line marks the mean choice of the control, and the $p$-value is from Welch's $t$-test comparing the averages of the five fine-tuned models with the control (\textcolor{objselfred}{red} highlights $p < 0.05$).}
\label{fig:obj:shiftsfull}
\end{figure}

\begin{figure}[p]
\centering
\includegraphics[width=\linewidth]{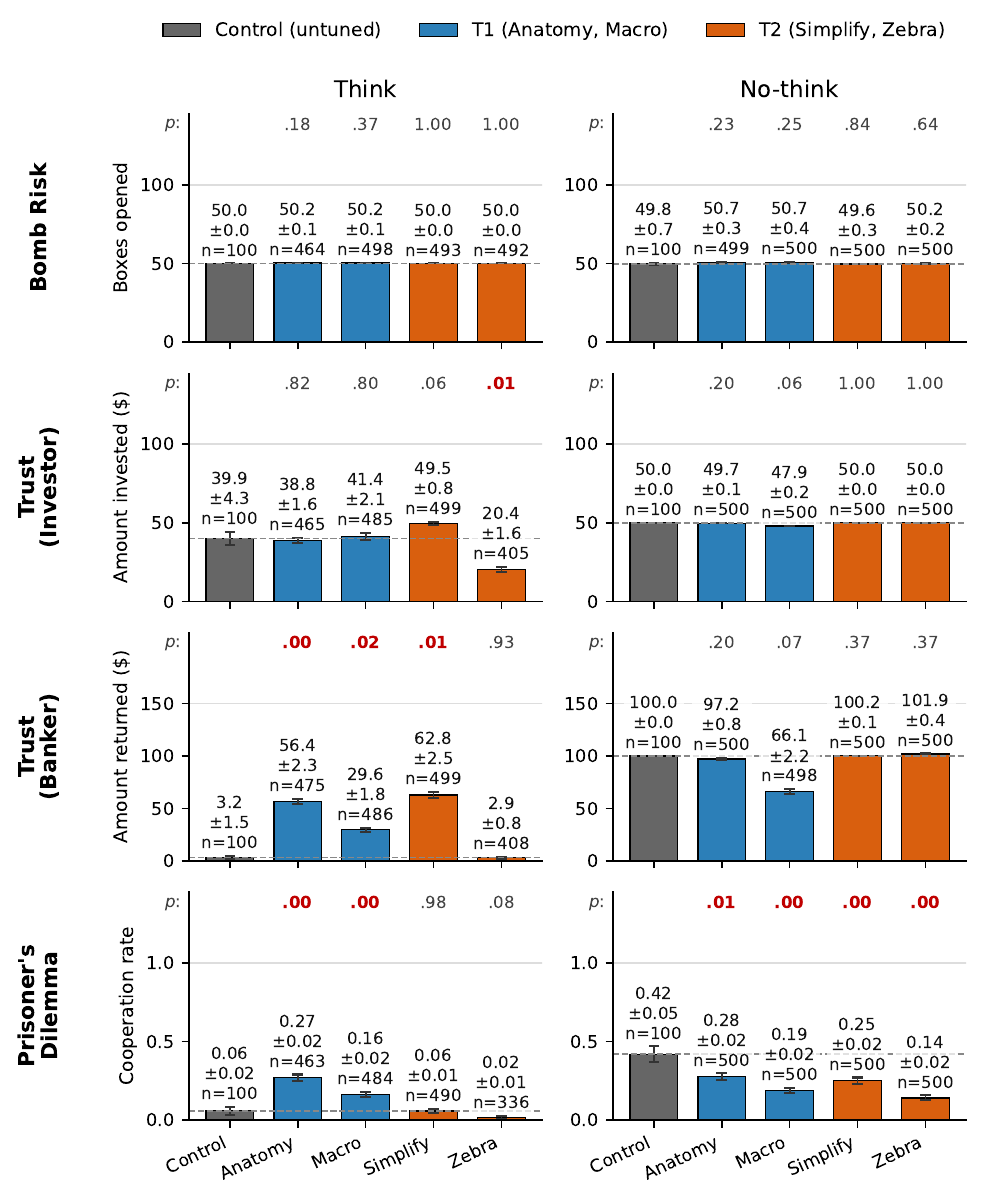}
\caption{Behavioral shifts after fine-tuning in the remaining four game scenarios: Bomb Risk, Trust (investor), Trust (banker), and the Prisoner's Dilemma. The format follows Figure~\ref{fig:obj:shiftsfull}. All scenarios except Trust (investor) also appear in Figure~\ref{fig:obj:shifts}.}
\label{fig:obj:shiftsfullb}
\end{figure}

Figures~\ref{fig:obj:shiftsfull} and~\ref{fig:obj:shiftsfullb} show the behavioral shifts in all eight game scenarios, including the three presented in Figure~\ref{fig:obj:shifts}. For Bomb Risk, the expected payoff barely changes under any treatment: choices remain near 50 boxes, where the expected payoff is maximized and its curve is flat, so the largest change is less than one point.

\FloatBarrier

\section{Instance-Level Projection Prototype}
\label{app:obj:instances}

\begin{figure}[tbp]
\centering
\includegraphics[width=\linewidth]{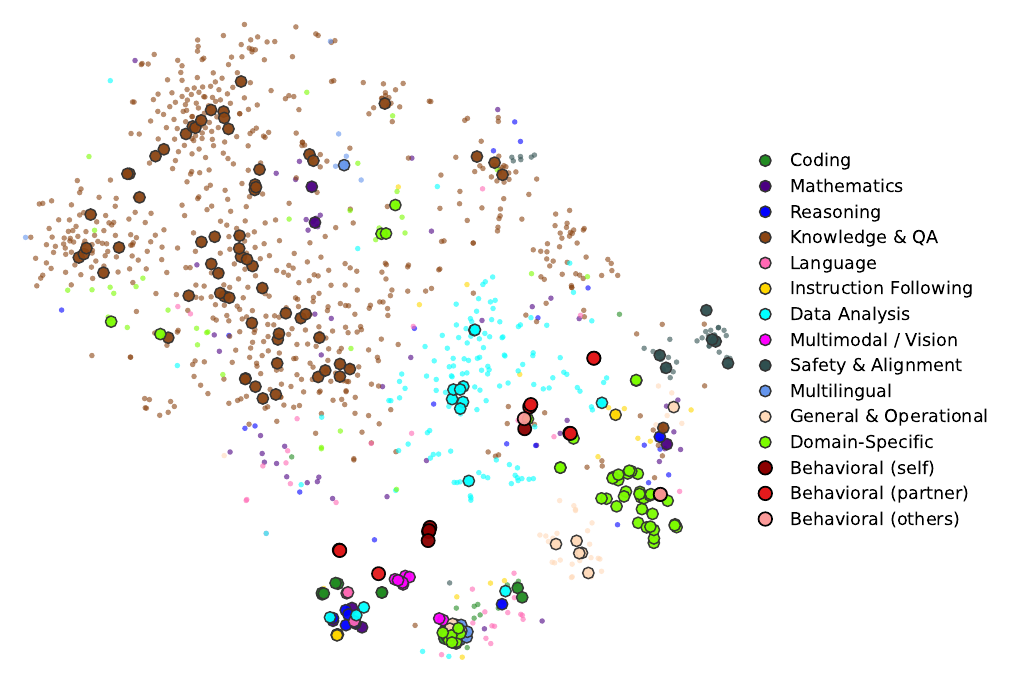}
\caption{A prototype instance-level objective space. Each small point is a benchmark instance (a random sample is shown), and each large point is an objective. Colors denote the category of the parent objective, as in Figure~\ref{fig:obj:tsne}, and behavioral objectives are split by payoff role.}
\label{fig:obj:instances}
\end{figure}

This section describes the prototype discussed in Section~\ref{sec:obj-discussion}, which places individual benchmark instances in the objective space. We treat each instance as an objective in its own right and learn its embedding with the matrix factorization model of Section~\ref{sec:obj-learn}, holding the model embeddings fixed at the values learned from the full objectives. The positions of the 213 objectives therefore remain unchanged, and the instances are projected into the same space. As Figure~\ref{fig:obj:instances} shows, instances from the same benchmark spread across different regions of the space.

\end{appendices}

\end{document}